\documentclass[letterpaper]{article}
\usepackage[T1]{fontenc}
\usepackage{lmodern,microtype,amsmath,amssymb,amsthm,mathtools}
\usepackage[preprint,nonatbib]{neurips_2026}
\usepackage{booktabs,array,enumitem,xcolor}
\usepackage{graphicx}
\usepackage{float,placeins}
\usepackage[caption=false,font=small]{subfig}
\usepackage{algorithm,algpseudocode}
\usepackage[round]{natbib}

\usepackage[colorlinks=true,linkcolor=blue!55!black,citecolor=blue!55!black,urlcolor=blue!55!black]{hyperref}
\usepackage[nameinlink,noabbrev]{cleveref}
\makeatletter
\def\theHALG@line{\arabic{algorithm}.\arabic{ALG@line}}
\makeatother
\hypersetup{pdftitle={Controlling Generative Sampling to Reduce Early-Horizon Regret in Bandits},pdfauthor={Ashutosh Soni, Peizhong Ju, Atilla Eryilmaz, and Ness B. Shroff}}
\newif\ifshowappendices
\showappendicestrue
\newif\ifdraftpagenumbers
\draftpagenumbersfalse
\ifdraftpagenumbers
  \usepackage{fancyhdr}
  \fancypagestyle{empty}{%
    \fancyhf{}
    
    \fancyfoot[C]{\small\thepage}
  }
\fi
\newtheorem{theorem}{Theorem}[section]
\newtheorem{proposition}[theorem]{Proposition}
\newtheorem{lemma}[theorem]{Lemma}
\newtheorem{corollary}[theorem]{Corollary}
\theoremstyle{definition}
\newtheorem{assumption}[theorem]{Assumption}
\theoremstyle{remark}

\crefname{assumption}{Assumption}{Assumptions}
\crefname{lemma}{Lemma}{Lemmas}
\crefname{proposition}{Proposition}{Propositions}
\crefname{corollary}{Corollary}{Corollaries}
\newcommand{\A}{\mathcal A}
\newcommand{\B}{\mathcal B}
\newcommand{\Oset}{\mathcal O}
\newcommand{\Hist}{\mathcal H}
\newcommand{\E}{\mathbb E}
\newcommand{\Prob}{\mathbb P}
\newcommand{\ind}{\mathbf 1}
\newcommand{\Unif}{\operatorname{Unif}}
\newcommand{\TV}{\operatorname{TV}}

\newcommand{\pos}[1]{[#1]_+}
\newcommand{\all}{\mathrm{all}}
\DeclareMathOperator*{\argmin}{arg\,min}

\title{Controlling Generative Sampling to Reduce Early-Horizon Regret in Bandits}
\author{%
  Ashutosh Soni\\
  Department of Electrical and\\
  Computer Engineering\\
  The Ohio State University\\
  Columbus, Ohio, USA\\
  \texttt{soni.117@osu.edu}
  \And
  Peizhong Ju\\
  Department of Computer Science\\
  University of Kentucky\\
  Lexington, Kentucky, USA\\
  \texttt{peizhong.ju@uky.edu}
  \AND
  Atilla Eryilmaz\\
  Department of Electrical and\\
  Computer Engineering\\
  The Ohio State University\\
  Columbus, Ohio, USA\\
  \texttt{eryilmaz.2@osu.edu}
  \And
  Ness B. Shroff\\
  Department of Electrical and Computer Engineering\\
  Department of Computer Science and Engineering\\
  The Ohio State University\\
  Columbus, Ohio, USA\\
  \texttt{shroff.11@osu.edu}
}
\date{}

\begin{document}
\maketitle
\begin{abstract}
When a discrete action space is too large to enumerate within the query budget, a learned generator can propose new actions from a small collection of evaluated examples. A generator operating over the full space, however, can spend queries on poor proposals. We introduce ARC-GO (\textbf{A}daptive \textbf{R}egion \textbf{C}ontrol for \textbf{G}enerative sampling with \textbf{O}nline feedback), a policy that decides where to generate. It compares the full space with regions around previously observed rewarding actions, scoring each region by its observed rewards and a count-based allowance for imperfect generation. A shared reward-weighted model learns across overlapping regions, and fresh exploration keeps the policy able to discover promising actions elsewhere. We implement the policy with discrete flow matching and discrete diffusion. In warm-start simulations with deterministic rewards on LatentCode, MovieLens slates, and TFBind8, ARC-GO reduces mean cumulative regret at the final query by 13--45\% relative to the corresponding unconditioned generator across the six model--benchmark comparisons. We examine how the chosen regions change and how frequently the model proposes unseen actions. A conditional finite-horizon analysis explains when local proposal quality can compensate for restricting the search.
\end{abstract}

\section{Introduction}
\label{sec:introduction}

Suppose a recommender has tried a few five-movie slates and found one
that does well. If rewards are fixed, it could show that slate again and
collect the same reward. It could also replace one movie and see how
the new slate does. A successful change gives the recommender a better
slate to use in later rounds. If the change makes the slate worse, the
recommender has spent a round earning less than it already knew how to
earn. All it gets back is a score for the whole slate, with no separate
feedback for the movies in it \citep{swaminathan2017slate}.

In our MovieLens simulation, there are more than two million ways to
choose five distinct movies from a catalogue of fifty, and the learner
gets $5{,}000$ online queries. It starts with a small archive of
slates that have already earned positive rewards. The archive is
supplied to all methods before the online budget begins. Even with
this head start, the learner can evaluate only a small fraction of the
slates. UCB1 with an index for each slate is still making first visits
at the end of the experiment \citep{auer2002}. Replay takes the best
slate found so far and uses it again between exploration queries.
That can work well if the archive or an early query turns up a good
slate. How can the learner use the slates it has already evaluated to
make the next unfamiliar slate worth trying?

A generative model gives us one way to do this. We train it on complete
slates and give more weight to those that earned higher rewards. If
several of those slates share movies, the model can learn to propose
combinations containing some of the same movies, including combinations
that have never been evaluated.

We first ask whether it helps to generate proposals across the full
action space. We use two discrete generative models, discrete flow
matching (DFM) and discrete diffusion (DDiff), to learn from evaluated
actions. The unconditioned generators take only state and time as inputs
and generate over the full action space. On binary LatentCode, both finish
with lower mean cumulative regret than UCB1 initialization and replay
under the tested exploration schedules
(Figure~\ref{fig:global_generation}).

Can a generator make better use of the same query budget by changing
where it samples as rewards come in? Consider a slate for which several
one-movie substitutions have already worked well. We could ask the
generator for another slate within one swap of that slate. Its
proposals would then keep at least four of the five movies, and it
would have examples of rewarding combinations within that neighborhood.
The same restriction would exclude every slate that requires two or more
swaps. Suppose the learner later finds a good slate several swaps away.
There is now a second neighborhood
worth considering, even if the first one still contains the best slate
seen so far. A larger neighborhood around either slate is another
option, as is sampling from all valid slates. Which choice makes
sense depends on what the learner has found in each region and how
well the generator can sample there. Finding a useful region early
gives the learner more rounds to benefit from it. Cumulative regret
includes the reward lost while searching, even if the learner
eventually finds a good slate.

We introduce ARC-GO (\textbf{A}daptive \textbf{R}egion \textbf{C}ontrol
for \textbf{G}enerative sampling with \textbf{O}nline feedback) to
make this decision as observations arrive. Candidate regions are
neighborhoods of different sizes around actions that have earned
positive rewards, together with the full space. The score for a local
region uses its best observed reward and an allowance for how far the
generator's mean proposal reward may fall below the best reward in the
region. The allowance decreases with the number of distinct
positive-reward actions available at training, accounting for region
size. A high-reward observation can make a region attractive right
away, while learning to generate there may take more examples.

One model takes the selected region as input. For the slate example,
the input specifies a center slate and how many swaps are allowed from
it. An evaluated slate can belong to several regions and can be used
to train the model under each of those conditions. The model can
therefore learn about a newly formed region from observations already
in the archive. The policy also reserves some rounds for full-space
sampling and gives fresh exploration queries a chance to reach unseen
actions outside the selected region. Those queries provide new examples
for training.

The second set of experiments measures what ARC-GO adds to
unconditioned generation. We run ARC-GO with both DFM and DDiff.
On four-category LatentCode, MovieLens, and TFBind8, we compare each
implementation with its unconditioned counterpart using the same
initial archive, online budget, and probability of a fresh exploration
query. Rewards are deterministic in these comparisons.
Across these six comparisons, ARC-GO reduces mean cumulative regret by
17--32\% at query $1{,}000$ and by 13--45\% at the final query.
We also examine where ARC-GO
samples, how often its proposals are new, and how much reward those
new proposals earn.

The finite-horizon bound quantifies the benefit of reaching a competitive
regional score early under a proposal-quality assumption. An exact-sampler
example shows when that benefit can outweigh the initial search cost.

\section{Related Work}
\label{sec:related_work}

\paragraph{Bandits and combinatorial actions.}
Reservoir and infinitely many-armed bandits allocate queries across a
subset of available actions \citep{wang2008infinite,carpentier2015infinite}.
Linear and metric bandit methods share information through assumptions on
the reward function \citep{abbasi2011linear,bubeck2011xarmed}.
Combinatorial semi-bandits can observe component outcomes for a selected
set and use them to estimate item-level rewards \citep{kveton2015comb}.
Here, the learner observes a scalar for the entire configuration and uses
the representation to learn a proposal distribution. Hamming or swap
distance defines where proposals may be generated. The analysis uses a
condition on the resulting sampler's rewards rather than a smoothness
condition on neighboring rewards.

\paragraph{Local search in large spaces.}
TuRBO uses local surrogate models in continuous trust regions
\citep{eriksson2019turbo}. CASMOPOLITAN adapts trust regions for
categorical and mixed inputs, and Bounce combines trust regions with
nested embeddings for high-dimensional combinatorial and mixed spaces
\citep{wan2021casmopolitan,papenmeier2023bounce}. In ARC-GO a region
is a condition for a single generator shared across the action space.
The policy compares candidate regions, including the full space, using
both their reward evidence and the quality of proposals it expects
the generator to make there.

\paragraph{Reward-directed generators.}
Distribution-based optimization and adaptive sampling learn to propose
rewarding candidates \citep{igo2017,brookes2019cbas}. Related examples
include GFlowNets, offline reward-conditioned diffusion, and guided
discrete diffusion for sequence optimization
\citep{bengio2021gflownet,jain2022bioseq,krishnamoorthy2023ddom,gruver2023guided}.
Online diffusion and reward-weighted flow matching adapt a generator
using reward feedback \citep{uehara2024seiko,fan2025}. In discrete
reinforcement learning, \citet{ma2026discretediffusion} fit a diffusion
policy to a mirror-descent target, DoMinO uses policy gradients on the
DFM sampling process \citep{su2026domino}, and DRIFT studies
offline-to-online fine-tuning with path-space regularization and candidate
sets \citep{khan2026drift}. Our question is how to allocate a limited
number of black-box queries across regions when one generator can propose
actions in each of them.

\section{Problem Setup}
\label{sec:setup}

An action is a complete discrete configuration. For the main
development, let $\mathcal X=\{0,\ldots,Q-1\}$ be $Q\ge2$ categorical
labels with no numerical ordering and let $\A=\mathcal X^d$, so
$N=|\A|=Q^d$. A query evaluates a single action and returns its scalar
reward. We use Hamming distance to organize categorical actions into
regions. The MovieLens experiment instead uses fixed-cardinality sets of
movies and swap distance. We describe that implementation in
Appendix~\ref{app:movielens_setup}; the Hamming-space guarantees use the
Cartesian setup.

All methods begin with the same fixed warm-start dataset $\mathcal D_0$.
It contains rewards for $1\le m_0<N$ distinct actions, all with positive
mean reward. ARC-GO uses these observations to initialize the generator
and supply its initial candidate centers. The online budget starts
after the warm-start data are available. Let $\Oset_0$ be the initial action
set, $\A_0=\A\setminus\Oset_0$ the initially unobserved actions, and
$N_0=N-m_0$. The short-horizon regime is $T\ll N_0$, with
$1\le T\le N_0$ in the analysis.

An unknown mean reward function $\mu:\A\to[0,1]$ assigns a reward to
each action. At round $t$, the learner selects
$A_t\sim\pi_t(\cdot\mid\Hist_t)$ and observes scalar feedback $Y_t$,
with $\E[Y_t\mid\Hist_t,A_t]=\mu(A_t)$. There is no feedback for
individual coordinates or unqueried actions. We use deterministic feedback
$Y_t=\mu(A_t)$ for the main experiments and analysis; a low-noise variant
is in Appendix~\ref{app:stochastic_feedback}. Before round $t$, the
history $\Hist_t$ contains the initial data, earlier queries and rewards,
and the policy's state and past randomness. The observed-action set is
$\Oset_t=\Oset_0\cup\{A_s:1\le s<t\}$ and $\mathcal D_t$ stores one
action--reward pair per distinct observed action.

Every query costs one round, including a repeat. The objective is to
maximize expected cumulative reward, or equivalently minimize expected
cumulative regret, with $\mu^\star=\max_{a\in\A}\mu(a)$ and
\begin{equation}
 R_T=\E_\pi\!\left[\sum_{t=1}^T\bigl(\mu^\star-\mu(A_t)\bigr)\right].
 \label{eq:regret}
\end{equation}

\section{Full-Space Generative Sampling}
\label{sec:generative_learning}

The generator turns evaluated action--reward pairs into a distribution
for proposing complete actions. Its training target places more
probability on higher-reward actions. To propose an action, the model
starts from a simple source distribution and applies learned
transitions. DFM and DDiff implement this same interface
\citep{gat2024,austin2021}. The full-space construction below shows
how to learn from the archive and fresh queries. ARC-GO uses the
same construction for each region in Section~\ref{sec:adaptive_control}.

\subsection{A Reward-Weighted Target Distribution}
\label{sec:global_target}
\label{sec:global_acquisition}

For $\kappa>0$, define the reward weight and target distribution
\begin{equation}
 w_\kappa(a)=e^{\kappa(\mu(a)-1)}-e^{-\kappa},\quad
 q_\kappa^+(a)=\frac{w_\kappa(a)}{\sum_{b\in\A}w_\kappa(b)}.
 \label{eq:global_target}
\end{equation}
Weights vanish at zero reward and increase with reward. At any finite
$\kappa$, every action with positive reward receives weight, with larger
$\kappa$ putting more emphasis on high rewards. The positive warm-start
observations ensure that the denominator is nonzero. Computing it would
require all rewards, so the target defines the objective the learner
estimates from its queries.

\subsection{Estimating the Training Objective from Queries}
\label{sec:global_objective}

Let $\phi$ denote the trainable parameters of the generative model.
For fixed $\phi$, write $P_\phi(a)$ for the probability that its sampling
procedure produces action $a$. This distribution includes randomness in
the source sample and any subsequent transitions. Training changes
$\phi$ and hence the distribution of generated actions.

For a training action $a$, let $\ell_\phi(a)$ be the model's expected
loss, averaging over the random times and intermediate or corrupted
states used during training. The reward-weighted objective is
\begin{equation}
 L(\phi)=\frac1N\sum_{a\in\A}w_\kappa(a)\ell_\phi(a)
 =Z_\kappa\,\E_{q_\kappa^+}\ell_\phi(A),
 \label{eq:global_poploss}
\end{equation}
where $Z_\kappa=N^{-1}\sum_{a\in\A}w_\kappa(a)>0$ does not depend
on $\phi$. Reward weighting is therefore equivalent to training
on the target distribution, up to a constant factor. DFM and DDiff
implementations are in Appendix~\ref{app:generative_implementations};
useful generalization still depends on the model and reward structure.

Adaptive queries change which actions enter the archive. A loss
computed on that archive alone can overrepresent actions the policy
already tends to choose. To recover the objective in expectation,
we split the sum in \eqref{eq:global_poploss} into its observed and
unobserved parts. On a fresh exploration round, $h_t$ is the known
distribution used to draw $A_t$, with positive probability for
every unobserved action. The loss estimate is
\begin{equation}
 \frac{1}{N}\left[
   \sum_{a\in\Oset_t} w_\kappa(a)\ell_\phi(a)
   + \frac{w_\kappa(A_t)\ell_\phi(A_t)}{h_t(A_t)}
 \right].
 \label{eq:main_fresh_estimator}
\end{equation}
The first term uses the pre-query archive. In the second, the
probability of drawing each unobserved action cancels its inverse
weight in expectation. The estimate therefore has mean $L(\phi)$
at fixed pre-draw parameters. This is a finite-pool correction
used in active learning and active testing, applied here to the
reward-weighted endpoint loss \citep{farquhar2021active,kossen2021testing}.
Appendices~\ref{app:global_acquisition_details} and
\ref{sec:importance_alignment} give the minibatch version and its
gradient identity. Generalization to unobserved actions depends
on the fitted model.

\subsection{Global Generation with Exploration}
\label{sec:global_policy}

Before round $t$, let $\phi_t$ be the model parameters learned from
the available data and write $P_t(a)=P_{\phi_t}(a)$ for the current
generation probabilities. For global exploration, take
$h_t=\Unif(\A\setminus\Oset_t)$, where $\Oset_t$ is the set of
actions already observed. Let $\epsilon_t\in[0,1]$ be the exploration
probability. With probability $1-\epsilon_t$, sample from $P_t$;
otherwise, draw a fresh action from $h_t$. Given the history $\Hist_t$,
the action-selection distribution is
\begin{equation}
 \pi_t^{\mathrm{glob}}(a\mid\Hist_t)
 =(1-\epsilon_t)P_t(a)+\epsilon_t h_t(a).
 \label{eq:global_policy}
\end{equation}
Exploration rounds update the model with the corrected loss; every
queried reward enters the shared dataset for later updates. Each selected
action, including a repeat, consumes one query.
Appendix~\ref{app:global_sampling_algorithm} gives the pseudocode.

\subsection{Full-Space Generation on Binary LatentCode}
\label{sec:global_generation_experiment}

We first test the full-space policy on binary LatentCode, where a
query evaluates one of $2^{15}$ binary vectors. Reward is concentrated
within two coordinate changes of hidden codewords. The two generators
learn from evaluated actions and draw their proposals from the full
space. UCB1 spends this budget drawing unseen actions, and
$\epsilon$-greedy replay returns to the best observed action between
fresh queries. All four policies receive the same $64$ evaluated actions
to start and make $10{,}000$ online queries. Appendix~\ref{app:setup_q2d15}
gives the benchmark and training settings.

\begin{figure}[!htbp]
 \centering
 \captionsetup[subfloat]{farskip=0pt,nearskip=2pt,captionskip=2pt}
 \subfloat[Unconditioned DFM\label{fig:global_generation_dfm}]{%
  \includegraphics[width=0.48\linewidth]{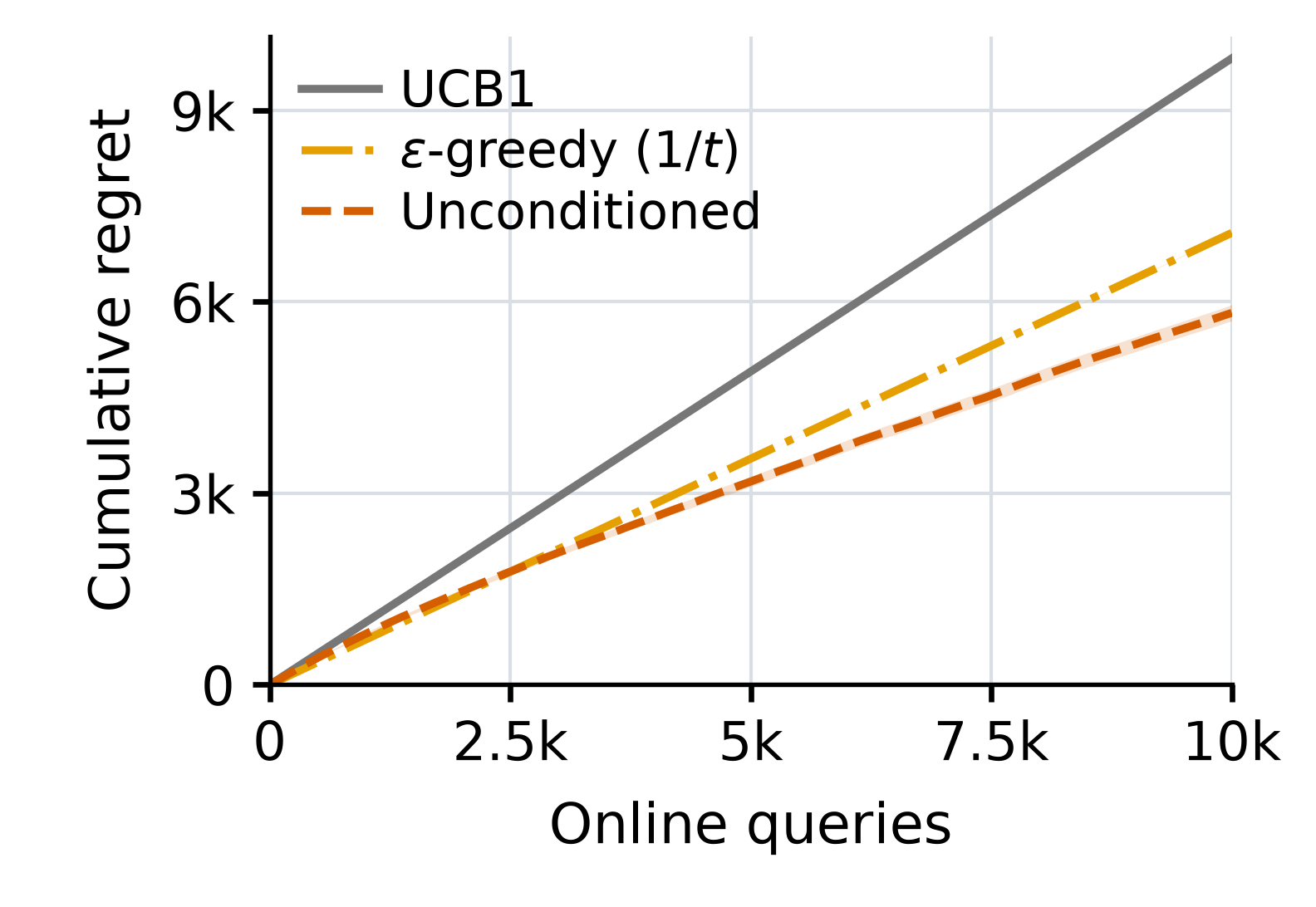}}\hfill
 \subfloat[Unconditioned DDiff\label{fig:global_generation_ddiff}]{%
  \includegraphics[width=0.48\linewidth]{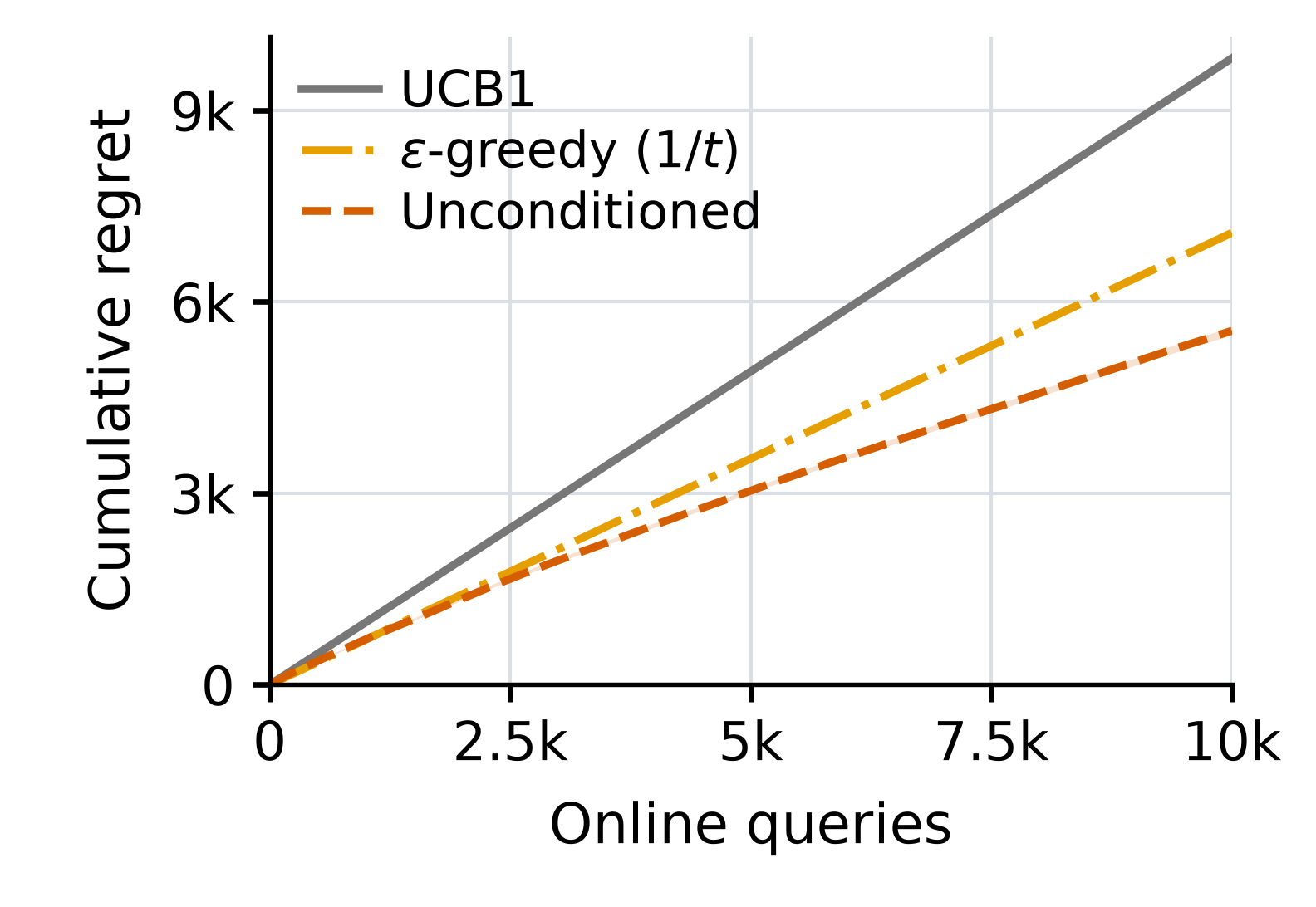}}
 \caption{Full-space generation on binary LatentCode ($Q=2$, $d=15$).
 Curves show mean cumulative regret over $20$ seeds with one-standard-error
 bands. UCB1 remains in initialization throughout the horizon. DFM and
 DDiff use fresh exploration at rate $t^{-1/4}$, and $\epsilon$-greedy
 replay uses $1/t$.}
 \label{fig:global_generation}
\end{figure}

In Figure~\ref{fig:global_generation}, final mean cumulative regret
is $5{,}829$ for unconditioned DFM and $5{,}547$ for unconditioned DDiff,
compared with $9{,}818$ for UCB1 initialization and $7{,}082$ for replay.
The generators explore at rate $t^{-1/4}$, and replay explores at
$1/t$. The result compares the full policies under these schedules
and shows that full-space generation can be useful on this landscape.

\FloatBarrier

\section{The ARC-GO Policy}
\label{sec:adaptive_control}

On binary LatentCode, the learner might find several rewarding
vectors that differ by only a few coordinates. Those observations
give the generator examples from one neighborhood early in the run.
If a later query finds a rewarding vector far away, the learner has
another neighborhood to try. Where to generate can therefore change
as rewards come in.

ARC-GO adds this choice to the full-space policy in
\eqref{eq:global_policy}. Before drawing a proposal or making a fresh
exploration query, it selects a local region or the full space. The
same model can generate under any of these conditions. Each queried
reward can affect the next region choice, and fresh exploration supplies
the new observations used for training updates.

\subsection{Regions and Shared Information}

For categorical actions, Hamming balls let us vary location through a
center $c$ and scale through a radius $\rho$. With
$d_H(a,c)=\sum_{j=1}^d\ind\{a^j\ne c^j\}$, define
\begin{align}
 B(c,\rho)&=\{a\in\A:d_H(a,c)\le\rho\},\\
 W_{d,Q}(\rho)&=|B(c,\rho)|=\sum_{j=0}^{\rho}\binom dj(Q-1)^j.
\end{align}
Fix a radius menu $\mathcal R\subseteq\{1,\ldots,d-1\}$. Before round
$t$, form balls around observed positive-reward actions and include the
full space:
\begin{align}
 \B_t&=\{B(c,\rho):c\in\Oset_t,\ \mu(c)>0,\ \rho\in\mathcal R\}\cup\{\A\}.
\end{align}
Write $B^{\all}=\A$, with radius label $d$. The distance specifies
which actions belong to a region. To score each region, define
\begin{align}
 M_t&=\max_{a\in\Oset_t}\mu(a),\qquad
 V_t(B)=\max_{a\in\Oset_t\cap B}\mu(a),\\
 N_t^+(B)&=|\{a\in\Oset_t\cap B:\mu(a)>0\}|.
\end{align}
Here $M_t$ and $V_t(B)$ are the global and regional observed best
rewards, while $N_t^+(B)$ counts distinct positive observations. Each
observation contributes to every containing region; repeated queries and
optimizer steps do not increase the count. Newly formed regions therefore
inherit information from the shared dataset.

The experiments retain a subset of positive observations as centers. A
new center must lie farther than a prescribed distance from every
retained center. All observations still enter the shared dataset and
contribute to every ball that contains them. The selected center and
radius condition the sampler, and the terminal decoder enforces
feasibility in the selected region.

Let $P_t(\cdot\mid B)$ denote the resulting proposal distribution,
including sampling and terminal decoding. Training
extends the global reward-weighted target to
$q_{\kappa,B}^+(a)\propto w_\kappa(a)\ind\{a\in B\}$, using regional
acquisition correction (Appendix~\ref{sec:regional_learning}). The target
specifies the desired distribution; the next assumption describes the
reward quality achieved by the learned sampler.

\subsection{Estimating Proposal Quality}
\label{sec:proposal_score_main}

For a region $B$ with radius label $\rho$, the score uses the proposal
allowance $G_t(B)=g_\rho(n)$. In the analysis, $n=N_t^+(B)$ is the
current count of distinct positive-reward actions in $B$. In the experiments,
$n=\widetilde N_t^+(B)$ is the count recorded at the last model update.
The runs use the curve
\begin{equation}
 g_\rho(n)=f_\rho+(1-f_\rho)(1+n/\tau_\rho)^{-\alpha},
 \qquad \tau_\rho=\tau_0 |B|^\beta .
 \label{eq:main_score_curve}
\end{equation}
The allowance starts at one and decreases toward $f_\rho$.
Section~\ref{sec:experiment_protocol} gives the parameters used in the
regret comparisons.

The count tracks how many different actions supply positive
training weight within $B$. A zero reward contributes zero weight to
the endpoint loss, and a repeat of a deterministic evaluation adds no
new action--reward pair. At the same positive count, the examples may
cover a larger fraction of a small ball than of a larger one. The
scale $\tau_\rho=\tau_0|B|^\beta$ models this difference. When
$\beta>0$, larger regions require more positive examples for the
same fractional reduction above the floor. How well the examples
cover the rewarding parts of the region also matters at a fixed count.

The floor has a separate motivation. Let $\mu_B^\star$ be the best
reward in $B$ and let $Z_t(B)=\mu_B^\star-\mu(A_t^G(B))$ be the gap of
a decoded proposal from $P_t(\cdot\mid B)$. Even an exact sampler from
the reward-weighted target can draw suboptimal actions with positive
weight. If $b_\kappa^+(B)$ is the mean reward gap of that target, then
bounded rewards give
\begin{equation}
 \E[Z_t(B)\mid\Hist_t]
 \le b_\kappa^+(B)+\operatorname{TV}\!\left(
 P_t(\cdot\mid B),q_{\kappa,B}^+\right).
 \label{eq:adaptive_quality_interpretation}
\end{equation}
The target gap can persist as we collect data. Better denoising or
posterior prediction can reduce the second term.
Appendix~\ref{app:quality_learning} relates the DDiff variational
loss and the DFM posterior error at sampling steps to the quality of
the decoded proposals. Finite-sample analyses give such links under
specific training and sampling conditions
\citep{wan2026generator,srikanth2026discrete}. Empirical scaling laws
motivate a power-law decay \citep{hestness2017,kaplan2020,henighan2020}.
The rate in terms of distinct positive observations also depends on
coverage under adaptive acquisition and on how well the shared model
fits each region.

The theory assumes $\E[Z_t(B)\mid\Hist_t]\le G_t(B)$ for every candidate
region and reachable history (Appendix~\ref{sec:proposal_quality}).
Section~\ref{sec:empirical_envelope} checks the proposed curve family
in a controlled study. The curves in the main regret comparisons are
fixed scores with the settings in Section~\ref{sec:experiment_protocol}.

\subsection{Adaptive Sampling Policy}

A region can be easy to generate in and still contain poor actions.
Let $D_t(B)=M_t-V_t(B)$ be the shortfall of the best reward observed
in $B$ relative to the best reward observed anywhere. Let $C_t$ account
for the gap from that incumbent to the unknown global optimum. The
experiments take $C_t=1-M_t$, using the reward ceiling of one.
The analytical version can tighten this allowance using prior global
proposals and a separate conditional tail premise
(Appendix~\ref{sec:seed}).
For local regions $B\ne B^{\all}$ and the full space, respectively, use the scores
\begin{align}
 U_t(B)&=\min\{1,C_t+D_t(B)+G_t(B)\},
 \label{eq:main_local_score}\\
 U_t(B^{\all})&=G_t(B^{\all}).
 \label{eq:main_global_score}
\end{align}
The first two terms bound the gap from the global optimum to the
region's observed best reward. The third bounds the generator's mean
gap from the regional optimum under the proposal-quality assumption. Let
$\bar\mu_t(B)=\E[\mu(A_t^G(B))\mid\Hist_t]$. When the allowances hold,
\begin{align}
 \mu^\star-\bar\mu_t(B)
 &= (\mu^\star-M_t)+(M_t-V_t(B))+(V_t(B)-\bar\mu_t(B)) \notag\\
 &\le C_t+D_t(B)+G_t(B)
 \label{eq:main_generation_decomposition}
\end{align}
since $V_t(B)\le\mu_B^\star$. For the full space, the proposal gap is
already measured from the global optimum, so only the generator term
is needed. This decomposition applies to generation rounds.

\paragraph{Example.}
With the experimental choice $C_t=1-M_t$, the local score before
clipping is $1-V_t(B)+G_t(B)$. Suppose a ball with observed best
reward $0.75$ has proposal allowance $0.10$. Its score is $0.35$.
A narrower ball can have a smaller proposal allowance, say $0.05$,
and still score worse if its observed best is only $0.56$ (score
$0.49$). If the full-space score is $0.43$, the first ball wins.
An observation in an overlap can change the scores of both balls.
These numbers illustrate one decision; they are unrelated to the
reported experiments.

\paragraph{A round of the policy.}
Choose the lowest-scoring region, favoring the full space in a tie.
With probability $\xi_t$, use the full space regardless of the score.
This reserves opportunities for global generation. Independently,
choose a fresh exploration query with probability $\epsilon_t$.
On that branch, draw uniformly among unseen actions in the selected
region with probability $1-\gamma$, and uniformly among all unseen
actions with probability $\gamma>0$. If the selected region has no
unseen actions, draw globally. The resulting acquisition probability
$h_t$ is known by construction \eqref{eq:controlled_fresh_law}. Its
global component makes the loss correction possible and lets the
policy discover actions outside the current region.

On the generation branch, draw one proposal from the model conditioned
on the selected region and query it, allowing repeats. Each branch
spends one query. A newly observed positive reward can provide a
candidate center on either branch.

\paragraph{Learning beyond the queried region.}
A fresh query triggers an update of the shared model. The update
samples training conditions from the candidate family, separately
from the region used to acquire the action. For each training
condition, the archive supplies the known part of the loss, and the
fresh draw contributes its inverse-probability-weighted loss if it
lies in that condition. The same fresh observation can therefore
support training under several conditions. Even when a generator
proposal triggers no update at the time of the query, its reward
can guide region selection and enters the archive used on later
updates. The executed policy keeps the counts used for the proposal
allowance tied to the last model update while refreshing observed
best rewards as new actions are evaluated.

\begin{algorithm}[!tb]
\caption{ARC-GO}
\label{alg:controlled_sampling}
\small
\begin{algorithmic}[1]
\Require Initial data $\mathcal D_0$, budget $T$, region menu, score curves,
shared generator, and exploration settings $(\epsilon_t,\xi_t,\gamma)$
\State Initialize the model, archive, region family, and score state
\For{$t=1,\ldots,T$}
 \State Score local and global regions using \eqref{eq:main_local_score}--\eqref{eq:main_global_score}
 \State Choose the best-scoring region; use the full space with probability $\xi_t$
 \State Independently choose fresh exploration with probability $\epsilon_t$
 \If{exploring}
  \State Draw a fresh action from $h_t$ in \eqref{eq:controlled_fresh_law}
 \Else
  \State Generate an action from the shared model conditioned on the selected region
 \EndIf
 \State Query the action once and reveal its reward
 \If{exploring}
  \State Update the shared model from the pre-query data and the weighted fresh loss
 \EndIf
 \State Store a newly observed action and refresh selection state for the next round
\EndFor
\end{algorithmic}
\end{algorithm}

Algorithm~\ref{alg:controlled_sampling} shows the common round.
Appendix~\ref{app:adaptive_control_details} gives the detailed update,
tie-breaking, and optional certificate bookkeeping.
Appendix~\ref{app:center_reduction} describes how to retain a smaller
set of centers while keeping observations from every query.

\FloatBarrier
\section{Evaluating Region Control}
\label{sec:experiments}

We measure the effect of adding ARC-GO to full-space generation by
comparing each implementation with its unconditioned counterpart at
the same fresh-query rate. We then examine where ARC-GO samples and
what it proposes.

\subsection{Benchmarks for Region Control}
\label{sec:benchmark_setups}

The main comparisons use three fixed reward functions on spaces of
vectors, sets, and sequences. The learner knows the action
representation and observes the reward of each action it queries.
The representation gives ARC-GO a way to define neighborhoods.
ARC-GO uses the queried rewards to identify promising neighborhoods. Table~\ref{tab:main_benchmarks} summarizes the
spaces, starting rewards, and online budgets.

\begin{table}[!htbp]
 \centering
 \caption{Benchmarks for the region-control comparisons. The
 positive fraction refers to all valid actions. The initial archive
 contains $64$ actions in the reward band shown for each benchmark.}
 \label{tab:main_benchmarks}
 \small
 \setlength{\tabcolsep}{4pt}
 \begin{tabular}{@{}lrlrrr@{}}
  \toprule
  Benchmark & Actions & Distance & Positive & Initial band & Queries \\
  \midrule
  LatentCode & $1{,}048{,}576$ & Hamming & $2.45\%$ & $[0.08,0.30]$ & $10{,}000$ \\
  MovieLens & $2{,}118{,}760$ & Swap & $36.19\%$ & $[0.10,0.30]$ & $5{,}000$ \\
  TFBind8 & $65{,}536$ & Hamming & $20.43\%$ & $[0.08,0.30]$ & $10{,}000$ \\
  \bottomrule
 \end{tabular}
\end{table}

\paragraph{LatentCode.}
A query evaluates one length-$10$ vector over four categorical
symbols. The evaluator encodes $64$ latent codes into hidden centers
and applies a fixed coordinate permutation and symbol offsets.
An action more than two coordinates from every center earns zero.
Within two coordinates, the reward is the quality of the nearest
center, discounted according to which coordinates differ. Center
qualities vary, so some rewarding neighborhoods are more valuable
than others. The learner uses ordinary Hamming distance, counting
coordinate changes, and builds its own balls around observed positive
actions. Appendix~\ref{app:setup_q4d10} specifies the encoding and
reward map.

\paragraph{MovieLens.}
A query evaluates an unordered set $S$ of five different movies from
a fixed catalogue of $50$ movies rated by one MovieLens 32M user
\citep{harper2015movielens}. The catalogue contains $13$ movies rated
at least $4.5$ and $37$ below $4.5$. We simulate the slate reward by
averaging the five recorded ratings, taking the positive excess over
$3.5$, and dividing by $5-3.5$. A slate with mean rating $4.25$
returns $0.5$. Only this scalar is revealed for a query. The simulation
uses real individual ratings to construct deterministic feedback for
a full slate. A neighbor at distance one replaces one movie, and
the distance from a center $C$ is $5-|S\cap C|$. Both generators
decode to exactly five movies within the selected swap ball.
Appendix~\ref{app:movielens_setup} gives the catalogue and decoding
rules.

\paragraph{TFBind8.}
A query evaluates an ordered DNA sequence of eight bases. The
evaluator looks up its recorded normalized SIX6 score $s(x)$ in the
fixed Design-Bench TFBind8 table \citep{trabucco2022designbench}
and returns $\pos{s(x)-0.6}/0.4$. A score at or below $0.6$ gives
zero, and a score of $0.8$ gives reward $0.5$. The score table covers
all $4^8$ valid sequences and remains with the evaluator. The learner
sees rewards for queried sequences. Hamming distance counts how many
base substitutions turn one sequence into another.
Appendix~\ref{app:tfbind8_setup} documents the score table and its
preprocessing.

\subsection{Shared Protocol and Policy Comparisons}
\label{sec:experiment_protocol}

\paragraph{Starting data and query accounting.}
For each benchmark, the evaluator supplies a fixed archive of $64$
distinct actions, sampled uniformly from actions in the specified
reward band. The shared observations supply training data for
the generators and initial candidate centers for ARC-GO. This protocol
measures performance after the data are available. Finding the
starting actions could itself take many queries on a sparse landscape,
and that cost is outside the reported budgets. Each later action,
including a repeat, costs one query.

We use $20$ paired policy/model seeds within each benchmark. The
reward function and the archive are fixed across those seeds. All
three reward functions have an optimum of one, and the evaluator
computes cumulative regret at query $t$ as
$\sum_{s=1}^t(1-\mu(A_s))$. Curves report means and one standard error
over policy and model randomness on these fixed instances.
Sensitivity to the size and reward composition of the starting
archive remains open.

\paragraph{Generator comparison.}
Within each model family, ARC-GO and the unconditioned model use the
same reward weights ($\kappa=10$), optimizer settings, $200$
pretraining steps on the archive, and $20$ sampling steps per
proposal. Each uses one model update after a fresh exploration query
and records every distinct action for later updates. Both use the
fresh-query probability $\epsilon_t=t^{-1/4}$. The unconditioned
model generates over the full space and explores uniformly among
unseen actions. ARC-GO conditions on the chosen region and can use
local regions for exploration and training.

\paragraph{ARC-GO settings.}
The local radius menus are $1$--$9$ on LatentCode, $1$--$4$ on
MovieLens, and $1$--$7$ on TFBind8, with the full space always
available. The corresponding center thresholds are $1$, $1$,
and $2$. Both generator families use the same score parameters
in \eqref{eq:main_score_curve} ($\alpha=1$, $\beta=0.5$,
$\tau_0=1$, $f_\rho=0.1$). The experiments set $C_t=1-M_t$
and leave the optional certificate grid disabled. A probability
$\xi_t=0.5t^{-1/4}$ reserves full-space choices, and the fresh-query
mixture assigns weight $\gamma=0.1$ to global exploration. Full model
and training settings are in Appendix~\ref{app:main_dfm_settings}.

\subsection{Does Region Control Reduce Regret?}
\label{sec:main_results}

\begin{table}[!htbp]
\centering
\caption{Mean cumulative regret at the final query for unconditioned
generation and ARC-GO. Both policies within a generator family use
fresh exploration at rate $t^{-1/4}$. Entries are rounded means
over $20$ seeds. Lower regret is better.}
\label{tab:main_regret_summary}
\small
\setlength{\tabcolsep}{5pt}
\begin{tabular}{@{}lrrrrr@{}}
\toprule
 & & \multicolumn{2}{c}{DFM} & \multicolumn{2}{c}{DDiff} \\
\cmidrule(lr){3-4}\cmidrule(l){5-6}
Setup & Queries & Unconditioned & ARC-GO & Unconditioned & ARC-GO \\
\midrule
LatentCode & $10{,}000$ & $9{,}834$ & $5{,}426$ & $9{,}778$ & $5{,}404$ \\
MovieLens & $5{,}000$ & $2{,}315$ & $2{,}012$ & $2{,}282$ & $1{,}926$ \\
TFBind8 & $10{,}000$ & $7{,}527$ & $5{,}172$ & $6{,}938$ & $5{,}004$ \\
\bottomrule
\end{tabular}
\end{table}

\begin{figure}[!p]
 \centering
 \captionsetup[subfloat]{farskip=0pt,nearskip=2pt,captionskip=2pt}
  \subfloat[LatentCode: DFM\label{fig:regret_latentcode_dfm}]{%
   \includegraphics[width=0.48\linewidth]{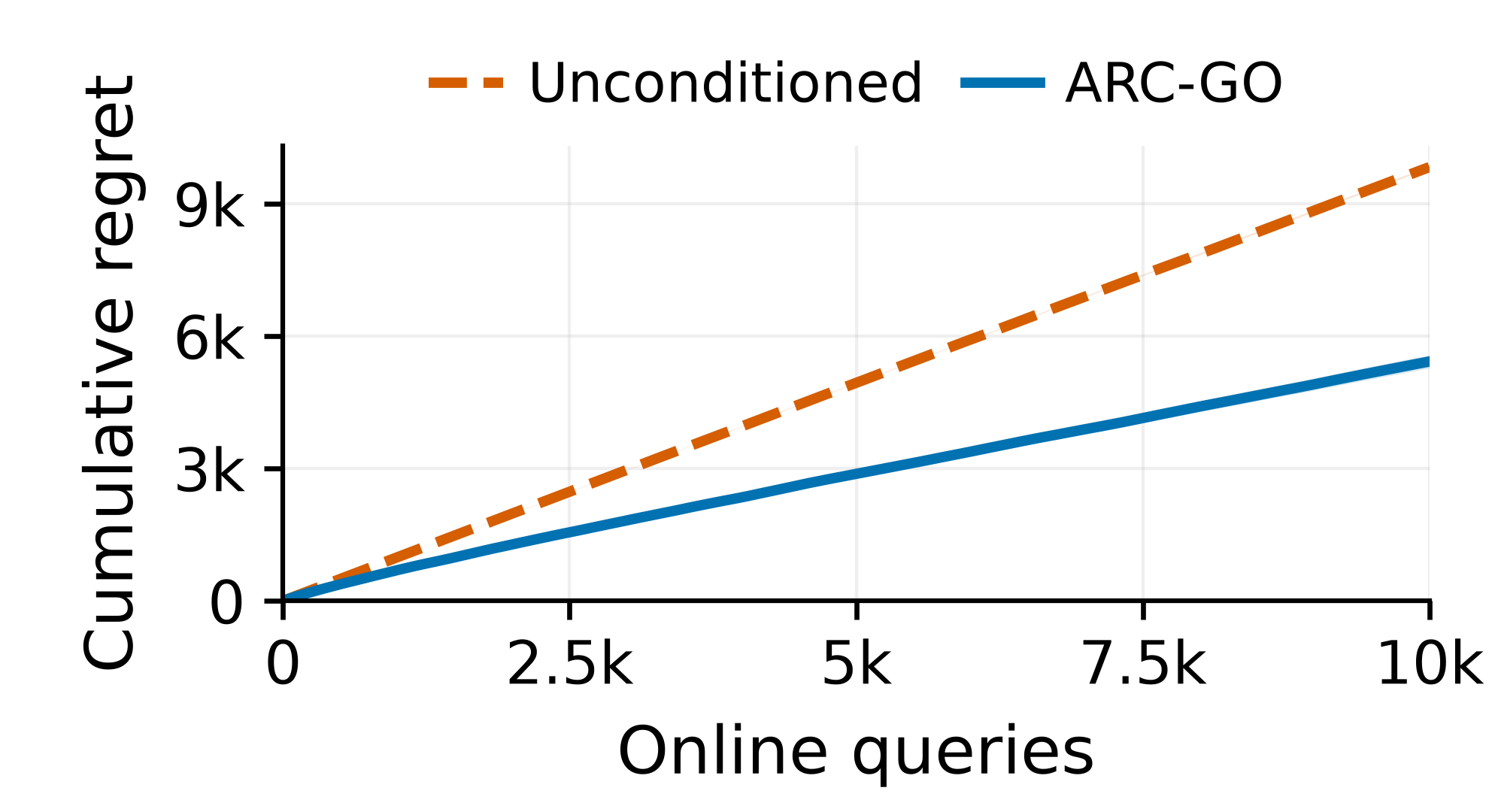}}\hfill
  \subfloat[MovieLens: DFM\label{fig:regret_movielens_dfm}]{%
   \includegraphics[width=0.48\linewidth]{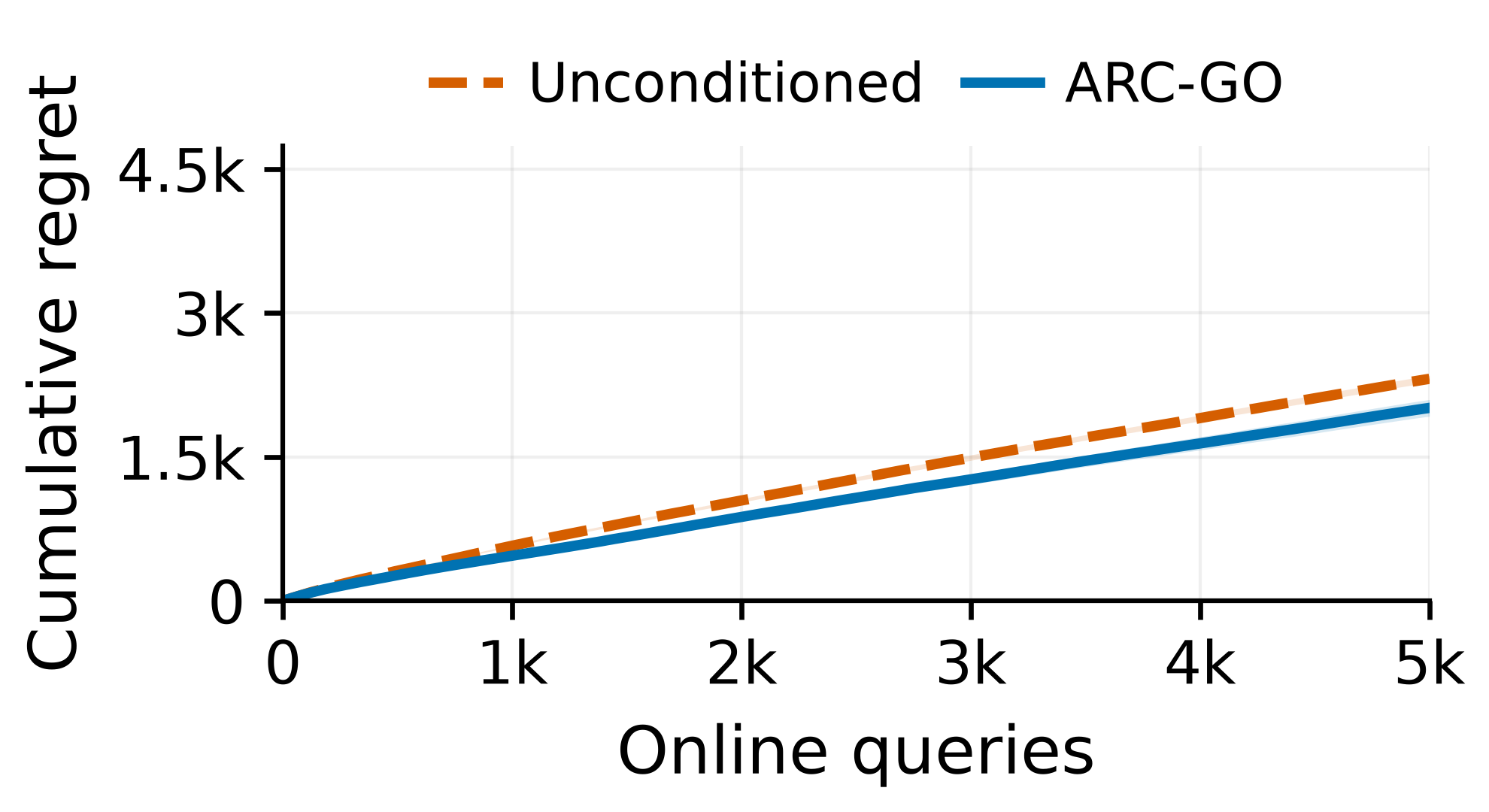}}\par
  \subfloat[TFBind8: DFM\label{fig:regret_tfbind8_dfm}]{%
   \includegraphics[width=0.48\linewidth]{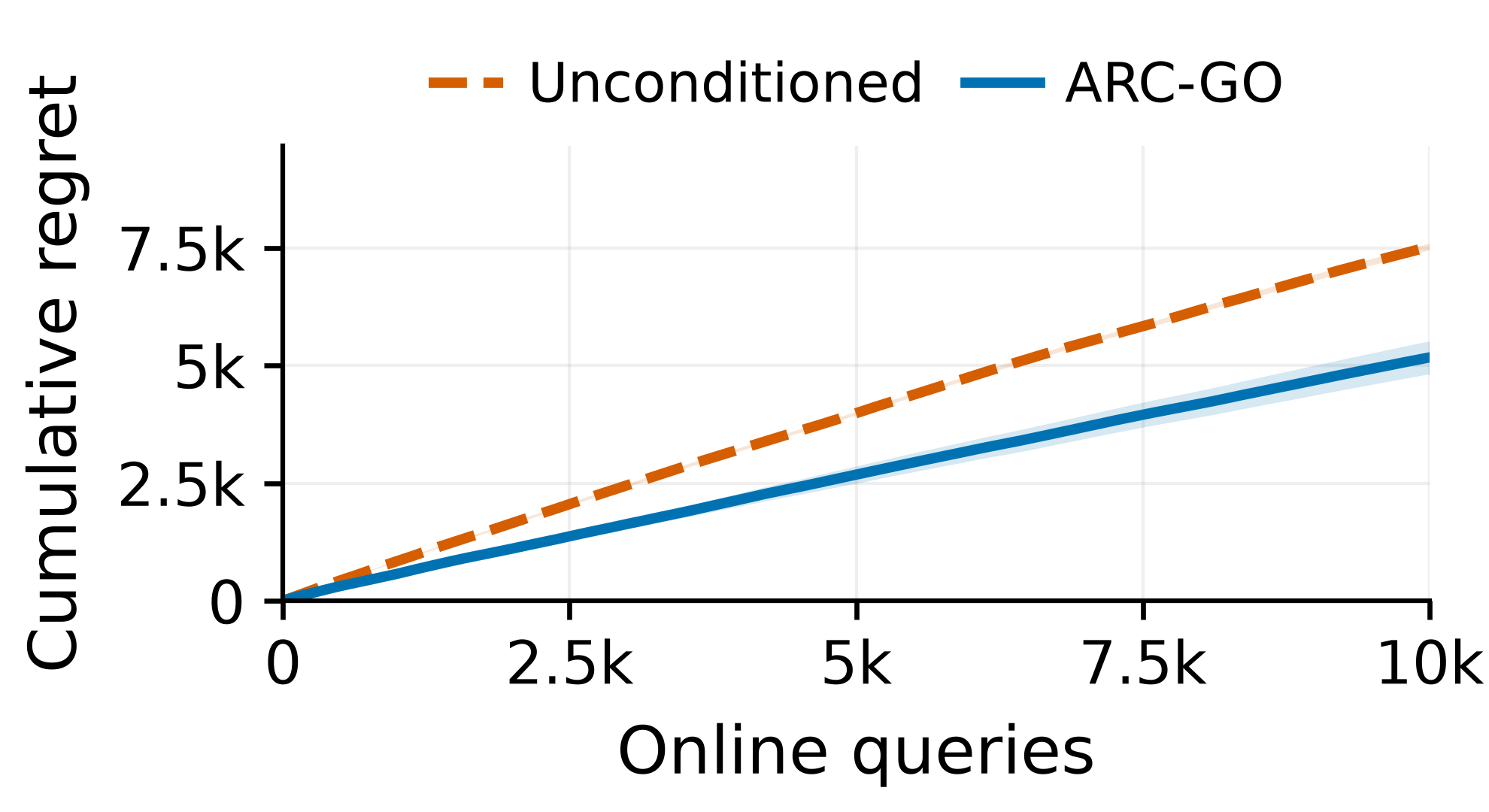}}
 \caption{Cumulative regret for ARC-GO and unconditioned DFM.
 Both use fresh exploration at rate $t^{-1/4}$. Curves show means
 and one-standard-error bands over $20$ paired seeds.
 Appendix~\ref{app:main_dfm_settings} gives the settings.}
 \label{fig:regret_dfm}
 \label{fig:movielens_regret}
\end{figure}

\paragraph{Comparison within each generator.}
ARC-GO reduces mean cumulative regret at query $1{,}000$ by $17$--$32\%$
across the six comparisons with unconditioned generators. In
Table~\ref{tab:main_regret_summary}, the final reductions on LatentCode,
MovieLens, and TFBind8 are about $45\%$, $13\%$, and $31\%$ for DFM and
$45\%$, $16\%$, and $28\%$ for DDiff. The trajectories appear in
Figure~\ref{fig:regret_dfm} and Appendix~\ref{app:ddiff_regret}, respectively.
With the same fresh-query probability, ARC-GO has lower mean final regret
than replay on LatentCode, and replay has lower mean final regret on
TFBind8. Appendix~\ref{app:matched_replay} reports both replay schedules
and the paired MovieLens intervals.

\begin{figure}[!p]
 \centering
 \captionsetup[subfloat]{farskip=0pt,nearskip=2pt,captionskip=2pt}
 \subfloat[LatentCode\label{fig:radius_selection_latentcode_dfm}]{%
  \includegraphics[width=0.48\linewidth]{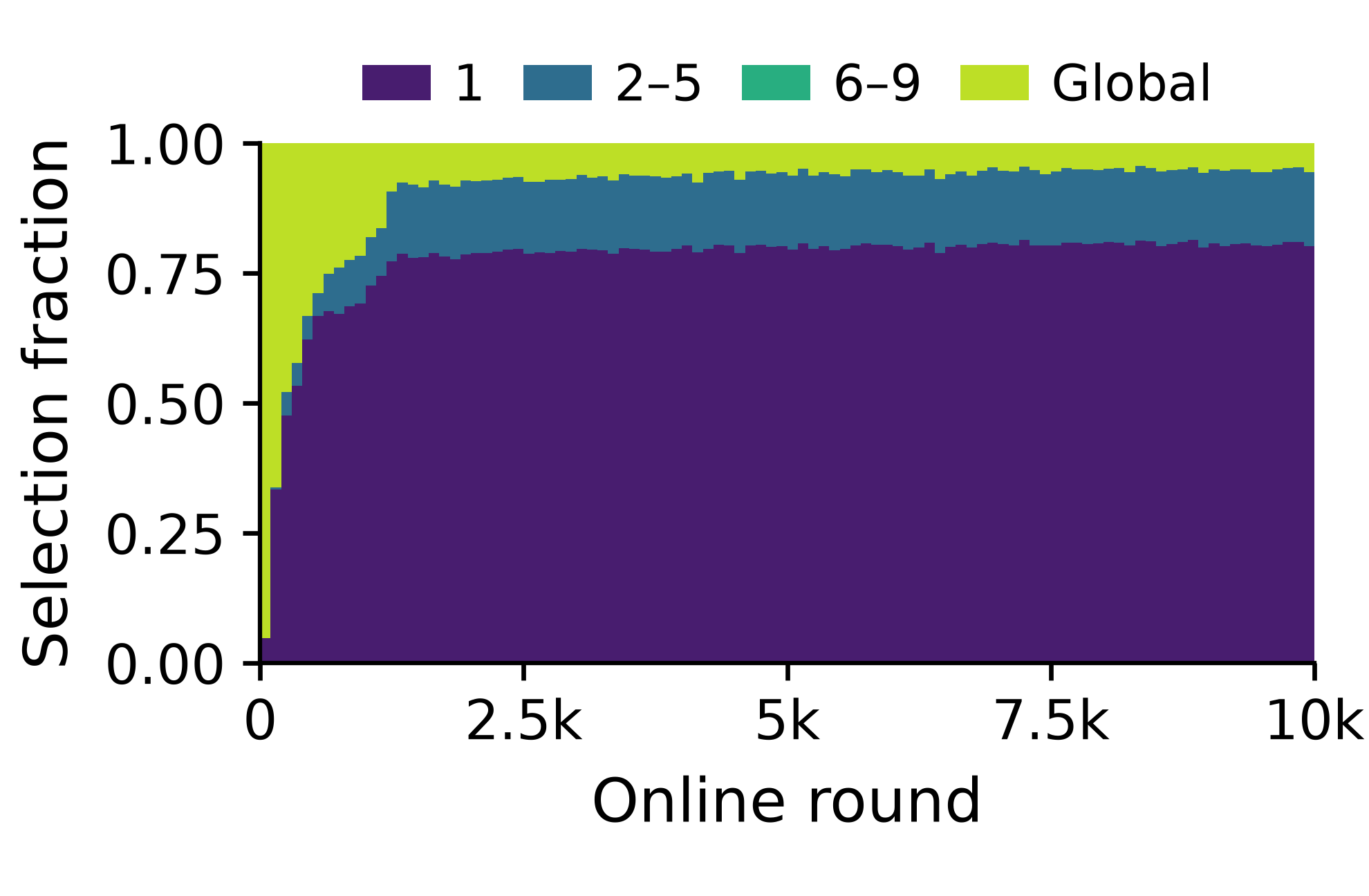}}\hfill
 \subfloat[MovieLens\label{fig:radius_selection_movielens_dfm}]{%
  \includegraphics[width=0.48\linewidth]{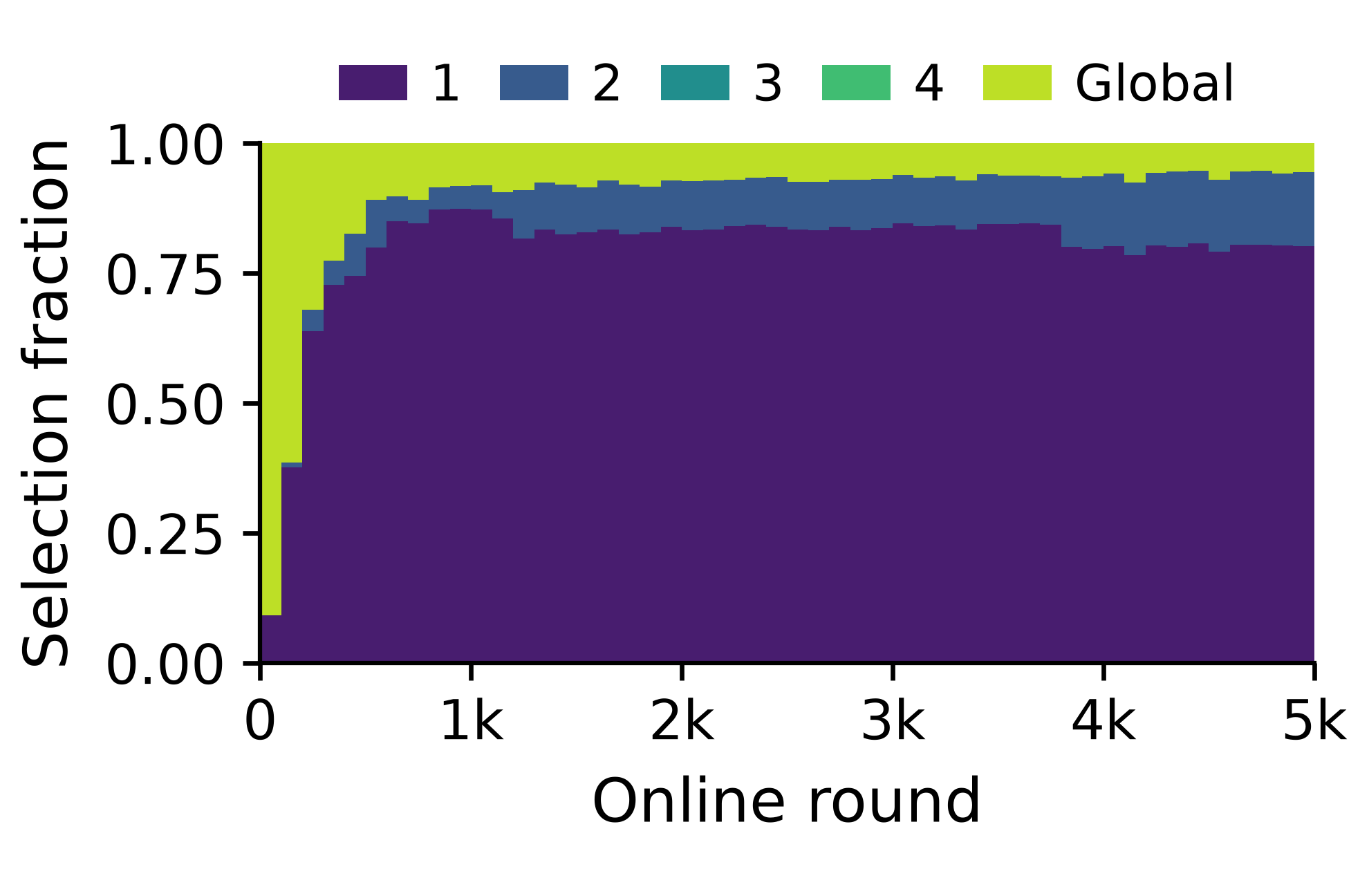}}\par
 \subfloat[TFBind8\label{fig:radius_selection_tfbind8_dfm}]{%
  \includegraphics[width=0.48\linewidth]{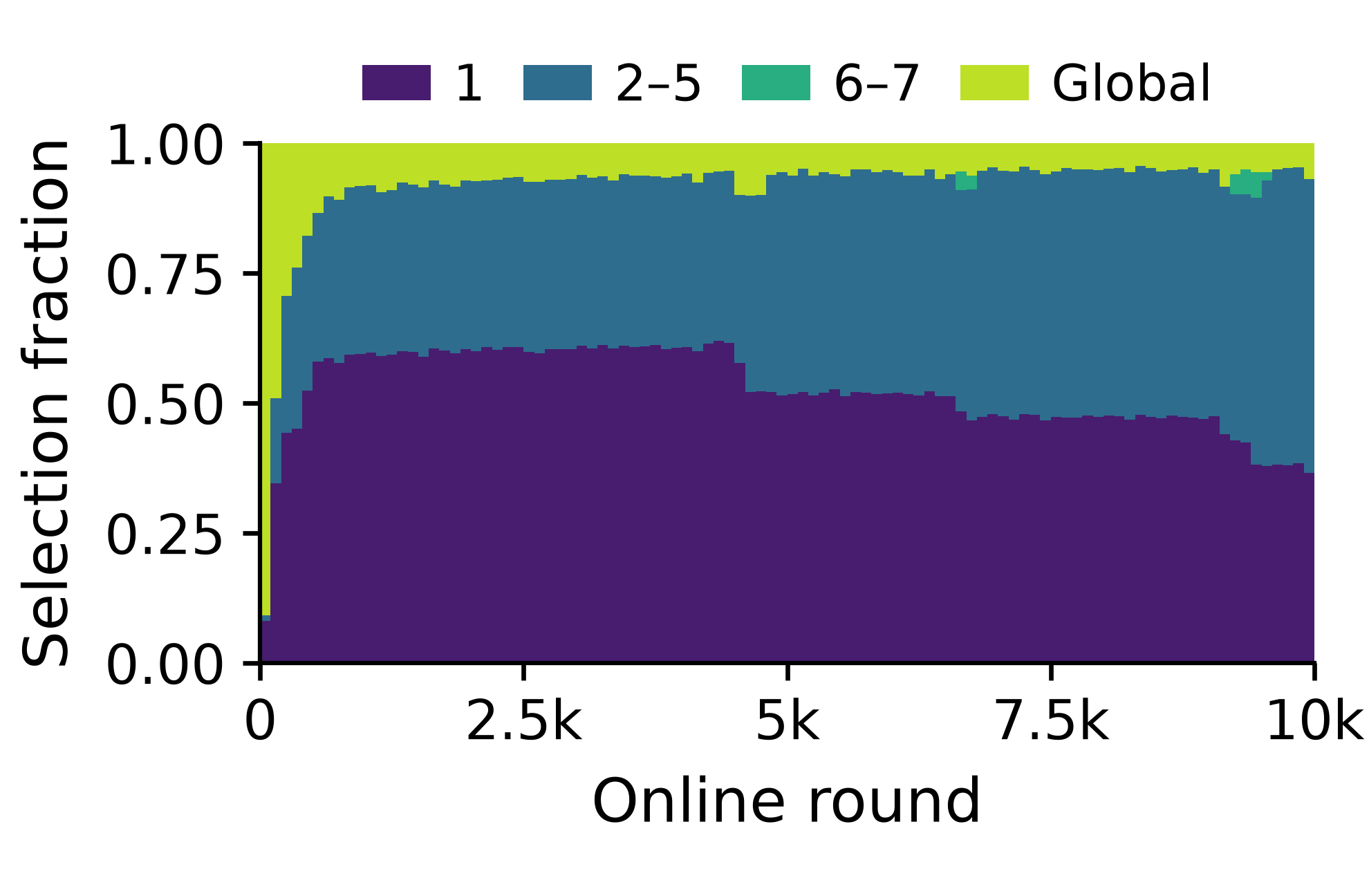}}
 \caption{Shares of ARC-GO region choices with DFM, pooled over $20$
 seeds in $100$-round windows. The shares count choices on both the
 generation and exploration branches. Choices are recorded after
 the reserved-global override and before any fresh-action fallback.
 See Appendix~\ref{app:main_dfm_settings} for the protocol.}
 \label{fig:radius_selection_dfm}
 \label{fig:movielens_radius_selection}
\end{figure}

\FloatBarrier
\subsection{Where Does the Policy Focus?}
Figure~\ref{fig:radius_selection_dfm} shows that ARC-GO with DFM
selects local regions more often in later windows, with different mixes of radii
across benchmarks. In the final $500$ rounds on TFBind8, for example,
radii $2$--$5$ account for about $56\%$ of selections and radius $1$
for about $38\%$. The greedy scores can favor wider regions or
return to Global as observations accumulate. DDiff also favors local
regions more often in later windows (Appendix~\ref{app:ddiff_radius_selection}).

Region selection and the scope of a fresh query are different decisions.
In the final $500$ rounds of each model--benchmark comparison, the
greedy selector favors local regions on at least $99.4\%$ of rounds
before the reserved-global override. In the same window, between
$51.5\%$ and $95.5\%$ of fresh queries fall back to uniform draws over
the full unseen pool because the selected region is exhausted.
A local region can still guide generation after its unseen actions are
exhausted because the generator can propose repeats
(Appendix~\ref{app:greedy_radius_selection}).

\paragraph{Does access to local regions matter?}
Table~\ref{tab:radius_menu_ablation} compares the full menu with two
restricted menus. The conditioned global-only control retains the
region-conditioned architecture and offers only Global. The radius-one
menu keeps the center admission rule and lets the policy choose among
radius-one balls and Global. Within each comparison we use the
same starting archive, query budget, and exploration schedule. The menu
determines which regions the policy can use for generation, fresh
exploration, and training.

\noindent\begin{minipage}{\linewidth}
\begin{table}[H]
 \centering
 \caption{Cumulative regret differences from full-menu ARC-GO
 (variant minus full menu). Each entry gives the paired mean
 $\pm$ the half-width of its $95\%$ Student $t$ interval over $20$
 seeds. The available LatentCode comparison is for DFM.}
 \label{tab:radius_menu_ablation}
 \small
 \setlength{\tabcolsep}{4pt}
 \begin{tabular}{@{}llrrrr@{}}
  \toprule
  & & \multicolumn{2}{c}{Radius one plus Global}
      & \multicolumn{2}{c}{Conditioned global-only} \\
  \cmidrule(lr){3-4} \cmidrule(l){5-6}
  Benchmark & Model & Query $1{,}000$ & Final & Query $1{,}000$ & Final \\
  \midrule
  LatentCode & DFM & $+111\pm82$ & $+462\pm736$ & $+294\pm60$ & $+4{,}423\pm317$ \\
  MovieLens & DFM & $-106\pm40$ & $-315\pm156$ & $+108\pm39$ & $+340\pm155$ \\
  MovieLens & DDiff & $-93\pm49$ & $-189\pm186$ & $+99\pm35$ & $+383\pm195$ \\
  TFBind8 & DFM & $-124\pm79$ & $-1{,}702\pm925$ & $+294\pm69$ & $+3{,}099\pm762$ \\
  TFBind8 & DDiff & $-71\pm113$ & $-1{,}545\pm936$ & $+233\pm71$ & $+2{,}645\pm693$ \\
  \bottomrule
 \end{tabular}
\end{table}

With the network architecture held fixed, giving ARC-GO access to local
regions lowers mean cumulative regret in all five comparisons, both at
query $1{,}000$ and at the final query. The effect of narrowing the radius
menu varies by benchmark. On MovieLens and TFBind8, the radius-one menu
has lower mean final regret than the full menu for both generators.
On LatentCode with DFM, the radius-one menu adds $111$ regret on average
at query $1{,}000$, and the interval for the final difference spans zero.
Isolating the effect of score-based selection would require varying the
selection rule with the menu fixed.
\end{minipage}

\FloatBarrier
\subsection{Frequency and Reward of Unseen Proposals}
\begin{figure}[!tb]
 \centering
 \captionsetup[subfloat]{farskip=0pt,nearskip=2pt,captionskip=2pt}
 \subfloat[DFM\label{fig:movielens_generalization_dfm}]{%
  \includegraphics[width=0.48\linewidth]{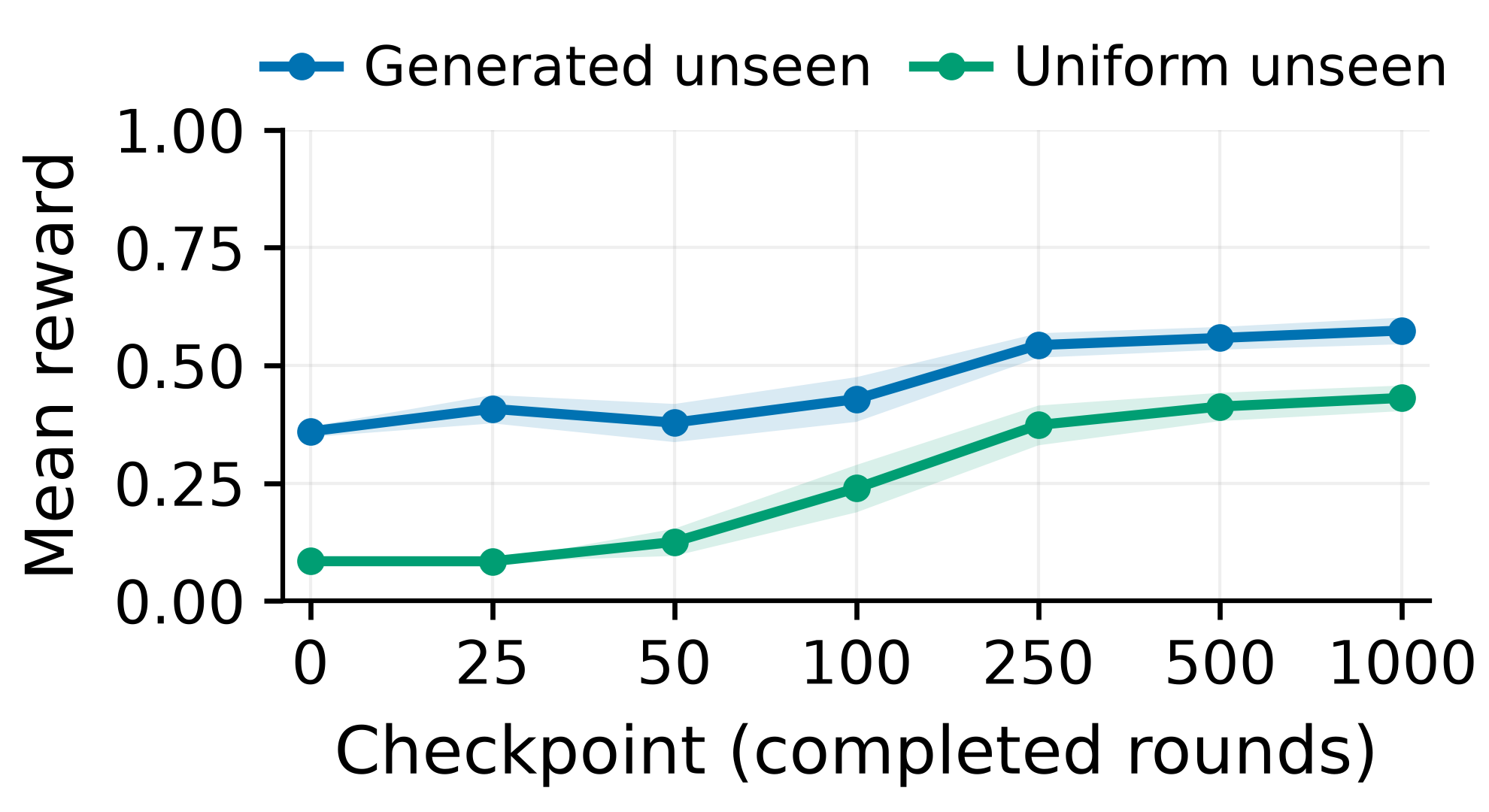}}\hfill
 \subfloat[DDiff\label{fig:movielens_generalization_ddiff}]{%
  \includegraphics[width=0.48\linewidth]{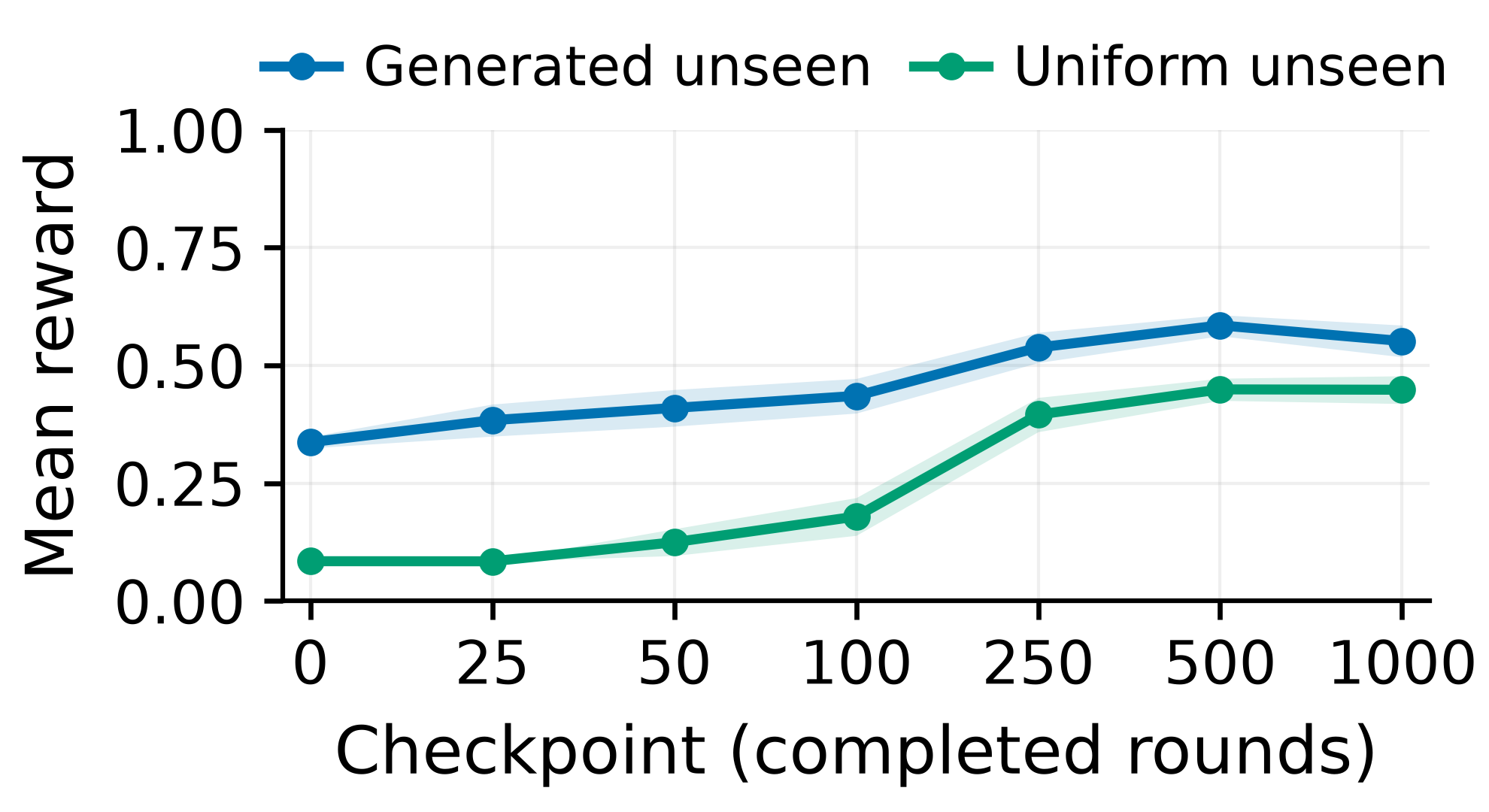}}
 \caption{Mean rewards of unseen MovieLens proposals and uniform draws
 from the same region's unseen slates. Bands are one
 standard error over seeds with a defined unseen-proposal mean (16--20
 for DFM, 18--20 for DDiff), with the uniform reference paired to those
 seeds. Checkpoints are equally spaced for display; round zero follows
 pretraining. See Appendix~\ref{app:movielens_unseen_protocol}.}
 \label{fig:movielens_generalization}
\end{figure}

At each frozen MovieLens checkpoint, we draw $5{,}000$ model proposals
per seed and score the subset absent from the current archive. The
reference draws $5{,}000$ slates with replacement from the unseen slates
in the same greedily selected region. This diagnostic neither
trains the model nor spends online queries. Immediately after
pretraining, the mean reward of the model's unseen proposals is
about four times the within-region uniform reference for both
generators and exceeds the upper end of the initial reward band.
The conditional mean remains above the reference at the displayed
checkpoints in Figure~\ref{fig:movielens_generalization}.

How often the model generates an unseen slate is a separate
quantity. Across all $20$ seeds the unseen fractions after
pretraining are $99.81\%$ (DFM) and $99.53\%$ (DDiff); by round
$1000$ they fall to $3.50\%$ and $4.22\%$. Thus at later checkpoints
the generator frequently returns already observed slates, while its
unseen proposals still tend to have higher rewards than the paired
uniform reference. Appendix~\ref{app:unseen_generation_results}
reports additional benchmarks and the seed denominators. These
diagnostics measure the quality and frequency of novel proposals
from a frozen model; improvements per online query are a separate
outcome.

\FloatBarrier
\subsection{A Controlled Check of Proposal Quality}
\label{sec:empirical_envelope}
\begin{figure}[!b]
 \centering
 \captionsetup[subfloat]{farskip=0pt,nearskip=2pt,captionskip=2pt}
 \subfloat[DFM\label{fig:proposal_quality_dfm}]{%
  \includegraphics[width=0.74\linewidth]{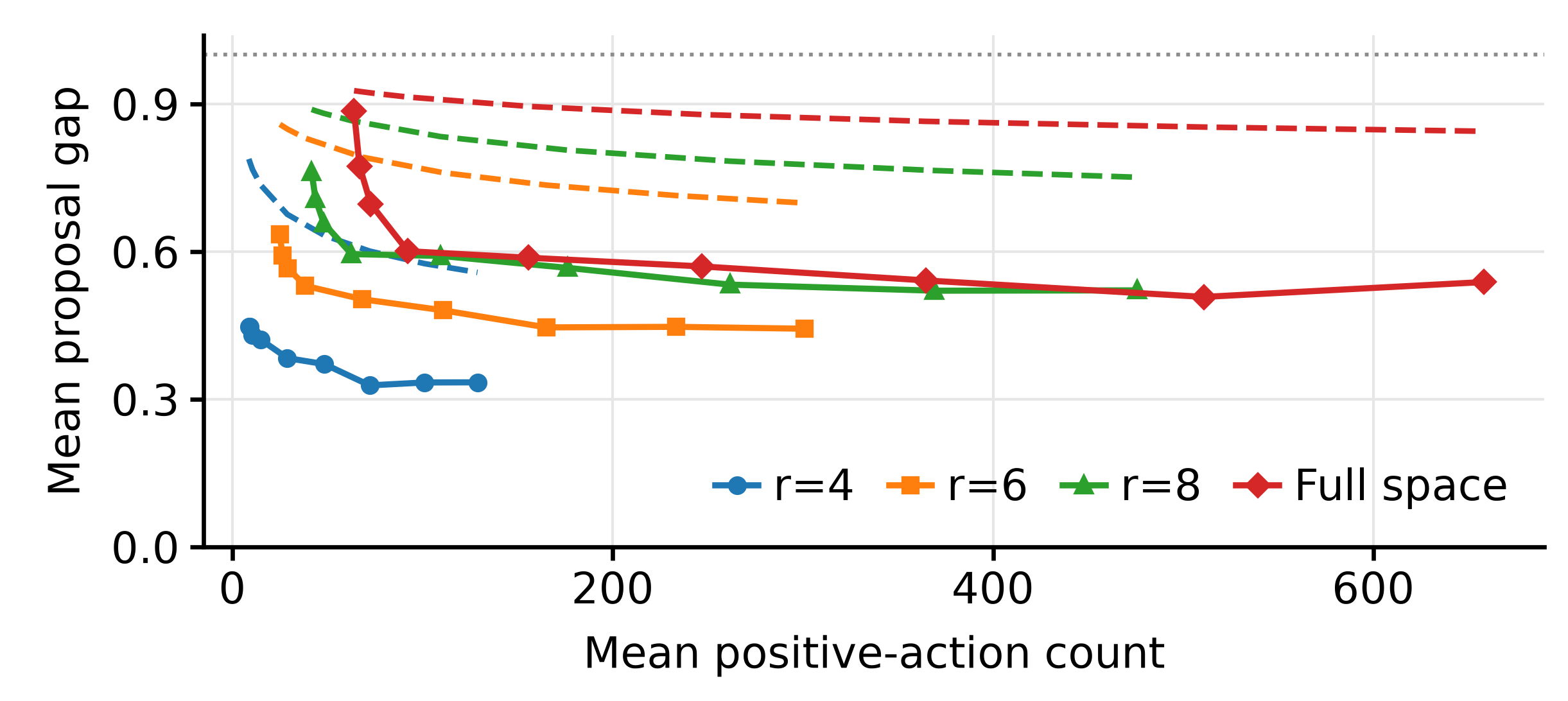}}\par\smallskip
 \subfloat[DDiff\label{fig:proposal_quality_ddiff}]{%
  \includegraphics[width=0.74\linewidth]{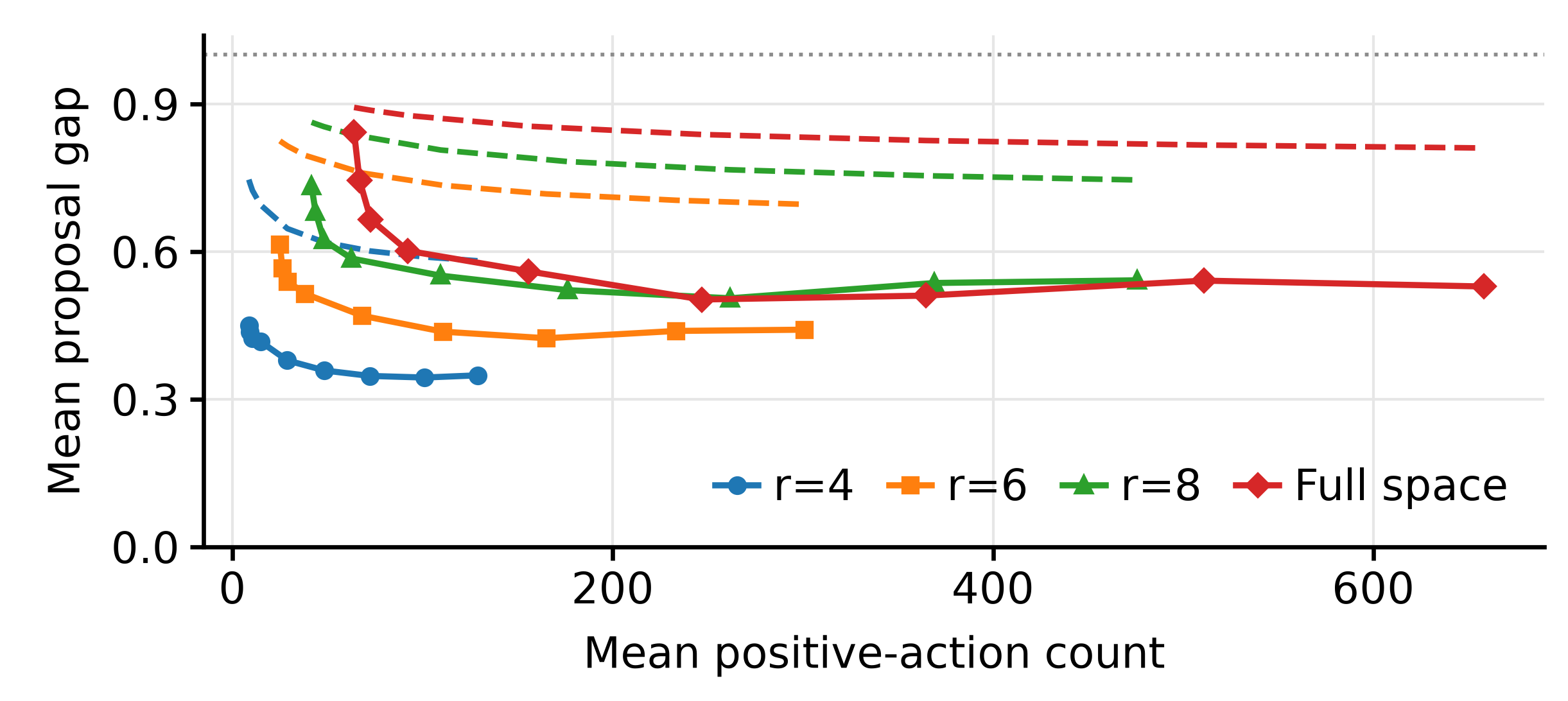}}
 \caption{Held-out mean proposal gaps (solid) and fitted envelopes
 (dashed) on binary LatentCode at acquisition mixture weight $p=0.25$.
 Points are checkpoint averages over ten held-out seeds and, for
 each local radius, three centers. The horizontal coordinate is the
 mean distinct positive-action count. Dashed points average the
 envelopes evaluated at the individual counts.}
 \label{fig:proposal_quality_powerlaw}
\end{figure}

On binary LatentCode, we can enumerate the best action in each
region and measure how far the generator's proposals fall short.
We fix three centers, use balls of radii $4$, $6$, and $8$ around
each, and include the full space. The acquisition rule cycles through
the local balls and uses the evaluator's knowledge of positive
rewards to increase the chance of a positive draw. It samples uniformly
from the ball's remaining positive actions with probability $p$ and
from all remaining actions in the ball with probability $1-p$.

After each acquisition, each model takes one optimizer step on the enlarged
archive, omitting the fresh inverse-probability term in the ARC-GO update.
Appendix~\ref{app:controlled_quality_protocol} gives the diagnostic
protocol.

At each checkpoint and region, we estimate the mean gap from
$5{,}000$ decoded proposals. We fit an envelope of the form
\eqref{eq:main_score_curve} separately for each model on calibration
histories at both acquisition mixture weights and freeze the fit
before testing it on held-out histories. The regret comparisons use
the fixed score parameters given in Section~\ref{sec:experiment_protocol}. Figure~\ref{fig:proposal_quality_powerlaw}
shows the held-out results at $p=0.25$. Mean gaps generally fall as
the number of positive actions grows, with appreciable gaps still
present at the last checkpoint. The fitted envelopes often sit well
above the measured gaps.

Across both mixture weights, the estimated mean gap was at or below the
envelope in $1{,}796$ of $1{,}800$ evaluations for DFM and $1{,}794$ of
$1{,}800$ for DDiff. The evaluations cover multiple regions and
checkpoints within $20$ held-out histories per model.
In four DFM and six DDiff measurements, the lower uncertainty
bound exceeds the envelope. The check supports a decreasing
allowance under controlled acquisition. Testing it along ordinary
ARC-GO histories requires measuring proposal gaps at online model
checkpoints. The optional certificate grid requires a separate tail
assumption.

\FloatBarrier
\subsection{Computation and Feedback Noise}
\paragraph{Computation.}
With $K_t$ retained centers and a radius menu $\mathcal R$, ARC-GO
scores at most $1+K_t|\mathcal R|$ conditions per round. Center
spacing can reduce this count when positive actions cluster
(Appendix~\ref{app:center_reduction} and
Figure~\ref{fig:center_spacing_ablation}). Neural sampling and
exploration-triggered training also incur costs. Appendix~\ref{app:runtime}
reports elapsed times and final regret in a separate periodic-training
study with GPU generators and CPU baselines. Measuring the overhead of
the main fresh-query comparisons would require matched timing and
peak-memory measurements.

\begin{samepage}
\paragraph{Feedback noise.}
With noisy feedback, an unusually high observation can overstate
an incumbent's reward and make its region look more attractive.
Appendix~\ref{app:stochastic_feedback} evaluates ARC-GO with
first-observation reward estimates in a low-noise binary LatentCode
study.

\end{samepage}

\section{What the Finite-Horizon Analysis Explains}
\label{sec:theory}

\paragraph{Conditional regret bound after readiness.}
Assume deterministic rewards in the categorical Hamming setting and
valid conditional mean proposal-gap bounds for all candidate regions
(Section~\ref{sec:proposal_score_main}). Use $C_t=1-M_t$. If, with
probability at least $1-\delta_A$, the minimum candidate score $U_t^\star$
is at most $u$ in every round from $t_0$ through $T$, then
\Cref{thm:main_finite_budget} gives
\begin{equation}
 R_T\le (t_0-1)
   +\sum_{t=t_0}^{T}\bigl[1-(1-\epsilon_t)(1-\xi_t)(1-u)\bigr]
   +T\delta_A .
 \label{eq:main_readiness_bound}
\end{equation}
Before readiness, each query is charged at most one unit of regret.
On ready histories, greedy generation has probability
$(1-\epsilon_t)(1-\xi_t)$ and conditional mean regret at most $u$.
Fresh exploration and reserved global generation are charged at most
one. The last term accounts for failure of readiness. A smaller $u$
reduces the bound on each eligible round, so reaching that score
earlier gives more opportunities to benefit.

\paragraph{An exact-sampler example.}
On binary LatentCode, use the fixed $64$-action warm archive and center
threshold one. Give the sampler access to the complete reward table,
draw exactly from $q_{\kappa,B}^+$ at $\kappa=10$, and use the true mean
proposal gaps as allowances. Initially the best local score is $0.76646$
and the full-space score is $0.35032$. A radius-two ball around a
retained warm center contains the unique optimum and has mean proposal
reward $0.96434$. Once the optimum is queried, that ball's observed best
is one and its score stays at $u\approx0.03566$.

The exact full-space sampler draws the optimum with probability
$p_\star\approx0.27426$. Under the schedules in
Section~\ref{sec:experiment_protocol}, the conditional chance of
discovering it on round $s$, if still unseen, is at least
$(1-\epsilon_s)\xi_s p_\star+\epsilon_s\gamma/N_0$.
The terms come from reserved global generation and global fresh
exploration. The product of the miss bounds through round $125$ is below
$0.02$. This gives readiness at the start of round $126$ with probability
at least $0.98$, leaving $875$ rounds through query $1{,}000$.

\begin{samepage}
Because the exact mean gaps give valid allowances for every retained
region, we can apply the one-step regret argument directly to this oracle
policy.
The upper bound \eqref{eq:main_readiness_bound} is $427.29$. A policy
that uses the exact full-space sampler on generation rounds and draws
uniformly from all unseen actions on the same fresh-query schedule has
expected regret at least $499.50$.
The two bounds establish an advantage for region control on this
exact-sampling instance. Appendix~\ref{app:main_regret_summary} gives
the calculation.
\par
\end{samepage}

\paragraph{Scope of the guarantees.}
The explicit grid-based result in Appendix~\ref{app:grid_regret_statements}
also requires a conditional tail bound on global proposals, coverage
of sufficiently rewarding actions by balls around the starting data,
and enough acquisition to reach regional count thresholds. It
subtracts an explicit regional credit from an analytical reference
based on a global proposal envelope and the exploration schedule.
The credit is positive on eligible rounds where the readiness score
$u$ is below a lower bound on the global score. It must outweigh the
certificate-failure charge after weighting by the readiness probability.
\Cref{cor:explicit_advantage} gives sufficient conditions for lower
regret than the specified UCB1 initialization and replay baselines.

The neural experiments have the grid disabled and evaluate heuristic
score curves at counts frozen at the last model update. The reduced-center
bound in Appendix~\ref{app:center_reduction} uses current archive
counts and assumes a conditional mean envelope. The guarantees here
use categorical Hamming geometry. MovieLens evaluates the policy
with swap distance on constrained slates.

\section{Conclusion}
\label{sec:conclusion}

When a query budget covers only a small fraction of a discrete action
space, the learner must use early observations to decide which actions
are worth trying next. ARC-GO uses a shared reward-weighted generator
to propose actions and adapts where it samples as rewards arrive. It
compares the full space with neighborhoods of previously observed
rewarding actions, while fresh exploration can still reach actions
outside the selected region. In warm-start experiments with deterministic
rewards on LatentCode, MovieLens, and TFBind8, ARC-GO reduced mean
cumulative regret relative to unconditioned generation for both DFM
and DDiff. The finite-horizon analysis describes when better local
proposals can offset the cost of finding a competitive region. How much
region control helps with different starting archives, noisier feedback,
and stronger structured baselines remains open.

\paragraph{Code repository.} \url{https://github.com/hi-ashutosh/arc-go}.

\clearpage
\bibliographystyle{apalike}
\bibliography{references}

\ifshowappendices
\clearpage
\appendix
\raggedbottom
\makeatletter
\setlength{\@fptop}{0pt}
\setlength{\@fpsep}{8pt plus 2pt minus 2pt}
\setlength{\@fpbot}{0pt plus 1fil}
\makeatother
\section{Unbiased Loss and Gradient Estimation}
\label{sec:importance_alignment}

We show that the acquisition-corrected loss in \cref{eq:global_estimator}
is conditionally unbiased for the population objective in
\cref{eq:global_poploss}, and establish the corresponding gradient identity. Its conditional
finite-pool correction is closely related to the per-draw estimator
underlying the PURE construction in active learning and active
testing \citep{farquhar2021active,kossen2021testing}. The application here
uses the current model's reward-weighted endpoint loss.
For deterministic rewards and global sampling
(Section~\ref{sec:global_acquisition}), fix the parameters $\phi$ and
observed-action set $\Oset_t$ before the exploratory draw. For convenience,
we restate the population loss from \cref{eq:global_poploss}:
\begin{equation}
 L(\phi)
 =
 \frac{1}{N}
 \sum_{a\in\A}
 w_\kappa(a)\ell_\phi(a).
 \label{eq:appendix_ideal_loss}
\end{equation}
Only rewards in $\Oset_t$ are known, so split the loss into observed and
unobserved contributions:
\begin{align}
 L(\phi)
 &=
 \frac{1}{N}
 \left[
 \sum_{a\in\Oset_t}
 w_\kappa(a)\ell_\phi(a)
 +
 \sum_{a\in\A\setminus\Oset_t}
 w_\kappa(a)\ell_\phi(a)
 \right].
 \label{eq:appendix_loss_split}
\end{align}
The dataset supplies the first sum; the second contains unknown reward
weights.

On an exploration round, the algorithm draws a fresh action
\begin{equation}
 A_t\sim h_t,
\end{equation}
where the known law $h_t$ is supported on $\A\setminus\Oset_t$ and satisfies
\[
 h_t(a)>0,
 \qquad
 a\in\A\setminus\Oset_t.
\]
The query reveals $w_\kappa(A_t)$, allowing the importance-weighted term
\begin{equation}
 X_t(\phi)
 :=
 \frac{w_\kappa(A_t)\ell_\phi(A_t)}
 {h_t(A_t)}.
 \label{eq:appendix_is_term}
\end{equation}
Conditional on the pre-query history and exploration,
\begin{align}
 \E\!\left[
 X_t(\phi)
 \mid \Hist_t,\text{exploration}
 \right]
 &=
 \sum_{a\in\A\setminus\Oset_t}
 h_t(a)
 \frac{
 w_\kappa(a)\ell_\phi(a)}
 {h_t(a)}
 \\
 &=
 \sum_{a\in\A\setminus\Oset_t}
 w_\kappa(a)\ell_\phi(a).
 \label{eq:appendix_is_expectation}
\end{align}
The factor $1/h_t(A_t)$ cancels the acquisition probability, making
$X_t(\phi)$ unbiased for the unobserved sum. Adding the dataset contribution
gives
\begin{equation}
 \widehat L_t(\phi)
 =
 \frac1N
 \left[
 \sum_{a\in\Oset_t}
 w_\kappa(a)\ell_\phi(a)
 +
 X_t(\phi)
 \right],
\end{equation}
which is \cref{eq:global_estimator}. By \cref{eq:appendix_is_expectation},
\begin{align}
 \E\!\left[
 \widehat L_t(\phi)
 \mid \Hist_t,\text{exploration}
 \right]
 &=
 \frac1N
 \left[
 \sum_{a\in\Oset_t}
 w_\kappa(a)\ell_\phi(a)
 +
 \sum_{a\in\A\setminus\Oset_t}
 w_\kappa(a)\ell_\phi(a)
 \right]
 \\
 &=L(\phi).
 \label{eq:appendix_loss_unbiased}
\end{align}
\paragraph{Connection to stochastic-gradient training.}
If differentiation and conditional expectation can be interchanged, then
\begin{align}
 \E\!\left[
 \nabla_\phi \widehat L_t(\phi)
 \mid \Hist_t,\text{exploration}
 \right]
 &=
 \nabla_\phi
 \E\!\left[
 \widehat L_t(\phi)
 \mid \Hist_t,\text{exploration}
 \right]
 \\
 &=
 \nabla_\phi L(\phi).
 \label{eq:appendix_gradient_unbiased}
\end{align}
Thus the corrected gradient is unbiased for $\nabla_\phi L(\phi)$.
An SGD step with pre-query step size $\eta$,
\begin{equation}
 \phi^{+}
 =
 \phi-\eta
 \nabla_\phi\widehat L_t(\phi)
\end{equation}
satisfies
\begin{equation}
 \E\!\left[
 \phi^{+}-\phi
 \mid \Hist_t,\text{exploration}
 \right]
 =
 -\eta\nabla_\phi L(\phi).
 \label{eq:appendix_expected_update}
\end{equation}
The expected update therefore matches the population-gradient step.
Independent bridge or corruption samples and unbiased dataset minibatches
preserve these identities. The new observation enters the dataset only
after estimator construction, avoiding double counting. Unbiasedness holds
at parameters fixed before the exploratory draw; it need not hold for
later optimizer steps reusing that observation. It also does not imply
equality of realized losses or their minimizers, low variance, or successful
generalization.

\subsection{Extension to Region-Conditioned Updates}
\label{app:regional_alignment}

For the regional objectives in Section~\ref{sec:regional_learning}, fix
$\phi$ and the pre-query information $\mathcal I_t$, including the
acquisition region $B_t$ and training condition $B$. Choose $B$ independently
of the exploratory action given the history and $B_t$, so conditioning on
$B$ preserves the acquisition law $h_t$. Its positive support on all
unobserved actions gives
\begin{equation}
 \E\!\left[
 \frac{\ind\{A_t\in B\}w_\kappa(A_t)\ell_\phi(A_t,B)}
      {h_t(A_t)}
 \,\middle|\,\mathcal I_t,E_t=1\right]
 =\sum_{a\in B\setminus\Oset_t}w_\kappa(a)\ell_\phi(a,B).
 \label{eq:appendix_regional_missing}
\end{equation}
Adding the dataset sum over $\Oset_t\cap B$ and dividing by $|B|$ yields
\cref{eq:region_alignment}. With the same differentiation condition,
\begin{equation}
 \E[\nabla_\phi\widehat L_{t,B}(\phi)\mid\mathcal I_t,E_t=1]
 =\nabla_\phi L_B(\phi).
 \label{eq:appendix_regional_gradient}
\end{equation}
Independent training randomness and unbiased dataset minibatches again
preserve both identities. Uniform sampling of $B$ from the pre-query
family averages the objectives across conditions of the shared model.
Restricting $B$ to conditions containing the queried action generally
changes the conditional acquisition law and invalidates the cancellation.
The same dataset-insertion order and restriction to pre-draw parameters
apply.

\clearpage
\section{Full-Space Training and Sampling}
\label{app:global_sampling_details}

This appendix supplements Section~\ref{sec:generative_learning} with the
target interpretation, corrected training rule, and global-policy
pseudocode. Section~\ref{sec:global_generation_experiment} presents the
illustrative experiment. We retain the notation of
Sections~\ref{sec:setup} and~\ref{sec:generative_learning}, repeating
definitions where needed to keep the training rule and algorithm
self-contained.

\subsection{Interpretation of the Reward-Weighted Target}

For a uniform action $U\sim\Unif(\A)$, monotonicity of the reward weights gives
$\E_{q_\kappa^+}\mu(A)\ge\E\mu(U)$.
This follows from the nonnegative covariance of $\mu(U)$ and
$w_\kappa(U)$. The inequality concerns the ideal target, which includes
unobserved actions whose rewards and the resulting normalizing sum are
unavailable to the learner. Proposal quality still depends on the trained
model's generalization and sampler.

Reward-weighted generative training is related to distribution-based
optimization and flow-matching fine-tuning \citep{igo2017,fan2025}.
The model can learn coordinate dependencies from evaluated actions and
propose new combinations, but minimizing an empirical loss alone does not
establish their reward quality.

\subsection{Acquisition-Corrected Training}
\label{app:global_acquisition_details}

We use deterministic feedback, $Y_t=\mu(A_t)$, to isolate learning from
a small evaluated subset of a large action space. The training rule,
control policy, and theoretical guarantees assume this setting. For
stochastic rewards, the target and population loss remain defined through
their means; Appendix~\ref{app:stochastic_feedback} gives a practical
adaptation using first-observation reward estimates.

Training can begin with reward-weighted endpoints from $\mathcal D_0$.
To correct for subsequent adaptive acquisition, let
$\mathcal F_t=\A\setminus\Oset_t$ and let $h_t$ be a known exploration
distribution with positive probability on every action in $\mathcal F_t$.
Global exploration can take $h_t=\Unif(\mathcal F_t)$.

On an exploration round, draw $A_t\sim h_t$ and query its reward. With
parameters and the dataset fixed before this draw, use
\begin{align}
 \widehat L_t(\phi)
 &=\frac1N\sum_{a\in\Oset_t}w_\kappa(a)\ell_\phi(a)+\frac{w_\kappa(A_t)\ell_\phi(A_t)}{N h_t(A_t)}.
 \label{eq:global_estimator}
\end{align}
The dataset term covers observed actions, and the inverse-probability term
supplies the unobserved contribution in conditional expectation. Thus,
\begin{equation}
 \E[\widehat L_t(\phi)\mid\Hist_t,\text{exploration}]=L(\phi).
 \label{eq:global_alignment}
\end{equation}
Appendix~\ref{sec:importance_alignment} derives this identity and its
gradient counterpart, which requires differentiation and expectation to
commute. A uniform dataset minibatch multiplied by $|\Oset_t|$ estimates
the observed sum. Insert the new observation after estimator construction
to avoid double counting. Alignment holds at pre-draw parameters;
later optimizer steps reusing the observation need not be individually
unbiased. Exact reward weights are essential: under stochastic feedback,
substituting $Y_t$ for $\mu(A_t)$ generally changes the expected nonlinear
weight $w_\kappa$, even when the observation is unbiased.

The rule uses the endpoint loss $\ell_\phi$ and proposal distribution
without requiring a particular architecture.
Appendix~\ref{app:generative_implementations} gives DFM and DDiff
constructions, both using the same reward and acquisition weights.

\clearpage
\subsection{Global Sampling Algorithm}
\label{app:global_sampling_algorithm}

Algorithm~\ref{alg:global_sampling} maintains one action--reward pair per
distinct observed action in $\mathcal D_t$. Each exploration round performs
a declared $K_{\mathrm{train}}\ge1$ optimizer steps with fresh training
randomness, subject to the pre-draw alignment restriction above.

\begin{algorithm}[!htbp]
\caption{Global sampling with exploration}
\label{alg:global_sampling}
\small
\renewcommand{\algorithmicrequire}{\textbf{Input:}}
\begin{algorithmic}[1]
\Require Initial action--reward dataset $\mathcal D_0$; query budget $T$;
generative model $P_\phi$ with endpoint loss $\ell_\phi$;
reward-weight parameter $\kappa$; exploration probabilities
$(\epsilon_t)_{t=1}^T$; optimizer and $K_{\mathrm{train}}$ training steps
per exploration round
\State $\mathcal D_1\gets\mathcal D_0$; $\Oset_1\gets\Oset_0$
\State Initialize $\phi_1$ (optional weighted fit on $\mathcal D_0$)
\For{$t=1,\ldots,T$}
  \State $h_t\gets\Unif(\A\setminus\Oset_t)$
  \State Draw $E_t\sim\operatorname{Bernoulli}(\epsilon_t)$
  \If{$E_t=1$}
    \State Explore: draw a fresh action $A_t\sim h_t$
  \Else
    \State Generate: draw $A_t\sim P_{\phi_t}$ over $\A$
  \EndIf
  \State Query the reward once: $Y_t\gets\mu(A_t)$
  \State $\phi_{t+1}\gets\phi_t$
  \If{$E_t=1$}
    \State Form $\widehat L_t$ via \cref{eq:global_estimator} from pre-query
    \Statex \hspace{\algorithmicindent}\hspace{\algorithmicindent}$\mathcal D_t$, $h_t$, and the new pair $(A_t,Y_t)$
    \State Update $\phi_{t+1}$ with $K_{\mathrm{train}}$ steps on $\widehat L_t$
  \EndIf
  \State $\mathcal D_{t+1}\gets\mathcal D_t\cup\{(A_t,Y_t)\}$
  \State $\Oset_{t+1}\gets\Oset_t\cup\{A_t\}$
\EndFor
\end{algorithmic}
\end{algorithm}

Every action consumes one query. Exploration supplies the corrected update;
generated actions also contribute rewards to future dataset terms, allowing
learning before every action has been observed.

\clearpage
\section{ARC-GO Region Selection and Training}
\label{app:adaptive_control_details}

We specify the full-center policy analyzed in Appendix~\ref{app:theory}.
It admits every distinct positive-reward action as a candidate center
and can use a grid to refine the incumbent gap. The reported comparisons
retain spaced centers (Appendix~\ref{app:center_reduction}), use counts
tied to model updates, and set $C_t=1-M_t$ with the grid disabled
(Appendix~\ref{app:main_dfm_settings}).
\label{sec:region_motivation}
\label{sec:region_size_motivation}
\label{sec:region_control_motivation}

\subsection{Candidate Regions and Shared Statistics}
\label{sec:regions}

We restate the region and shared-statistic definitions from
Section~\ref{sec:adaptive_control} for convenient reference in the detailed
policy and the analysis of Section~\ref{sec:theory}.

Hamming balls vary location through a center action and scope through the
number of coordinates allowed to differ. Let
$d_H(a,c)=\sum_{j=1}^d\ind\{a^j\ne c^j\}$ count differing coordinates.
The ball centered at $c$ with radius $\rho$ and its volume are
\begin{align}
 B(c,\rho)&=\{a\in\A:d_H(a,c)\le\rho\},\\
 W_{d,Q}(\rho)&=|B(c,\rho)|
 =\sum_{j=0}^{\rho}\binom dj(Q-1)^j.
 \label{eq:region_volume}
\end{align}
Fix a radius menu $\mathcal R\subseteq\{1,\ldots,d-1\}$. Before round $t$,
the candidate family contains neighborhoods of observed positive-reward
actions and the full space:
\begin{equation}
 \B_t=\{B(c,\rho):c\in\Oset_t,\ \mu(c)>0,\ \rho\in\mathcal R\}
 \cup\{B^{\all}\},\qquad B^{\all}=\A.
 \label{eq:region_family}
\end{equation}
The global region has radius label $d$ and volume $Q^d$. This geometry
organizes conditioning regions; we impose no Hamming smoothness condition
on rewards.

Define the observed reward summaries and information count by
\begin{align}
 M_t&=\max_{a\in\Oset_t}\mu(a),\\
 V_t(B)&=\max_{a\in\Oset_t\cap B}\mu(a),\\
 N_t^+(B)&=|\{a\in\Oset_t\cap B:\mu(a)>0\}|,
 \label{eq:region_statistics}
\end{align}
with empty maxima set to zero. Distinct positive observations contribute
to every containing region. Zero-reward actions remain in the dataset,
and repeats leave these statistics unchanged. New regions inherit
observations from the shared archive. For analysis, define the unknown
regional maximum $\mu_B^\star=\max_{a\in B}\mu(a)$.

In the experiments, the score uses $\widetilde N_t^+(B)$, the positive-action
count recorded at the last model update. Warm pretraining initializes
these counts from $\mathcal D_0$. An online update refreshes the count for
each region available before the query, including the fresh action if its
reward is positive and it belongs to that region. A newly admitted region
starts with score count zero until a subsequent model update refreshes it.
The archive-based quantities $M_t$, $V_t(B)$, and $N_t^+(B)$ use all
distinct observations available before round $t$.

Let $P_t(\cdot\mid B)$ be the actual region-conditioned proposal law,
including finite sampling and any terminal decoding. Its support lies in
$B$. The regional reward-weighted target is
\begin{equation}
 q_{\kappa,B}^{+}(a)=\frac{w_\kappa(a)}{\sum_{b\in B}w_\kappa(b)},
 \quad a\in B,
 \label{eq:region_target}
\end{equation}
whenever the denominator is positive. For $B=\A$, it is the global target
in \cref{eq:global_target}.

\subsection{Region-Conditioned Learning}
\label{sec:regional_learning}

For the shared generator $P_\phi(\cdot\mid B)$, let $\ell_\phi(a,B)$ be
the endpoint loss conditioned on $B$, averaged over bridge or corruption
randomness. The regional population loss is
\begin{equation}
 L_B(\phi)=\frac1{|B|}\sum_{a\in B}w_\kappa(a)\ell_\phi(a,B)
 =Z_{\kappa,B}\,\E_{q_{\kappa,B}^{+}}\ell_\phi(A,B),
 \label{eq:region_poploss}
\end{equation}
where $Z_{\kappa,B}=|B|^{-1}\sum_{a\in B}w_\kappa(a)>0$.
Since $Z_{\kappa,B}$ is independent of $\phi$, $L_B$ has the same
minimizers as the target's generative loss for a fixed condition. With
shared parameters, these factors affect relative training emphasis, and
a finite model need not fit every target exactly.

As in the global case, unknown rewards prevent direct evaluation of
$L_B$. On an exploration round, use the acquisition-corrected surrogate
\begin{equation}
 \widehat L_{t,B}(\phi)
 =\frac1{|B|}\sum_{a\in\Oset_t\cap B}w_\kappa(a)\ell_\phi(a,B)
 +\frac{\ind\{A_t\in B\}w_\kappa(A_t)\ell_\phi(A_t,B)}
       {|B|h_t(A_t)}.
 \label{eq:region_estimator}
\end{equation}
Here $h_t$ is the actual fresh-action law, positive on every unobserved
action; the controlled choice is given in \cref{eq:controlled_fresh_law}.
Choose the training condition $B$ from the pre-query family independently
of the fresh action, conditional on the history and selected region; it
can differ from the acquisition region. The dataset term covers observed
actions in $B$, while the indicator includes the fresh contribution only
when $A_t\in B$.

Let $\mathcal I_t$ collect the pre-query history, selected region, and
training condition. With $\phi$ fixed before the fresh draw,
\begin{equation}
 \E[\widehat L_{t,B}(\phi)\mid\mathcal I_t,E_t=1]=L_B(\phi).
 \label{eq:region_alignment}
\end{equation}
The gradient identity holds when differentiation and expectation commute;
Appendix~\ref{app:regional_alignment} gives the derivation. A uniform
dataset minibatch in $B$, multiplied by $|\Oset_t\cap B|$, estimates the
known sum. Insert the fresh observation after forming the surrogate.
Taking $B=\A$ recovers the global definitions in
\cref{eq:global_poploss,eq:global_estimator}.
Appendix~\ref{app:regional_implementations} specifies the conditioned
endpoint losses and samplers for DFM and DDiff.

\subsection{A Conditional Proposal-Quality Assumption}
\label{sec:proposal_quality}

We express generator performance directly in reward units. For a proposal
$A_t^G(B)\sim P_t(\cdot\mid B)$, define the regional reward gap
$Z_t(B)=\mu_B^\star-\mu(A_t^G(B))\in[0,1]$.

\begin{assumption}[Conditional proposal-quality envelope]
\label[assumption]{ass:cert}
For every reachable history $\Hist_t$ and candidate $B\in\B_t$ of radius
label $\rho$,
\begin{equation}
 \E[Z_t(B)\mid\Hist_t]\le g_\rho(N_t^+(B)).
 \label{eq:cert}
\end{equation}
The known curve is either $g_\rho\equiv1$ or
\begin{equation}
 g_\rho(n^+)=f_\rho+(1-f_\rho)(1+n^+/\tau_\rho)^{-\alpha},
 \label{eq:power}
\end{equation}
where $\tau_\rho=\tau_0W_{d,Q}(\rho)^\beta$, $\alpha,\tau_0>0$,
$\beta\in[0,1]$, and $f_\rho\in[0,1]$. Parameters are fixed for the
declared model, training, exploration, and sampler before evaluation.
\end{assumption}

The floor $f_\rho$ permits a persistent reward gap. The exponent $\alpha$
describes the decrease of its reducible part, and $\tau_\rho$ is the
information scale: at $n^+=\tau_\rho$, that part falls by a factor
$2^{-\alpha}$. Holding other parameters fixed, $\beta>0$ assigns larger
regions a larger information requirement; $\beta=0$ removes this explicit
volume dependence. The count summarizes information under the assumption;
coverage, diversity, capacity, and optimization still matter at a fixed count.

Section~\ref{sec:proposal_score_main} explains the count and volume
dependence and relates the mean gap to target bias and sampler error
in \eqref{eq:adaptive_quality_interpretation}. Section~\ref{sec:empirical_envelope}
reports the controlled check. Appendix~\ref{app:quality_interpretation}
develops the supporting target-quality bounds and
Appendix~\ref{app:unseen_improvement} describes when a proposal can
improve on the observed best action.

The grid-based policy below uses an additional tail condition
(Appendix~\ref{app:quality_tails}).

\subsection{An Incumbent Certificate from Global Proposals}
\label{sec:seed}

The reported policy uses $C_t=1-M_t$. Since rewards are at most one,
this bounds the unknown incumbent gap $\mu^\star-M_t$ in every round.
Any query that improves the incumbent can tighten this bound.

The optional grid refinement uses global model proposals to tighten
$C_t$ under a tail condition. Appendix~\ref{app:readiness} quantifies
when the grid certifies a small gap. The refinement uses a tolerance
grid and a conditional tail envelope
\begin{equation}
 \Prob(Z_t(B)>z\mid\Hist_t)\le F_t(B,z),\qquad 0<z\le1.
 \label{eq:seed_tail_requirement}
\end{equation}
For the grid-based version, we additionally assume the inverse-square
envelope described in Appendix~\ref{app:quality_tails}:
\begin{equation}
 \begin{aligned}
 F_t(B,z)&=\min\{1,[s_\rho(N_t^+(B))/z]^2\},\\
 s_\rho(n^+)&=\frac{g_\rho(n^+)}{1+\sqrt{1-g_\rho(n^+)}}.
 \label{eq:seed_failure_factor}
 \end{aligned}
\end{equation}
This condition is additional to the mean assumption. The numerically
stable scale is equivalent to
$1-\sqrt{1-g_\rho(n^+)}$. A factor below one bounds the probability that
a proposal misses the regional maximum by more than $z$.

Fix $0<r<1$, an integer $K\ge1$, and a confidence budget $0<\delta_C<1$.
Set $z_k=r^k$ and $\delta_k=\delta_C/[k(k+1)]$ for $k=1,\ldots,K$.
The tolerances give progressively finer gap resolutions and allocate total
confidence budget at most $\delta_C$. Only global-generator rounds
contribute failure factors:
let $I_s=\ind\{B_s=B^{\all},E_s=0\}$, where $B_s$ is the selected region
and $E_s$ indicates fresh exploration. Before round $t$, compute
\begin{equation}
 \begin{aligned}
 Q_t(k)&=\prod_{\substack{s<t\\I_s=1}}F_s(B^{\all},z_k),\\
 \widehat z_t&=\min\bigl(\{z_k:Q_t(k)\le\delta_k\}\cup\{1\}\bigr),\\
 C_t&=\min\{1-M_t,\widehat z_t\}.
 \label{eq:seed_certificate}
 \end{aligned}
\end{equation}
Products start at one. Pre-draw failure factors accumulate evidence against
all qualifying proposals missing a tolerance. Crossing the allocated threshold
makes that tolerance available in $C_t$. Either branch can improve $M_t$,
but fresh exploration contributes no global-generator factor. Store factors
at the draw and use them from the next round; recomputing them with the
current model would change the evidence. For numerical stability, accumulate
$-\log Q_t(k)$, treating a zero factor as infinite information.

The grid can be omitted, retaining $C_t=1-M_t$ and $\delta_C=0$.
The mean bound supplies a Markov tail, but that fallback does not provide
the same grid-driven improvement in region choice. The theoretical analysis
establishes certificate validity and this distinction.

\subsection{Selecting the Conditioning Region}
\label{sec:region_selection}

For completeness, we restate the scores in
\cref{eq:main_local_score,eq:main_global_score}, used in
Section~\ref{sec:theory}, and derive their regret interpretation.

In the analyzed policy, write $G_t(B)=g_\rho(N_t^+(B))$ for the mean
proposal-quality envelope. The experiments evaluate the score curve at
$\widetilde N_t^+(B)$. In both cases $D_t(B)=M_t-V_t(B)$ is the
shortfall of the region's observed best reward. Assign the scores
\begin{align}
 U_t(B)&=\min\{1,C_t+D_t(B)+G_t(B)\},\:\: B\ne B^{\all},\\
 U_t(B^{\all})&=G_t(B^{\all}).
 \label{eq:region_score}
\end{align}
To justify the scores, write
$\bar\mu_t(B)=\E[\mu(A_t^G(B))\mid\Hist_t]$ for the conditional mean
reward of a generated proposal. On a history where the incumbent
certificate is valid, its one-step expected regret decomposes as
\begin{align}
 r_t^G(B)&:=\mu^\star-\bar\mu_t(B)\notag\\
 &=\underbrace{\mu^\star-M_t}_{\le C_t}
   +\underbrace{M_t-V_t(B)}_{D_t(B)}
   +\underbrace{V_t(B)-\bar\mu_t(B)}_{\le G_t(B)}\notag\\
 &\le C_t+D_t(B)+G_t(B).
 \label{eq:score_regret_decomposition}
\end{align}
The terms represent the incumbent gap, regional observed shortfall, and
gap between the regional observed best and mean proposal reward. Since
$V_t(B)\le\mu_B^\star$, the mean assumption bounds the last term by
$G_t(B)$, even when generation outperforms the observed best and that term
is negative. Clipping to the reward range gives $r_t^G(B)\le U_t(B)$.
For the full space, $\mu_{B^{\all}}^\star=\mu^\star$ directly gives
$r_t^G(B^{\all})\le G_t(B^{\all})$. The scores require neither unknown
regional maxima nor proposal means; Appendix~\ref{app:seed_validity}
establishes certificate validity.

Choose $\widehat B_t\in\argmin_{B\in\B_t}U_t(B)$, breaking ties in favor
of the full space, then higher-reward centers, smaller radii, and a fixed
order. This minimizes the certified one-step regret bound, while actual
proposal means remain unknown. Strong reward evidence and proposal quality
can favor a local region; shared observations can change its score even
while it is unselected. Reconsidering location and radius each round
permits nonmonotone changes in scope.

To retain opportunities for global generation and certificate refinement,
draw $L_t\sim\operatorname{Bernoulli}(\xi_t)$ and select
\begin{equation}
 B_t=\begin{cases}
 B^{\all},&L_t=1,\\
 \widehat B_t,&L_t=0.
 \end{cases}
 \label{eq:region_coin}
\end{equation}
The probability $\xi_t$ reserves global-conditioned rounds to improve and
certify the incumbent even when a local region has the lowest score. This
supports future decisions but can increase the current regret bound by
overriding a lower-scoring region.

\subsection{Fresh Exploration and Shared Learning}
\label{sec:controlled_exploration}

After selecting $B_t$, independently draw
$E_t\sim\operatorname{Bernoulli}(\epsilon_t)$. If $E_t=0$, generate
$A_t\sim P_t(\cdot\mid B_t)$. If $E_t=1$, acquire a fresh action using a
mixture of exploration in the selected region and global coverage.
Let $\mathcal F_t=\A\setminus\Oset_t$, and set
$S_t=B_t\setminus\Oset_t$ when this set is nonempty, otherwise
$S_t=\mathcal F_t$. For $\gamma\in(0,1]$, use
\begin{equation}
 h_t(a)=(1-\gamma)\frac{\ind\{a\in S_t\}}{|S_t|}
       +\gamma\frac{\ind\{a\in\mathcal F_t\}}{|\mathcal F_t|}.
 \label{eq:controlled_fresh_law}
\end{equation}
The global component gives every unobserved action positive probability,
as required for acquisition correction. An exhausted selected region yields
globally uniform exploration, and $T\le N_0$ keeps $\mathcal F_t$ nonempty.

Use common calendar schedules
$\epsilon_t=c_e t^{-q}$ and $\xi_t=c_g t^{-q}$,
with $0<c_e,c_g\le1$ and $0<q<1$.
Here $\epsilon_t$ controls fresh queries, $\gamma$ preserves global
exploration support, and $\xi_t$ provides global-conditioned opportunities.
Only the global generator branch supplies certificate factors. Schedules
follow calendar time across regions; new regions inherit accumulated
observations rather than restarting exploration.

On histories where the certificate is valid, the complete policy's
one-step expected regret is bounded by
\begin{equation}
 \E[\mu^\star-\mu(A_t)\mid\Hist_t]
 \le\epsilon_t+(1-\epsilon_t)
 \bigl[(1-\xi_t)U_t(\widehat B_t)+\xi_tG_t(B^{\all})\bigr].
 \label{eq:one_step_policy_bound}
\end{equation}
Exploration costs at most one, and forced global generation uses its
proposal envelope. Since $\epsilon_t$ and $\xi_t$ are common across
candidates, minimizing $U_t$ also minimizes this one-step bound.

A fresh query triggers $K_{\mathrm{train}}$ optimizer steps. At each step,
draw a minibatch of $b_{\mathrm{cond}}$ conditions uniformly with replacement
from the pre-query family, independently of the fresh action given the
history and selected region. For each condition, estimate
$\widehat L_{t,B}$ in \cref{eq:region_estimator} using a rescaled archive
sample and the fresh endpoint if it lies in $B$.
Average these estimates for one optimizer step. The reported runs use
one step with $b_{\mathrm{cond}}=128$ condition draws and up to $m$
eligible archive endpoints per condition
(Appendix~\ref{app:main_dfm_settings}).

The objectives use the archive before insertion of the fresh observation.
The gradient identity holds at pre-draw parameters. Later steps can reuse
the observation, with the parameters then depending on that draw.
Generated rewards enter the archive for later updates. Every action,
including a generated repeat, consumes one query.

\clearpage
\subsection{Full-Center ARC-GO}
\label{sec:complete_policy}

Algorithm~\ref{alg:controlled_sampling_detailed} expands
Algorithm~\ref{alg:controlled_sampling} for the full-center policy with
grid refinement. It uses archive counts $N_t^+(B)$ and admits every
new positive observation as a center. Appendix~\ref{app:center_reduction}
gives the distance-based admission rule, and
Appendix~\ref{app:main_dfm_settings} lists the reported settings.

\begin{algorithm}[H]
\caption{Full-Center ARC-GO with Grid Refinement}
\label{alg:controlled_sampling_detailed}
\small
\renewcommand{\algorithmicrequire}{\textbf{Input:}}
\begin{algorithmic}[1]
\Require Initial dataset $\mathcal D_0$; query budget $T$; radius menu
$\mathcal R$; shared generator and endpoint loss; frozen mean/tail envelopes;
$\kappa,\gamma$; schedules $(\epsilon_t,\xi_t)$; grid $(z_k,\delta_k)_{k=1}^K$;
optimizer, $K_{\mathrm{train}}$ steps per exploration round, and
$b_{\mathrm{cond}}$ training conditions per step
\State $\mathcal D_1\gets\mathcal D_0$; $\Oset_1\gets\Oset_0$
\State Initialize $\phi_1$ (optional weighted fit on $\mathcal D_0$)
\State $Q_1(k)\gets1$ for $k=1,\ldots,K$
\For{$t=1,\ldots,T$}
 \State Form $\B_t$, $M_t$, $V_t$, $N_t^+$ from the shared dataset
 \State Compute $C_t$ by \cref{eq:seed_certificate} and $U_t$ by \cref{eq:region_score}
 \State Find $\widehat B_t$ with the declared tie-breaking rule
 \State Draw $L_t$; select $B_t$ by \cref{eq:region_coin}
 \State Form $h_t$ by \cref{eq:controlled_fresh_law}
 \State Draw $E_t\sim\operatorname{Bernoulli}(\epsilon_t)$ independently
 \If{$E_t=1$}
  \State Explore: draw $A_t\sim h_t$
 \Else
  \If{$B_t=B^{\all}$}
   \State Save pre-draw factors $F_t(B^{\all},z_k)$ for all $k$
  \EndIf
  \State Generate: draw $A_t\sim P_{\phi_t}(\cdot\mid B_t)$
 \EndIf
 \State Query once: $Y_t\gets\mu(A_t)$; $\phi_{t+1}\gets\phi_t$
 \If{$E_t=1$}
  \For{$j=1,\ldots,K_{\mathrm{train}}$}
   \State Draw $b_{\mathrm{cond}}$ conditions uniformly with replacement from pre-query $\B_t$
   \State Average the estimates in \cref{eq:region_estimator} using pre-query $\mathcal D_t$,
   $(A_t,Y_t)$, and $h_t(A_t)$
   \State Take one optimizer step on this average to update $\phi_{t+1}$
  \EndFor
 \EndIf
 \State Set $\mathcal D_{t+1}\gets\mathcal D_t$ and $\Oset_{t+1}\gets\Oset_t$
 \If{$A_t\notin\Oset_t$}
  \State Insert $(A_t,Y_t)$ in $\mathcal D_{t+1}$ and $A_t$ in $\Oset_{t+1}$
 \EndIf
 \State $Q_{t+1}(k)\gets Q_t(k)$ for all $k$
 \If{$B_t=B^{\all}$ and $E_t=0$}
  \State $Q_{t+1}(k)\gets Q_t(k)F_t(B^{\all},z_k)$ using saved factors
 \EndIf
\EndFor
\end{algorithmic}
\end{algorithm}

\clearpage
\section{DFM and DDiff Training and Sampling}
\label{app:generative_implementations}

This appendix gives concrete training and sampling implementations of the
endpoint loss and proposal distribution used in
Section~\ref{sec:generative_learning}, over the full action space $\A$.
The networks receive the categorical state and a time or noise-step input.
All reward information enters through the outer weights in
\cref{eq:global_poploss,eq:global_estimator}.
Appendix~\ref{sec:importance_alignment} establishes population alignment
for either choice of endpoint loss.

\subsection{Discrete flow matching}
\label{sec:dfm}
One network receives the current categorical state and bridge time $s$.
The network outputs $d$ categorical distributions
$q_{\phi,j}$, each over $\mathcal X$ (a $Q$-way softmax).
State categories can be represented by learned embeddings or
one-hot vectors. A shared nonlinear network permits coordinate
interactions. Depth, width, optimizer, update budget, and sampler resolution
are fixed before evaluation and reported.

For endpoint $X_1=a$, draw $X_0\sim\Unif(\A)$ and $s\sim\Unif(0,1)$.
Independently over coordinates take $X_s^j=X_1^j$ with probability $s$ and
$X_s^j=X_0^j$ otherwise. The endpoint loss is
\begin{equation}
 \ell_\phi(a)=
 \E_{X_0,s,X_s\mid X_1=a}
 \left[-\sum_{j=1}^d\log q_{\phi,j}(a^j\mid X_s,s)\right].
 \label{eq:dfmloss}
\end{equation}
This is the discrete mixture-path posterior-prediction construction
\cite{gat2024}. Reward weights multiply the endpoint loss. Intermediate
states require no reward queries.

At generation start from $\Unif(\A)$ and use $L_{\mathrm{FM}}$ steps,
$s_n=n/L_{\mathrm{FM}}$, $h=1/L_{\mathrm{FM}}$.
At each step, update each coordinate independently conditional on the old
state $x$, using the categorical transition
\begin{equation}
 \Prob(X_{s_n+h}^j=v\mid X_{s_n}=x)=
 \begin{cases}
 \dfrac{h}{1-s_n}q_{\phi,j}(v\mid x,s_n),&v\ne x^j,\\[4pt]
 1-\dfrac{h}{1-s_n}\bigl[1-q_{\phi,j}(x^j\mid x,s_n)\bigr],&v=x^j.
 \end{cases}
 \label{eq:dfmstep}
\end{equation}
These probabilities are nonnegative and sum to one because
$h/(1-s_n)\le1$; $s=1$ is never evaluated. At $Q=2$, the only alternative
category is $1-x^j$, giving a bit-flip transition.
Execute the final state $X_1\in\A$ directly. Any proposal-quality
assumption applies to this actual finite-step sampler $P_t$, rather than
an ideal continuous-time law.

For a uniform source action, sample each coordinate independently and
uniformly from $\mathcal X$. For global fresh exploration, reject observed actions while rejection is efficient; otherwise sample an available
combinatorial rank using the sorted excluded ranks and unrank it.
This samples uniformly from $\A\setminus\Oset_t$ without enumerating $\A$.

\subsection{Discrete diffusion}
\label{sec:diffusion}
The same bandit framework can use a discrete denoising diffusion
probabilistic model (D3PM) \cite{austin2021}. We use its categorical
corruption, clean-data prediction, and reverse denoising construction;
our adaptation supplies the outer reward and acquisition weights. The reward model here remains deterministic, as in
Section~\ref{sec:global_acquisition}.

\paragraph{Forward corruption.}
Here $X_0=a\in\A$ denotes the clean training endpoint, whereas $X_1$ was
the clean endpoint in the DFM notation. Fix $L_{\mathrm{DD}}$ noise steps
and categorical transition matrices
\begin{equation}
 K_k[u,v]=(1-\beta_k)\ind\{u=v\}+\frac{\beta_k}{Q},\qquad
 \bar K_k=K_1\cdots K_k,\quad \bar K_0=I.
 \label{eq:ddforward}
\end{equation}
Choose $0<\beta_k<1$ for $k<L_{\mathrm{DD}}$ and
$\beta_{L_{\mathrm{DD}}}=1$, so $X_{L_{\mathrm{DD}}}$ is exactly uniform on
$\A$, independently of $a$. Corrupt coordinates independently, with
$q^{\mathrm f}(X_k^j=v\mid X_0=a)=\bar K_k[a^j,v]$.
One network receives $X_k$ and $k/L_{\mathrm{DD}}$. It predicts
$r_{\phi,j}(u\mid X_k,k)$, a $Q$-way distribution for the clean category
at coordinate $j$. Its dependence on the full state permits coordinate
interactions.

\paragraph{Denoising loss and reverse transitions.}
The auxiliary clean-endpoint cross-entropy is
\begin{equation}
 \ell_\phi^{\mathrm{CE}}(a)=
 \E_{k\sim\Unif\{1,\ldots,L_{\mathrm{DD}}\},\,X_k\sim q^{\mathrm f}(\cdot\mid a)}
 \left[-\sum_{j=1}^d\log r_{\phi,j}(a^j\mid X_k,k)\right].
 \label{eq:ddce}
\end{equation}
For $k\ge2$, we use the clean-data parameterization of
\citet[Eq.~(4)]{austin2021}. It mixes the joint forward factors
$q^{\mathrm f}(X_{k-1}^j=v,X_k^j=x^j\mid X_0^j=u)$ with the
predicted clean-state probabilities and normalizes the result over $v$:
\begin{equation}
 p_{\phi,j}(v\mid x,k)\ \propto\
 K_k[v,x^j]\sum_{u\in\mathcal X}\bar K_{k-1}[u,v]
                    r_{\phi,j}(u\mid x,k).
 \label{eq:ddreverse}
\end{equation}
Use $p_{\phi,j}(v\mid x,1)=r_{\phi,j}(v\mid x,1)$ for the final
reconstruction step and let
$p_\phi(x'\mid x,k)=\prod_jp_{\phi,j}(x'^j\mid x,k)$.
The standard variational endpoint loss is
\begin{align}
 \ell_\phi^{\mathrm{VB}}(a)
 &=\E_{X_1\sim q^{\mathrm f}(\cdot\mid a)}
       [-\log p_\phi(a\mid X_1,1)]\notag\\
 &\quad+\sum_{k=2}^{L_{\mathrm{DD}}}
 \E_{X_k\sim q^{\mathrm f}(\cdot\mid a)}
 \mathrm{KL}\!\left(q^{\mathrm f}(X_{k-1}\mid X_k,a)
                  \,\|\,p_\phi(\cdot\mid X_k,k)\right).
 \label{eq:ddvb}
\end{align}
The terminal-prior KL is zero under the exact uniform terminal schedule.
The forward posterior factorizes, with coordinate probabilities
$K_k[v,x^j]\bar K_{k-1}[a^j,v]/\bar K_k[a^j,x^j]$, so the KL terms are
tractable. That denominator is part of the forward posterior for a
fixed clean token. Normalizing each term inside the mixture in
\cref{eq:ddreverse} would give a different reverse law. Following D3PM,
choose the endpoint loss
\begin{equation}
 \ell_\phi^{\mathrm{DD}}(a)=\ell_\phi^{\mathrm{VB}}(a)
                    +\lambda_{\mathrm{DD}}\ell_\phi^{\mathrm{CE}}(a),
 \qquad \lambda_{\mathrm{DD}}\ge0.
 \label{eq:ddloss}
\end{equation}
A cross-entropy-only objective is also a possible declared denoising
surrogate, but is not itself the full variational objective.

\paragraph{Insertion into the shared reward-weighted update.}
Replace $\ell_\phi$ by $\ell_\phi^{\mathrm{DD}}$ in
\cref{eq:global_poploss,eq:global_estimator}. The population target remains
$q_\kappa^{+}$: the diffusion loss is averaged over clean endpoints with
the same weights $w_\kappa(a)$, rather than over a different reward target.
The conditional-expectation argument in
Section~\ref{sec:global_acquisition} aligns the global
acquisition-corrected loss and gradients with this chosen population
objective, at parameters fixed before the exploration draw and under
the same interchange conditions; see
Appendix~\ref{sec:importance_alignment}. This argument does not depend on the internal
choice of generative endpoint loss.

In a minibatch, obtain an observed or
freshly queried endpoint through the existing corrected estimator, sample a
noise index and corrupted state, and backpropagate the weighted diffusion
loss. If one index is drawn with probabilities $\pi_k>0$, divide the
selected variational term by $\pi_k$ to estimate the sum in
\cref{eq:ddvb}; estimate the uniform auxiliary average separately or with
factor $1/(L_{\mathrm{DD}}\pi_k)$. Rewards weight the entire endpoint loss;
corruption and denoising states require no reward queries. The noise
schedule, loss coefficient, network, and update budget are fixed and reported.

\paragraph{Generating a global proposal.}
Start from $X_{L_{\mathrm{DD}}}\sim\Unif(\A)$ and sample
$X_{k-1}\sim p_\phi(\cdot\mid X_k,k)$ for
$k=L_{\mathrm{DD}},\ldots,1$. Execute the terminal clean action $X_0$
directly. The actual proposal law $P_t$ is determined by this declared
finite sampler. Any proposal-quality assumption must be validated for the
diffusion model's training and sampler; DFM calibration does not
automatically transfer.

\subsection{Region-Conditioned Extensions}
\label{app:regional_implementations}

After the global constructions above, use a selected region $B$ from
Section~\ref{sec:regions} as an additional condition. A single network
receives the center $c$, normalized radius $\rho/d$, and a flag for the
full-space condition, together with its state and time. Parameters are
shared across regions; separate models per ball are not used. The global
condition uses its flag and a fixed dummy center. The population and
surrogate losses are those in
\cref{eq:region_poploss,eq:region_estimator}; below we specify their
architecture-dependent endpoint loss $\ell_\phi(a,B)$.

\subsubsection{Conditioned DFM loss and sampling}
\label{app:regional_dfm}

For a training endpoint $X_1=a\in B$, use the mixture bridge from
Section~\ref{sec:dfm}, now with $X_0\sim\Unif(B)$. The shared network
predicts $q_{\phi,j}(\cdot\mid X_s,s,B)$, giving
\begin{equation}
 \ell_\phi^{\mathrm{FM}}(a,B)=
 \E_{X_0,s,X_s\mid X_1=a,B}
 \left[-\sum_{j=1}^d\log q_{\phi,j}(a^j\mid X_s,s,B)\right].
 \label{eq:regional_dfmloss}
\end{equation}
Insert this endpoint loss into both regional objectives.
For generation, start from $\Unif(B)$ and use
\cref{eq:dfmstep} with every $q_{\phi,j}(v\mid x,s_n)$ replaced by
$q_{\phi,j}(v\mid x,s_n,B)$. The time grid and transition probabilities
otherwise remain the same. Execute $\Pi_B(X_1)$ using the terminal
map defined below.

To sample uniformly from $B(c,\rho)$, select distance $j$ with probability
$\binom dj(Q-1)^j/W_{d,Q}(\rho)$, choose a uniform $j$-subset of coordinates,
and replace their categories uniformly among the alternatives to the center.
Each action in the ball then has probability $1/W_{d,Q}(\rho)$.
For uniform fresh sampling in a ball, reject observed actions while
efficient; otherwise sample an available combinatorial rank and unrank
it, as for global fresh sampling. The full-space condition recovers the
global DFM source, loss, and transitions.

\subsubsection{Conditioned DDiff loss and sampling}
\label{app:regional_ddiff}

For a clean endpoint $X_0=a\in B$, retain the forward kernels in
\cref{eq:ddforward}. Corrupted states can lie outside $B$, and the terminal
prior remains $\Unif(\A)$: the condition describes the desired clean
endpoint rather than restricting corruption states. The shared denoiser
now predicts $r_{\phi,j}(\cdot\mid X_k,k,B)$. Its auxiliary loss is
\begin{equation}
 \ell_\phi^{\mathrm{CE}}(a,B)=
 \E_{k,X_k\mid a}
 \left[-\sum_{j=1}^d\log r_{\phi,j}(a^j\mid X_k,k,B)\right],
 \label{eq:regional_ddce}
\end{equation}
where $k$ is uniform on $\{1,\ldots,L_{\mathrm{DD}}\}$ and $X_k$ follows
the same forward corruption as in \cref{eq:ddce}.
For $k\ge2$, the conditioned reverse distribution is
\begin{equation}
 p_{\phi,j}(v\mid x,k,B)\ \propto\
 K_k[v,x^j]\sum_{u\in\mathcal X}\bar K_{k-1}[u,v]
                    r_{\phi,j}(u\mid x,k,B),
 \label{eq:regional_ddreverse}
\end{equation}
with the same joint-factor mixture and outer normalization as in
\cref{eq:ddreverse}. At $k=1$, set
$p_{\phi,j}(v\mid x,1,B)=r_{\phi,j}(v\mid x,1,B)$ and use
$p_\phi(x'\mid x,k,B)=\prod_jp_{\phi,j}(x'^j\mid x,k,B)$.
The variational and combined endpoint losses are
\begin{align}
 \ell_\phi^{\mathrm{VB}}(a,B)
 &=\E_{X_1\mid a}[-\log p_\phi(a\mid X_1,1,B)]\notag\\
 &\quad+\sum_{k=2}^{L_{\mathrm{DD}}}\E_{X_k\mid a}
 \mathrm{KL}\!\left(q^{\mathrm f}(X_{k-1}\mid X_k,a)
          \,\|\,p_\phi(\cdot\mid X_k,k,B)\right),
 \label{eq:regional_ddvb}\\
 \ell_\phi^{\mathrm{DD}}(a,B)
 &=\ell_\phi^{\mathrm{VB}}(a,B)
       +\lambda_{\mathrm{DD}}\ell_\phi^{\mathrm{CE}}(a,B).
 \label{eq:regional_ddloss}
\end{align}
All expectations use the unchanged forward process, whose terminal-prior
KL is still zero. A declared cross-entropy-only surrogate can instead use
\cref{eq:regional_ddce}. The noise-index importance factors described
in Section~\ref{sec:diffusion} apply unchanged.

For generation, start from $X_{L_{\mathrm{DD}}}\sim\Unif(\A)$ and run
the conditioned reverse transitions for $k=L_{\mathrm{DD}},\ldots,1$.
Execute $\Pi_B(X_0)$. For the full-space flag, these formulas recover
the global DDiff construction.

\subsubsection{Shared updates and terminal decoding}

For either architecture, reward and acquisition factors multiply the
entire conditioned endpoint loss according to
\cref{eq:region_estimator}. In a minibatch, choose a pre-query training
condition, form its dataset contribution and fresh indicator-weighted
contribution, and sample bridge or corruption randomness for contributing
endpoints. A uniform minibatch from the dataset in $B$ is multiplied by
$|\Oset_t\cap B|$; equivalently, a uniform positive-endpoint minibatch
average is multiplied by the count of eligible positive endpoints in
$B$, since zero rewards have zero weight. In the runs, draw
$\min\{m,n\}$ distinct endpoints uniformly without replacement when
$n$ positive endpoints are available, using all of them if $n\le m$.
An empty eligible set contributes zero to the dataset sum. Warm
pretraining uses the corresponding dataset term on $\mathcal D_0$;
only an online fresh query supplies the inverse-probability term.
Appendix~\ref{app:regional_alignment} establishes the population-loss
and gradient identities for both choices.

For the categorical Hamming-space runs, intermediate states may leave
$B$ in either sampler. Apply a fixed terminal map $\Pi_B$
that is the identity on $B$: if more than $\rho$ coordinates differ from
$c$, retain the first $\rho$ differing positions in a fixed order and
reset the rest to their center categories. For $B=\A$, the map is the
identity. The proposal-quality assumption concerns the actual finite,
decoded law $P_t(\cdot\mid B)$, including any effect of this map.
The conditioned endpoint losses train toward $q_{\kappa,B}^{+}$;
neither loss alignment nor decoding alone guarantees that the finite
sampler matches that target or satisfies the proposal-quality envelope.
Calibrate DFM and DDiff separately for their declared training and
samplers. The constrained MovieLens source and terminal map are
specified separately in Appendix~\ref{app:movielens_setup}.

\clearpage
\section{Distance-Based Center Reduction}
\label{app:center_reduction}

The candidate family in \cref{eq:region_family} assigns a radius-menu
collection of balls to every distinct observed positive-reward action.
When many such actions are close in Hamming distance, retaining only
well-separated centers can reduce the number of conditioning regions to
score and train. This appendix describes an optional modification of
Algorithm~\ref{alg:controlled_sampling} that applies this restriction to
center admission.

\subsection{Admission Rule and Modified Algorithm}
\label{app:center_reduction_algorithm}

Fix an integer threshold $\delta_{\mathrm{ctr}}\in\{0,\ldots,d-1\}$
before running the policy. It measures Hamming distance and is distinct
from the confidence allowances used in the incumbent certificate.
Let $\mathcal C_t$ be the retained positive-reward centers before round
$t$. Admit an observed action $a$ as a center exactly when
\begin{equation}
 \mu(a)>0\quad\text{and}\quad
 \min_{c\in\mathcal C_t}d_H(a,c)>\delta_{\mathrm{ctr}},
 \label{eq:center_admission}
\end{equation}
where the minimum over an empty set is infinity. To initialize
$\mathcal C_1$, process the distinct positive actions in $\Oset_0$
in decreasing reward order, breaking ties lexicographically, and apply
this test against the centers retained so far. Online, test each newly
observed positive action after querying its reward. Retained centers are
never removed or replaced; even a higher-reward action within the threshold
of an existing center is skipped as a new center.

Replace the full-center candidate family by
\begin{equation}
 \B_t^{\mathrm p}
 =\{B(c,\rho):c\in\mathcal C_t,\ \rho\in\mathcal R\}
       \cup\{B^{\all}\}.
 \label{eq:reduced_region_family}
\end{equation}
Use this family both for region selection and for sampling training
conditions. Algorithm~\ref{alg:center_reduction} extends
Algorithm~\ref{alg:controlled_sampling_detailed} with the center admission
rule. The reported runs use that admission rule with the model-update
counts in Appendix~\ref{sec:regions} and $C_t=1-M_t$, with the grid
disabled (Appendix~\ref{app:main_dfm_settings}).

\begin{algorithm}[!htbp]
\caption{ARC-GO with center reduction}
\label{alg:center_reduction}
\small
\renewcommand{\algorithmicrequire}{\textbf{Input:}}
\begin{algorithmic}[1]
\Require Initial dataset $\mathcal D_0$; query budget $T$; radius menu
$\mathcal R$; shared generator and endpoint loss; frozen mean/tail envelopes;
$\kappa,\gamma$; schedules $(\epsilon_t,\xi_t)$; grid $(z_k,\delta_k)_{k=1}^K$;
optimizer, $K_{\mathrm{train}}$ steps per exploration round,
$b_{\mathrm{cond}}$ training conditions per step; distance threshold $\delta_{\mathrm{ctr}}$
\State $\mathcal D_1\gets\mathcal D_0$; $\Oset_1\gets\Oset_0$;
$\mathcal C_1\gets\varnothing$
\For{positive $a\in\Oset_0$ in decreasing reward order, with lexicographic ties}
 \If{$\min_{c\in\mathcal C_1}d_H(a,c)>\delta_{\mathrm{ctr}}$}
  \State $\mathcal C_1\gets\mathcal C_1\cup\{a\}$
 \EndIf
\EndFor
\State Initialize $\phi_1$ as in Algorithm~\ref{alg:controlled_sampling_detailed};
$Q_1(k)\gets1$ for $k=1,\ldots,K$
\For{$t=1,\ldots,T$}
 \State Form $\B_t^{\mathrm p}$ by \cref{eq:reduced_region_family}; compute
 $M_t,V_t,N_t^+$ from the full current dataset
 \State Compute $C_t$ by \cref{eq:seed_certificate} and $U_t$ by \cref{eq:region_score}
 \State Find $\widehat B_t\in\argmin_{B\in\B_t^{\mathrm p}}U_t(B)$ with the declared tie-breaking rule
 \State Draw $L_t$; select $B_t$ by \cref{eq:region_coin}; form $h_t$ by \cref{eq:controlled_fresh_law}
 \State Draw $E_t\sim\operatorname{Bernoulli}(\epsilon_t)$ independently
 \If{$E_t=1$}
  \State Explore: draw $A_t\sim h_t$
 \Else
  \If{$B_t=B^{\all}$}
   \State Save pre-draw factors $F_t(B^{\all},z_k)$ for all $k$
  \EndIf
  \State Generate: draw $A_t\sim P_{\phi_t}(\cdot\mid B_t)$
 \EndIf
 \State Query once: $Y_t\gets\mu(A_t)$; $\phi_{t+1}\gets\phi_t$
 \If{$E_t=1$}
  \For{$j=1,\ldots,K_{\mathrm{train}}$}
   \State Draw $b_{\mathrm{cond}}$ conditions uniformly with replacement from $\B_t^{\mathrm p}$
   \State Average the estimates in \cref{eq:region_estimator} using $\mathcal D_t$, $(A_t,Y_t)$, and $h_t(A_t)$
   \State Take one optimizer step on this average to update $\phi_{t+1}$
  \EndFor
 \EndIf
 \State $\mathcal C_{t+1}\gets\mathcal C_t$
 \If{$A_t\notin\Oset_t$, $Y_t>0$, and $\min_{c\in\mathcal C_t}d_H(A_t,c)>\delta_{\mathrm{ctr}}$}
  \State $\mathcal C_{t+1}\gets\mathcal C_t\cup\{A_t\}$
 \EndIf
 \State $\mathcal D_{t+1}\gets\mathcal D_t\cup\{(A_t,Y_t)\}$;
 $\Oset_{t+1}\gets\Oset_t\cup\{A_t\}$
 \State $Q_{t+1}(k)\gets Q_t(k)$ for all $k$
 \If{$B_t=B^{\all}$ and $E_t=0$}
  \State $Q_{t+1}(k)\gets Q_t(k)F_t(B^{\all},z_k)$ using saved factors
 \EndIf
\EndFor
\end{algorithmic}
\end{algorithm}

Center reduction stores one reward per distinct queried action, including
actions that fail the center admission test. In particular, $M_t$ remains the best reward
in the full dataset, and $V_t(B)$ and $N_t^+(B)$ use all observed actions in
$B$, as in \cref{eq:region_statistics}. A skipped positive action can
improve the incumbent, contribute to several regions' information counts
and training losses, and be generated again. Newly admitted regions
inherit all earlier observations in their support. Each optimizer step uses
conditions drawn independently of the fresh action from the pre-query
family $\B_t^{\mathrm p}$, given the history and selected region. The
corrected objectives use the pre-query dataset $\mathcal D_t$. Newly
admitted centers become available in the next round.

At $\delta_{\mathrm{ctr}}=0$, every distinct positive action is admitted,
recovering the full-center policy. A positive threshold enforces spacing
between retained centers; the realized reduction depends on how often
observed positive actions are near existing centers. The rule does not
impose a separately chosen numerical cap on the center count.
No reward-smoothness assumption is used: nearby actions can have different
rewards, and their same-radius balls can contain different promising
actions.

\FloatBarrier
\subsection{Center Counts and Representative Regions}
\label{app:center_geometry}

For each skipped positive action $a$, fix a nearest retained center
$\pi(a)$ at the time it is processed, with deterministic tie-breaking.
Set $\pi(a)=a$ for an admitted center and keep this map fixed thereafter.
For $\rho\in\mathcal R$, define
\begin{equation}
 \rho^+=\min\{r\in\mathcal R\cup\{d\}:
                    r\ge\min(d,\rho+\delta_{\mathrm{ctr}})\}.
 \label{eq:center_inflated_radius}
\end{equation}
Write $B(c,d)=B^{\all}$. The enlarged representative region is already
in the candidate family; the algorithm adds no radii.

\begin{proposition}[Separation, counts, and containment]
\label[proposition]{prop:center_geometry}
At every round, retained centers have pairwise Hamming distance greater
than $\delta_{\mathrm{ctr}}$, and every observed positive action satisfies
$d_H(a,\pi(a))\le\delta_{\mathrm{ctr}}$. In particular,
\begin{align}
 |\mathcal C_t|
 &\le\min\left\{N_t^+(B^{\all}),Q^{d-\delta_{\mathrm{ctr}}},
 \left\lfloor\frac{Q^d}
 {W_{d,Q}(\lfloor\delta_{\mathrm{ctr}}/2\rfloor)}\right\rfloor\right\},
 \label{eq:center_packing}\\
 |\B_t^{\mathrm p}|&\le1+|\mathcal R|\,|\mathcal C_t|.
 \notag
\end{align}
For every observed positive $a$ and $\rho\in\mathcal R$,
\begin{align}
 B(a,\rho)&\subseteq B(\pi(a),\rho^+)\in\B_t^{\mathrm p},\notag\\
 N_t^+(B(\pi(a),\rho^+))&\ge N_t^+(B(a,\rho)),\qquad
 V_t(B(\pi(a),\rho^+))\ge V_t(B(a,\rho)).
 \label{eq:center_containment}
\end{align}
\end{proposition}
\begin{proof}
Admission gives separation and a representative within the threshold.
Since centers are never removed, these properties persist. Balls of
radius $\lfloor\delta_{\mathrm{ctr}}/2\rfloor$ around retained centers
are disjoint, giving the volume bound. Deleting any fixed
$\delta_{\mathrm{ctr}}$ coordinates maps distinct centers to distinct
strings: a collision would imply distance at most
$\delta_{\mathrm{ctr}}$. This gives the bound $Q^{d-\delta_{\mathrm{ctr}}}$.
The Hamming triangle inequality gives containment; the two inequalities for observed-action statistics follow from inclusion.
\end{proof}

A direct admission test costs $O(d|\mathcal C_t|)$; scoring and the
training-condition family use at most $1+|\mathcal R||\mathcal C_t|$
conditions. Savings depend on clustering of observed positive actions.
If $\delta_{\mathrm{ctr}}\le\min\mathcal R$, every menu-radius ball
around the incumbent's representative contains the incumbent, hence
has $D_t=0$. This alone does not ensure a large information count.

\subsection{Shared Information After Admission}
\label{app:center_information}

Let $\tau(B)$ be a retained condition's first pre-round availability
time, with $\tau(B^{\all})=1$. Define
\begin{align}
 M_{\max}&=\min\left\{m_{+,0}+T,Q^{d-\delta_{\mathrm{ctr}}},
 \left\lfloor\frac{Q^d}
 {W_{d,Q}(\lfloor\delta_{\mathrm{ctr}}/2\rfloor)}\right\rfloor\right\},
 \notag\\
 K_{\max}&=1+|\mathcal R|M_{\max},\qquad
 \Lambda_{t;\tau}(B)=\sum_{s=\tau(B)}^{t-1}p_s(B),
 \label{eq:center_admission_exposure}
\end{align}
where $p_s(B)$ is the positive fresh-exploration probability in
\cref{eq:general_shared_exposure}, evaluated under the reduced policy.

\begin{proposition}[Information inherited and acquired after admission]
\label[proposition]{prop:center_admission_information}
For $\delta_N\in(0,1)$, with probability at least $1-\delta_N$,
simultaneously for all admitted conditions and
$\tau(B)\le t\le T+1$,
\begin{equation}
 N_t^+(B)\ge N_{\tau(B)}^+(B)+
 \pos{(1-e^{-1})\Lambda_{t;\tau}(B)-\log(K_{\max}/\delta_N)}.
 \label{eq:center_admission_count}
\end{equation}
\end{proposition}
\begin{proof}
Order conditions by admission, breaking simultaneous ties
deterministically. Conditional on the history at each admission, start
the exposure supermartingale used for \cref{eq:general_shared_count}
at one and allocate failure probability $\delta_N/K_{\max}$.
The maximal inequality and a union over at most $K_{\max}$ admission
indices give the bound. All counted exploration actions are distinct
and positive; earlier observations remain in $N_{\tau(B)}^+(B)$.
\end{proof}

The smaller union uses a deterministic admission cap, not the random
current family size. Its exposure sum starts at admission; inherited
information is included separately.

\subsection{Explicit Readiness After Center Reduction}
\label{app:center_readiness}

The following probabilistic results concern Algorithm~\ref{alg:center_reduction}
with deterministic rewards, a fixed initial dataset, and $T\le N_0$.
Assumption~\ref{ass:cert} is imposed on its actual reachable histories and
retained conditions. For the grid certificate, impose the existing tail
condition \cref{eq:seed_failure_factor} on its global proposals.
The curves $g_\rho$ below are fixed for this implementation; parameters
calibrated for the full-center policy do not transfer automatically.
The regional loss identity \cref{eq:region_alignment} and the
unseen-action improvement result \cref{prop:novel} also apply to retained
conditions under their stated premises.

Take the fixed radius-$\rho$ seed family from
Section~\ref{sec:theory_readiness}, with its cover
\cref{eq:seed_region_cover}. Replace each seed ball $B(a,\rho)$ by
$B(\pi(a),\rho^+)$ and remove duplicates, obtaining
$\B_{\mathrm{seed}}^{\mathrm p}\subseteq\B_1^{\mathrm p}$.
Containment preserves the cover, includes the initial incumbent, and
does not decrease the minimum initial positive count or total positive
support. Thus the original $n_{\mathrm{init}}^+,K_*,L_*$ give conservative
readiness inputs for the replacement family.

\begin{proposition}[Retained-region readiness]
\label[proposition]{prop:center_readiness}
Use the seed cover and support conditions of
\cref{prop:regional_readiness}, with the reduced policy's envelopes.
Choose $z=z_k$, $n_0^+$, and $1\le n<t_0\le T$ satisfying
\cref{eq:explicit_readiness_conditions}, and define $\delta_A$ by
\cref{eq:explicit_readiness_failures}. With probability at least
$1-\delta_A$, simultaneously for $t_0\le t\le T$, $C_t\le z$ and
some $B\in\B_{\mathrm{seed}}^{\mathrm p}$ has
$D_t(B)\le d_0$ and $N_t^+(B)\ge n_0^+$. Consequently,
\begin{equation}
 U_t^{\mathrm p}:=\min_{B\in\B_t^{\mathrm p}}U_t(B)
 \le u_{\mathrm p}:=\min\{1,z+d_0+g_{\rho^+}(n_0^+)\}.
 \label{eq:center_readiness_score}
\end{equation}
\end{proposition}
\begin{proof}
The global exploration component and forced-global-generation
schedule are unchanged, so \cref{lem:explicit_seed_time} gives
$C_{t_0}\le z$ except with probability $\delta_S$.
Before a replacement region reaches $n_0^+$, it contains at least
$K_*-n_0^++1$ unobserved positive actions. Its count therefore increases
with probability at least $\epsilon_s p_L$ per round, using
\cref{eq:theory_exposure_constants}. The stopped acquisition bound
\cref{eq:stopped_acquisition} and a union over at most $L_*$ regions
give simultaneous count readiness except with probability $\delta_L$.
Both readiness properties persist.

If $M_t\le M_0+d_0$, the replacement containing the initial incumbent
has $D_t\le d_0$. Otherwise the preserved cover puts the current
incumbent in a replacement region, giving $D_t=0$. Union the failure
events and use monotonicity of $g_{\rho^+}$ to obtain the score bound.
For $\rho^+=d$, the global score omits the nonnegative $C_t+D_t$ terms
and satisfies the same bound.
\end{proof}

No additional landscape-cover assumption is required for these enlarged
representatives. If all seed centers are retained, no enlargement is
needed and the same proof uses $g_\rho(n_0^+)$ directly.
The exposure alternative \cref{eq:exposure_readiness_alternative}
also applies to the fixed replacement family.

\subsection{Finite-Budget Regret and Baseline Advantage}
\label{app:center_regret}

Let $R_T^{\mathrm p}$ denote the reduced policy's regret. Compute
$\overline R_T^{\mathrm{ref}}$ by \cref{eq:explicit_global_reference}
using its global envelope, and let
$\bar n_t^+=m_{+,0}+\min\{t-1,P_0\}$. Set
$w_t=(1-\epsilon_t)(1-\xi_t)$.

\begin{theorem}[Explicit regret after center reduction]
\label{thm:center_regret}
Under the stated mean and global tail conditions, without local
readiness,
\begin{equation}
 R_T^{\mathrm p}\le\overline R_T^{\mathrm{ref}}+T\delta_C.
 \label{eq:center_global_regret}
\end{equation}
Under \cref{prop:center_readiness}, define
\begin{align}
 \underline G_T^{\mathrm p}
 &=\sum_{t=t_0}^T w_t\pos{g_d(\bar n_t^+)-u_{\mathrm p}},\notag\\
 b_t^{\mathrm p}
 &=\epsilon_t+(1-\epsilon_t)[(1-\xi_t)u_{\mathrm p}+\xi_t].
 \label{eq:center_credit_and_local_cost}
\end{align}
Then
\begin{align}
 R_T^{\mathrm p}
 &\le\overline R_T^{\mathrm{ref}}
       -(1-\delta_A)\underline G_T^{\mathrm p}+T\delta_C,
 \label{eq:center_explicit_regret}\\
 R_T^{\mathrm p}
 &\le(t_0-1)+\sum_{t=t_0}^T b_t^{\mathrm p}
                   +T(\delta_C+\delta_A).
 \label{eq:center_local_regret}
\end{align}
Write $\overline R_T^{\mathrm p}$ for the minimum of these two bounds and $T$.
\end{theorem}
\begin{proof}
The certificate-validity proof uses global pre-draw tail factors;
the global count comparison uses the guaranteed globally uniform
exploration component. Neither requires all positive actions to be
centers, so \cref{lem:seed_validity,lem:global_count} apply unchanged.
Since $B^{\all}$ is a candidate, $U_t^{\mathrm p}\le g_d(N_t^+(B^{\all}))$.
The one-step score argument gives
\begin{equation}
 R_T^{\mathrm p}\le\overline R_T^{\mathrm{ref}}
 -\E\sum_{t=1}^T w_t[g_d(N_t^+(B^{\all}))-U_t^{\mathrm p}]
 +T\delta_C.
 \label{eq:center_master_regret}
\end{equation}
Discarding its nonnegative credit proves \cref{eq:center_global_regret}.
On the readiness event, $U_t^{\mathrm p}\le u_{\mathrm p}$ and
$N_t^+(B^{\all})\le\bar n_t^+$, giving credit at least
$\underline G_T^{\mathrm p}$. It is nonnegative on other histories;
averaging proves \cref{eq:center_explicit_regret}.
For \cref{eq:center_local_regret}, charge one per pre-readiness round.
Later, conditional mean regret is at most $b_t^{\mathrm p}$ on valid,
ready histories, and at most one otherwise. Their failure probability
is at most $\delta_C+\delta_A$; sum these costs.
\end{proof}

With the deterministic fallback $C_t=1-M_t$, the global bound needs
only the mean envelope and uses $\delta_C=0$.

With the same initial dataset and specified baselines, the comparison in
\cref{cor:explicit_advantage} applies with
$\overline R_T=\overline R_T^{\mathrm p}$: the reduced policy has lower
regret than both baselines when
$\overline R_T^{\mathrm p}<\min\{T\bar\Delta_0,\underline R_T^{\mathrm{EG}}\}$.
The sufficient conditions \cref{eq:positive_ucb_condition,eq:positive_eg_condition}
also apply with $b=b_{t_0}^{\mathrm p}$, since the decreasing schedules
give $b_t^{\mathrm p}\le b_{t_0}^{\mathrm p}$ for $t\ge t_0$.

\subsection{Score Penalty from Center Reduction}
\label{app:center_cost}

At a fixed reduced-policy history, let $\B_t^{\mathrm v}$ be the
full-center family reconstructed from its dataset, and put
$U_t^{\mathrm v}=\min_{B\in\B_t^{\mathrm v}}U_t(B)$. These are numerical
scores using the same $C_t$ and curves, without assuming proposal-quality
guarantees for generators at omitted conditions.
For a fixed virtual minimizer $B_t^{\mathrm v}$, define
\begin{equation}
 \omega_t=
 \begin{cases}
 \pos{g_{\rho^+}(N_t^+(B_t^{\mathrm v}))
             -g_\rho(N_t^+(B_t^{\mathrm v}))},
 &B_t^{\mathrm v}=B(a,\rho),\ a\notin\mathcal C_t,\\
 0,&\text{otherwise}.
 \end{cases}
 \label{eq:center_score_penalty}
\end{equation}

\begin{proposition}[Loss of selection flexibility]
\label[proposition]{prop:center_score_loss}
At every history,
\begin{equation}
 0\le U_t^{\mathrm p}-U_t^{\mathrm v}
 \le\min\{\omega_t,\ g_d(N_t^+(B^{\all}))-U_t^{\mathrm v}\}.
 \label{eq:center_score_loss}
\end{equation}
Thus, writing
$G_T^{\mathrm v}=\sum_{t=1}^T w_t[g_d(N_t^+(B^{\all}))-U_t^{\mathrm v}]$
and $L_T^{\mathrm{ctr}}=\sum_{t=1}^T w_t(U_t^{\mathrm p}-U_t^{\mathrm v})$,
\begin{equation}
 R_T^{\mathrm p}\le\overline R_T^{\mathrm{ref}}
       -\E G_T^{\mathrm v}+\E L_T^{\mathrm{ctr}}+T\delta_C,
 \qquad 0\le L_T^{\mathrm{ctr}}\le\sum_{t=1}^T w_t\omega_t.
 \label{eq:center_credit_loss}
\end{equation}
\end{proposition}
\begin{proof}
The retained family is a subset of the virtual family. If a virtual
minimizer is retained, their minimum scores agree. Otherwise
\cref{eq:center_containment} supplies an enlarged representative
with no larger $D_t$ and no smaller $N_t^+$. Monotonicity in the count
and the one-Lipschitz score cap bound the increase by $\omega_t$.
If the representative is global, omitting $C_t+D_t\ge0$ only
improves this comparison. The available global score gives the second
upper bound in \cref{eq:center_score_loss}. Split the credit in
\cref{eq:center_master_regret} into $G_T^{\mathrm v}-L_T^{\mathrm{ctr}}$.
\end{proof}

For the explicit readiness bounds, put
$\Delta g=\pos{g_{\rho^+}(n_0^+)-g_\rho(n_0^+)}$ and
$u_0=\min\{1,z+d_0+g_\rho(n_0^+)\}$.
Holding the curve family and readiness inputs fixed,
$(u_{\mathrm p}-u_0)_+\le\Delta g$. Hence the direct local upper bound
increases by at most
\begin{equation}
 \Delta g\sum_{t=t_0}^T w_t,
 \label{eq:center_local_debit}
\end{equation}
relative to the same numerical expression with $u_0$.
The explicit regional credit decreases by at most this same quantity,
so the credit-based regret bound increases by at most
$(1-\delta_A)\Delta g\sum_{t=t_0}^T w_t$.
These compare bounds under matched inputs, not regrets of separately
trained policies. At $\delta_{\mathrm{ctr}}=0$, $\rho^+=\rho$ and
the full-center expressions are recovered.

For active power-law curves, the penalty is computed directly from
\cref{eq:power}. If the relevant floors coincide at $f$, let
$v=\tau_{\rho^+}/\tau_\rho
=[W_{d,Q}(\rho^+)/W_{d,Q}(\rho)]^\beta$. Then
\begin{align}
 g_{\rho^+}(n^+)-g_\rho(n^+)
 &=(1-f)\bigl[(1+n^+/(v\tau_\rho))^{-\alpha}
                         -(1+n^+/\tau_\rho)^{-\alpha}\bigr],\notag\\
 &\le(1-f)\min\left\{1,
       \left(\frac{\alpha}{\alpha+1}\right)^{\alpha+1}\log v\right\}.
 \label{eq:center_power_penalty}
\end{align}
The bound follows by integrating
$\partial g/\partial\log\tau=(1-f)\alpha x/(1+x)^{\alpha+1}$,
where $x=n^+/\tau$; its maximum is
$(1-f)(\alpha/(\alpha+1))^{\alpha+1}$.
The penalty is zero for $v=1$ and decays as $O((n^+)^{-\alpha})$
for fixed $v$ as $n^+\to\infty$.
Equal floors are only a specialization of this calculation; the preceding
results allow different floors, with limiting penalty
$\pos{f_{\rho^+}-f_\rho}$ when both curves are active.
If enlargement reaches $d$, the global guarantee remains available,
although the readiness comparison may provide no positive regional credit.

\clearpage
\section{Benchmarks and Evaluation Protocols}
\label{app:simulation_setups}

\subsection{LatentCode Benchmark}
\label{app:structured_categorical}

We use synthetic categorical landscapes with hidden structure across action
coordinates. Every action in $\A=\{0,\ldots,Q-1\}^d$ is valid, and a query
returns its deterministic reward. The two variants below share a latent-code
construction, unequal center qualities, and reward decay around each center.
The learner observes queried actions and their rewards; latent codes,
centers, the hidden presentation transform, reward weights, and the optimum
are available only to the evaluator.

\paragraph{Shared reward construction.}
Let $z\in\{0,\ldots,Q-1\}^{k}$ be a latent code, $c(z)\in\A$ its encoded
center, and $v_i>0$ fixed latent-coordinate weights. Its quality is
\[
 C(z)=\frac{\sum_{i=1}^{k}v_i z_i}{(Q-1)\sum_{i=1}^{k}v_i}.
\]
For an action $a$, let $z^*(a)$ index the nearest center under ordinary
Hamming distance, breaking ties by the smallest latent index in lexicographic
order. Let $D_w(a,c)$ be the sum of fixed positive coordinate weights over
positions where $a$ and $c$ differ. The reward is
\begin{equation}
 \mu(a)=
 \begin{cases}
 C(z^*(a))\exp\{-0.55\,D_w(a,c(z^*(a)))\},
       &d_H(a,c(z^*(a)))\le2,\\
 0,    &d_H(a,c(z^*(a)))>2.
 \end{cases}
 \label{eq:structured_reward}
\end{equation}
The construction provides related rewarding actions within a much larger
space, while retaining zero-reward actions outside the center neighborhoods.
Both fixed landscapes have a unique reward-one action, used by the evaluator
as the regret reference. For each variant, the landscape and hidden
presentation transform are held fixed across methods and policy seeds.

\subsubsection{Binary variant: \texorpdfstring{$Q=2$, $d=15$}{Q=2, d=15}}
\label{app:setup_q2d15}

This variant has $N=2^{15}=32{,}768$ actions. Its $k=5$ binary latent
coordinates yield $32$ centers. Encode each code by concatenating $z$, a
one-position cyclic rotation of $z$, and $1-z$, giving a length-fifteen
canonical center. A fixed hidden coordinate permutation and binary XOR
mask determine its observed presentation. The latent weights are
$(0.95,1.30,0.70,1.55,1.10)$. Rewards follow
\cref{eq:structured_reward} with support radius two.

\subsubsection{Four-category variant: \texorpdfstring{$Q=4$, $d=10$}{Q=4, d=10}}
\label{app:setup_q4d10}

This variant has $N=4^{10}=1{,}048{,}576$ actions. Its $k=3$ four-category
latent coordinates yield $64$ centers. The canonical encoding concatenates
$z$, a one-position cyclic rotation of $z$, $3-z$, and the checksum
$\sum_i z_i\bmod4$. A fixed hidden coordinate permutation and coordinate-wise
symbol offsets modulo four produce the observed centers. The latent weights
are $(0.95,1.30,0.70)$. Distinct centers have minimum Hamming distance four.
The radius-two support neighborhoods contain $26{,}176$ distinct actions,
of which $25{,}740$ have strictly positive reward. Rewards again follow
\cref{eq:structured_reward}.

\paragraph{Frozen coordinate transforms.}
Both landscape seeds are zero and indices below are zero-based.
The evaluator's observed coordinate $j$ uses canonical coordinate
$\sigma_j$ plus an offset modulo $Q$ (XOR for $Q=2$).
For the binary variant the permutation, offsets, and observed-coordinate
mismatch weights are
\[
\begin{aligned}
 \sigma &= (2,11,3,10,0,4,7,5,14,12,6,9,13,8,1),\\
 o &= (1,0,1,1,1,0,0,1,0,1,0,0,0,0,0),\\
 w &= (1.20,0.95,1.35,0.75,1.10,0.90,1.25,0.85,
        1.15,1.00,1.15,0.90,1.30,0.80,1.05).
\end{aligned}
\]
For the four-category variant they are
\[
\begin{aligned}
 \sigma &= (4,6,2,7,3,5,9,0,8,1),\\
 o &= (2,2,3,2,2,2,2,3,1,3),\\
 w &= (1.10,1.25,1.35,0.85,0.75,0.90,1.00,1.20,1.15,0.95).
\end{aligned}
\]
These parameters belong to the evaluator. The learner sees only
queried actions and rewards.

\subsubsection{Initialization and comparisons}
\label{app:structured_protocols}

In the protocol with initial data, all compared methods receive the same fixed initial dataset
of $64$ distinct actions with rewards in $[0.08,0.30]$, selected uniformly
from eligible actions using dataset seed zero. Each variant uses a fixed
initial dataset constructed this way. Its acquisition is outside the
online query budget. This protocol evaluates learning from shared initial data with positive
rewards.

Figure~\ref{fig:global_generation} uses the saved state/time-only DFM and
DDiff versions on the binary landscape, with generation over the full
action space, horizon $T=10{,}000$, and policy/model seeds $0$--$19$.
UCB1 gives unobserved actions
infinite index and therefore continues initialization while unqueried actions
remain. The deterministic $\epsilon$-greedy baseline explores fresh actions
and otherwise replays the best observed action, with schedule
$\epsilon_t=1/t$. The generative policies use $\epsilon_t=t^{-1/4}$;
their distinct exploration schedule is part of the executed policy comparison.
All executed reward queries,
including repeated actions, consume one round.

For each trajectory, cumulative regret is
$\sum_{s=1}^{t}(1-\mu(A_s))$. With the landscape and initial dataset held
fixed, aggregation across policy/model seeds measures variation from
policy and model randomness on that problem instance. Horizons, seed
counts, exploration schedules, training budgets, and uncertainty summaries
are reported for each comparison.

Both global models use two hidden layers of width $128$, reward-weight parameter
$\kappa=10$, Adam learning rate $10^{-3}$, $200$ pretraining steps,
and $m=8$ actions sampled from the current dataset per condition. Each corrected update samples
$128$ condition instances, all global here, with $m$ actions sampled from the current dataset per instance and the shared fresh exploratory endpoint. Each exploration query triggers one
gradient update, and generation queries do not trigger an update.
DFM uses $20$ flow steps; DDiff uses $20$ diffusion steps with a linear
corruption schedule from $0.02$ to $0.2$ followed by terminal uniform
corruption, and auxiliary cross-entropy coefficient $0.001$.
The unconditioned networks receive no ball inputs. These plots retain the
saved method implementations and parameters; they are separate from the
controlled proposal-quality study below.
Mean final regret $\pm$ one sample standard error is
$5828.82\pm126.54$ (DFM), $5547.40\pm64.06$ (DDiff),
$7081.70\pm8.20$ ($\epsilon$-greedy), and $9817.57\pm1.44$ (UCB1).
The figure manifests record exact config IDs, per-seed trajectory hashes,
source hashes, and fully resolved parameters. No cold-start or four-category
results enter Figure~\ref{fig:global_generation}.

\subsection{MovieLens: Five-Movie Slates from a 50-Movie Catalogue}
\label{app:movielens_setup}

We construct a slate bandit from the
\href{https://grouplens.org/datasets/movielens/32m/}{MovieLens 32M release}
\citep{harper2015movielens}, using ratings from user $175325$.
The fixed catalogue contains $13$ movies rated at least $4.5$ and $37$
rated below $4.5$, sampled within these strata with catalogue seed
$20261003$. An action is an unordered subset $S$ of five distinct movies,
represented by a length-$50$ binary vector with five ones; hence
$|\mathcal A|=\binom{50}{5}=2{,}118{,}760$.
For the hidden individual ratings $v_i\in[0.5,5]$, the reward is
\begin{equation}
 \mu(S)=\frac{[\frac{1}{5}\sum_{i\in S}v_i-c]_+}{5-c},
 \qquad c=3.5,
 \label{eq:movielens_reward}
\end{equation}
where $[u]_+=\max\{u,0\}$. Every five-movie subset is valid, including
zero-reward slates. The learner observes only the scalar slate reward,
with no individual ratings or rating-derived features. Thus the ratings
are observed preference data, while the slate reward and stratified
catalogue are our experimental construction. All MovieLens results
reported here use the fixed $c=3.5$ setup.

Locality uses the swap distance
$d_{\mathrm{sw}}(S,C)=5-|S\cap C|$, equal to half the binary Hamming
distance. A radius-$\rho$ ball contains
$\sum_{j=0}^{\rho}\binom{5}{j}\binom{45}{j}$ valid slates.
The full local radius menu is $\{1,2,3,4\}$; the global condition covers
all valid slates. Center reduction uses $\delta_{\mathrm{ctr}}=1$
in swap distance.

\paragraph{MovieLens source, prior, and decoding.}
DFM starts uniformly over the selected swap ball. Draw the number $j$
of swaps with weight $\binom{5}{j}\binom{45}{j}$, then draw the $j$
removals and $j$ additions uniformly from center and outside items,
respectively. The full-space source samples a uniform five-item
subset. DDiff starts from independent uniform binary coordinates
in both conditions. Intermediate binary states can represent invalid
slates.

Both generators decode a feasible five-item subset by maximizing
summed coordinate scores $2x_i+p_i(1)-p_i(0)$, with $x_i$ the
sampled final binary value and $p_i$ the final model probabilities.
The global decoder takes the five highest scores. Within a swap
ball, the decoder considers every allowed swap count $j$ by taking
the best $5-j$ scores among center items and the best $j$ outside
scores. Ties between swap counts favor fewer swaps, and stable index
order resolves equal per-item scores. The queried slate therefore
has five items and lies in the selected ball.

\subsection{TFBind8: A Fixed SIX6 Sequence-Score Lookup}
\label{app:tfbind8_setup}

We use the \texttt{SIX6\_REF\_R1} condition of the Design-Bench
TFBind8 benchmark \citep{trabucco2022designbench}. Actions are ordered
length-$8$ DNA sequences over $\{\mathrm A,\mathrm C,\mathrm G,\mathrm T\}$,
so $|\mathcal A|=4^8=65{,}536$. The frozen source arrays come from the
\href{https://huggingface.co/datasets/beckhamc/design_bench_data/tree/79006c5105c6d0da75b2d9b599f31a5e74136778/tf_bind_8-SIX6_REF_R1}{pinned data mirror}.
Their $65{,}792$ rows cover every sequence, with $256$ duplicate rows
having identical scores. We retain one score per distinct sequence in
lexicographic $\mathrm A<\mathrm C<\mathrm G<\mathrm T$ order.
Reverse-complement pairs share scores but remain distinct actions;
arbitrary permutations of base positions are not equivalent.

Let $s(x)\in[0,1]$ be the stored Design-Bench normalized enrichment
score. We apply no additional min--max normalization and define
\begin{equation}
 \mu(x)=\frac{[s(x)-0.6]_+}{0.4}.
 \label{eq:tfbind8_reward}
\end{equation}
Every sequence is valid, including those with zero transformed reward.
The optimal transformed reward is $1$. ``Exact'' denotes lookup evaluation
of the recorded score, rather than a learned surrogate. Repeated queries
return the same scalar reward; the full score table is evaluator-only.

Locality uses Hamming distance, counting base substitutions. A radius-$\rho$
ball contains $\sum_{j=0}^{\rho}\binom{8}{j}3^j$ sequences. The full local
radius menu is $\{1,\ldots,7\}$, and the global radius is $8$.
Generated sequences are projected into the selected ball, preserving an
already feasible endpoint. Center reduction uses $\delta_{\mathrm{ctr}}=2$:
a new positive-reward action becomes a center only if its distance from
every retained center exceeds $2$. The selected DFM and DDiff comparisons
use $m=4$ and one optimizer update per exploration query.

Appendices~\ref{app:main_dfm_settings} and~\ref{app:matched_replay}
give the shared evaluation settings and replay schedules.

\subsection{Settings for the Main ARC-GO and Unconditioned Comparisons}
\label{app:main_dfm_settings}
Figures~\ref{fig:regret_dfm} and \ref{fig:radius_selection_dfm} use the
same ARC-GO configuration with DFM within each setup.
Table~\ref{tab:main_dfm_settings} records the settings for both
generators in the six within-generator comparisons in
Table~\ref{tab:main_regret_summary}. The LatentCode configuration here
is the four-category $Q=4$, $d=10$ variant, separate from the binary
experiment in Figure~\ref{fig:global_generation}.

\begin{table}[!htbp]
 \centering
 \caption{Setup-specific settings for the main ARC-GO comparisons with
 DFM and DDiff. $m$ caps the number of positive-reward archive samples per training
 condition. A new center is retained only when its distance from every
 retained center exceeds the listed threshold.}
 \label{tab:main_dfm_settings}
 \begin{tabular}{lccc}
  \toprule
  Setting & LatentCode ($Q=4$, $d=10$) & MovieLens & TFBind8\\
  \midrule
  Online queries & $10{,}000$ & $5000$ & $10{,}000$\\
  Local radius menu & $1$--$9$ & $1$--$4$ & $1$--$7$\\
  Local distance & Hamming & Swap & Hamming\\
  Center threshold & $1$ & $1$ & $2$\\
  Dataset samples per condition ($m$) & $8$ & $8$ & $4$\\
  Initial dataset size & $64$ & $64$ & $64$\\
  Initial reward band & $[0.08,0.30]$ & $[0.10,0.30]$ & $[0.08,0.30]$\\
  Dataset seed & $0$ & $0$ & $0$\\
  Policy/model seeds & $0$--$19$ & $0$--$19$ & $0$--$19$\\
  \bottomrule
 \end{tabular}
\end{table}

Both generators use two hidden layers of width $256$, minibatch
size $128$, Adam learning rate $10^{-3}$, reward-weight parameter
$\kappa=10$, and $200$ pretraining steps. DFM uses $20$ flow steps.
DDiff uses $20$ diffusion steps with linear corruption probabilities
from $0.02$ to $0.2$ before a terminal uniform corruption step
and an auxiliary cross-entropy weight of $0.001$. Each exploration
query triggers one optimizer update; generation queries trigger
none. Runs use CPU execution with one thread.
For each setup, we sample the fixed initial dataset uniformly from
actions within the reward band in Table~\ref{tab:main_dfm_settings}.
MovieLens and TFBind8 use rejection sampling. The compared methods share
that dataset, and its acquisition is outside the online budget.

Both ARC-GO implementations use $\epsilon_t=t^{-1/4}$, $\xi_t=0.5t^{-1/4}$,
and $\gamma=0.1$. The scoring parameters are $\alpha=1$, $\beta=0.5$,
$\tau_0=1$, and floor $0.1$. Positive-action counts are frozen at the
last model update. The seed grid is disabled, with $C_t=1-M_t$.
The full action space is an additional candidate alongside each local menu.

Within each model family, the unconditioned comparators match
$m$, network width, minibatch, optimizer, reward weight, pretraining,
sampler resolution, and exploration schedule, with state/time inputs
and generation over the full space.
Center thresholds and local menus apply to the ARC-GO runs.
All executed queries count against the horizon. Regret curves average the same $20$ paired seeds
with one sample standard error. Radius shares pool all selected policy
regions, including forced global choices, in $100$-round windows.
The radius selections in Figure~\ref{fig:radius_selection_dfm} are recorded
after the reserved-global override and before fresh-action fallback.
Global is lime green, and adjacent radii are grouped as indicated in each
panel's legend. The local menus, online budgets, and setup-specific shared
$64$-action initial datasets are listed in Table~\ref{tab:main_dfm_settings}.

\subsection{UCB1, Replay, and Exploration Schedule Sensitivity}
\label{app:matched_replay}

UCB1 gives unobserved actions infinite index and breaks ties uniformly.
It remains in initialization throughout these horizons, drawing unseen
actions without replacement. With probability $\epsilon_t=t^{-q}$,
replay draws uniformly from the full unseen pool. On other rounds it
repeats the best observed action, including the initial archive. All
comparisons use the same reward function, starting archive, query
budget, and $20$ policy seed IDs within each benchmark.

Table~\ref{tab:replay_baselines} reports the final regret for UCB1 and
both replay schedules. The $q=1$ schedule calls for about $9.8$ fresh
queries over $10{,}000$ rounds in expectation. The $q=0.25$ schedule
uses the same fresh-query probability as the generators and calls for
about $1{,}333$. Figure~\ref{fig:regret_ddiff} includes trajectories
for both replay schedules alongside the DDiff policies.

\begin{table}[!htbp]
 \centering
 \caption{Mean final cumulative regret for the baseline comparisons over
 $20$ seeds, rounded to the nearest integer. Replay uses fresh exploration
 at $1/t$ or $t^{-1/4}$. The query budgets match
 Table~\ref{tab:main_regret_summary}.}
 \label{tab:replay_baselines}
 \small
 \setlength{\tabcolsep}{5pt}
 \begin{tabular}{@{}lrrrrr@{}}
  \toprule
  & & \multicolumn{2}{c}{Replay} & \multicolumn{2}{c}{ARC-GO} \\
  \cmidrule(lr){3-4}\cmidrule(l){5-6}
  Setup & UCB1 & $1/t$ & $t^{-1/4}$ & DFM & DDiff \\
  \midrule
  LatentCode & $9{,}959$ & $7{,}153$ & $6{,}964$ & $5{,}426$ & $5{,}404$ \\
  MovieLens & $4{,}578$ & $3{,}095$ & $1{,}913$ & $2{,}012$ & $1{,}926$ \\
  TFBind8 & $9{,}329$ & $5{,}763$ & $1{,}749$ & $5{,}172$ & $5{,}004$ \\
  \bottomrule
 \end{tabular}
\end{table}

Both ARC-GO implementations have lower mean final regret than UCB1
and $1/t$ replay on all three benchmarks. At $q=0.25$, the replay
means and standard errors are $6{,}963.63\pm102.86$ on LatentCode,
$1{,}912.78\pm67.37$ on MovieLens, and $1{,}749.21\pm48.70$ on
TFBind8. The $q=0.25$ TFBind8 run used an Apple M3 CPU.

At that exponent both ARC-GO implementations achieve lower mean
regret than replay on LatentCode, and replay achieves lower mean
regret than both on TFBind8. On MovieLens, the mean differences
(ARC-GO minus replay) are $99$ for DFM and $13$ for DDiff, with
paired $95\%$ confidence intervals $[-122,320]$ and $[-194,220]$.
On TFBind8, the corresponding differences are $3{,}422$ and
$3{,}255$, with intervals $[2{,}660,4{,}185]$ and $[2{,}591,3{,}919]$.

Figure~\ref{fig:tfbind8_replay_sweep} shows the separate exploratory
TFBind8 sweep. The lowest observed mean is at $q=0.4$. At $q=0.3$ and $0.5$, replay also
has lower mean final regret than both radius-one ARC-GO variants
($3{,}470$ with DFM and $3{,}459$ with DDiff).

\begin{figure}[H]
 \centering
 \includegraphics[width=0.77\linewidth]{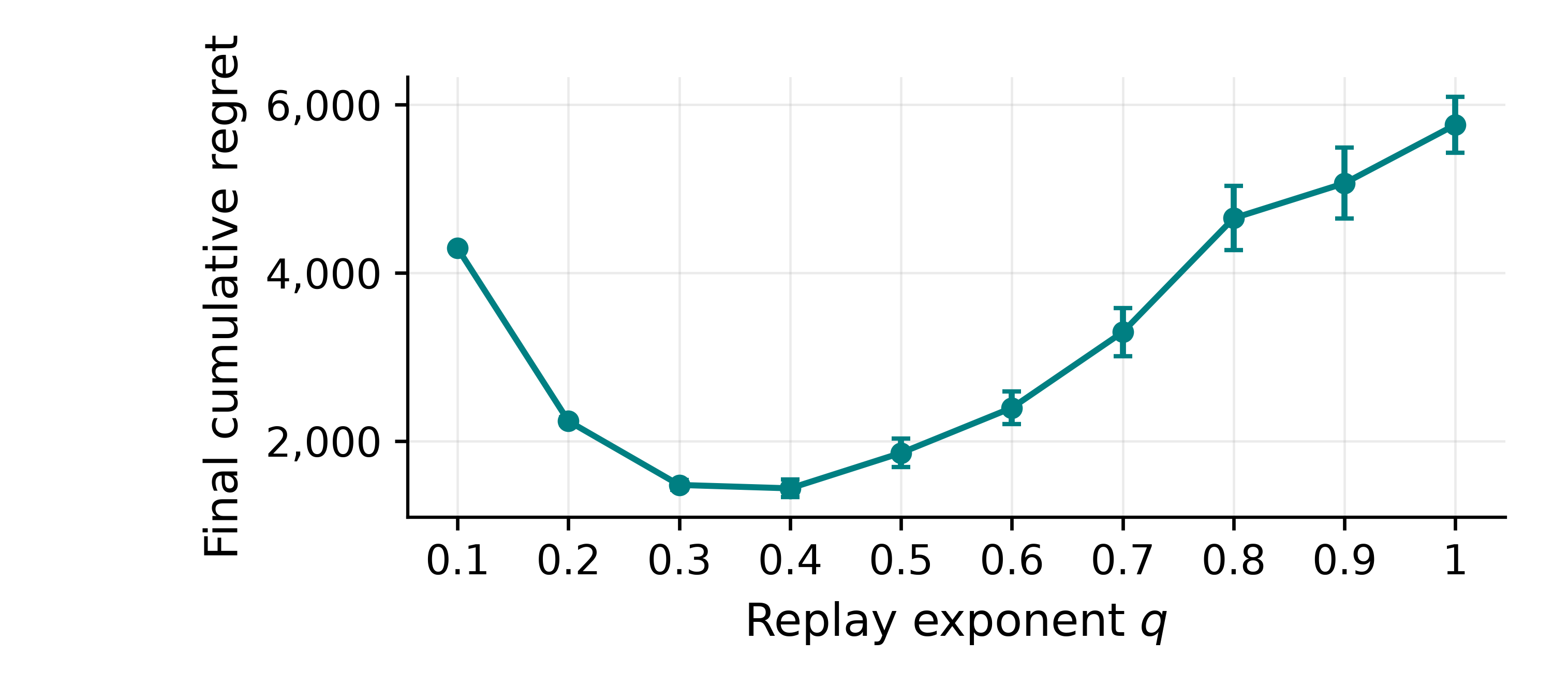}
 \caption{Exploratory TFBind8 replay sweep over $10{,}000$ queries.
 Points show mean final cumulative regret across $20$ seeds, with
 one-standard-error bars. The sweep varies $q$ in the fresh-query
 probability $\epsilon_t=t^{-q}$.}
 \label{fig:tfbind8_replay_sweep}
\end{figure}

\subsection{MovieLens Unseen-Action Evaluation}
\label{app:movielens_unseen_protocol}

Figure~\ref{fig:movielens_generalization} compares generated and uniformly
sampled unseen slates within the same greedily selected region at frozen
MovieLens checkpoints. At each checkpoint, we draw $5000$ model proposals
and $5000$ uniform draws with replacement from the unseen slates in the
region. Unseen actions are absent from the current dataset, including the
initial dataset. Evaluation neither
updates the model nor consumes the online query budget.

For each model and checkpoint, the generated and uniform curves use the
same contributing seeds. Their number ranges from $16$ to $20$ for DFM
and from $18$ to $20$ for DDiff.
Lines show means and bands one standard error across those seeds.
Checkpoints through round $1000$ are equally spaced horizontally for
display; round $0$ follows pretraining.

\subsection{Controlled DFM and DDiff Proposal-Quality Protocol and Findings}
\label{app:controlled_quality_protocol}

This diagnostic uses the fixed binary landscape in
Appendix~\ref{app:setup_q2d15} and its $64$-action initial dataset.
The three centers are zero-based ranks $0,21,42$ of that dataset sorted
by descending reward, then lexicographic action. The fixed panel contains
their nine balls at radii $4,6,8$ and the full space (radius label $15$).
All seeds share the landscape, dataset, and panel.

Acquisition cycles through the nine local balls. With probability $p$,
it draws uniformly from the ball's remaining positive actions; otherwise
it draws uniformly from all remaining actions in that ball.
Thus $p$ is a mixture weight, not the resulting positive-action fraction.
If the positive pool is exhausted, sampling is uniform over the remaining
actions; exhausted balls are skipped. Counts are updated in all
overlapping regions. This oracle-assisted protocol isolates information
acquisition and learning, rather than executing the adaptive policy.
Each new action is inserted before one reward-weighted optimizer update
using only the current dataset. Acquisition propensities are not training weights;
the fresh inverse-probability term in \cref{eq:region_estimator} is absent.

\begin{center}
\begin{tabular}{@{}ll@{}}
\toprule
Setting & Executed value\\
\midrule
Generators / reward weight & DFM and DDiff / $\kappa=10$\\
Hidden width / batch size & $128$ / $128$\\
Dataset samples per condition & $8$\\
Learning rate / sampler steps & $0.001$ / $20$ for each model\\
Pretraining / subsequent updates & $200$ / $1800$\\
Training conditions & Uniformly sampled from the fixed panel\\
Acquisition mixture weights & $p=0.25,0.75$\\
Calibration / evaluation seeds & $0$--$9$ / $10$--$19$\\
Evaluation acquisition counts & $0,9,27,90,270,540,900,1350,1800$\\
Proposals per region and checkpoint & $5000$, in batches of $250$\\
Execution & CPU\\
\bottomrule
\end{tabular}
\end{center}

DDiff uses a linear corruption schedule with noise parameters from
$0.02$ to $0.2$, a uniform terminal prior, and auxiliary loss weight
$0.001$. Both models use the conditioned samplers and terminal decoding
described in Appendix~\ref{app:regional_implementations}.

For each model, the study includes all $40$ runs: $20$ seeds for each of
the two acquisition probabilities, split into ten calibration and ten
held-out seeds per probability. Each model contributes $3600$
region-seed-checkpoint measurements, split equally into calibration and
held-out sets, totaling $18$ million evaluation proposals per model.
The initial checkpoint follows pretraining and, within each model, has
the same measurements across probabilities for each seed.

For each split, simultaneous two-sided empirical-Bernstein intervals use
failure allowance $0.05$ over all its measurements.
Separately for each model, fit one floor per radius and shared
$\alpha,\beta,\tau_0$ jointly across
both probabilities, minimizing the mean calibration envelope subject to
covering every calibration upper interval. The finite grid and
deterministic local refinement use calibration data only.
The frozen DFM fit has $\alpha=0.13237$, $\beta=0.9$, $\tau_0=0.0016498$,
and floors $(0.00789,0.24513,0.33853,0.58671)$ for radii $(4,6,8,15)$.
The DDiff fit has $\alpha=0.51642$, $\beta=0.9$, $\tau_0=0.0024628$,
and floors $(0.52272,0.63470,0.68448,0.76495)$ for the same radii.
These parameters define separate calibrated upper envelopes.
Fitted floors are not measurements of
asymptotic error, and the fitting procedure neither establishes a unique
power law nor compares alternative curve families.

\begin{table}[H]
 \centering
 \caption{Held-out proposal-gap coverage across both acquisition
 probabilities. The number of measurements is per generator. Point and
 Upper count estimated mean gaps and upper interval bounds at or below
 the envelope, respectively. Clear counts lower interval bounds above
 the envelope. Mean is the average envelope value.}
 \label{tab:heldout_envelope_coverage}
 \small
 \setlength{\tabcolsep}{4pt}
 \begin{tabular}{@{}rr*{8}{r}@{}}
  \toprule
  & & \multicolumn{4}{c}{DFM} & \multicolumn{4}{c}{DDiff} \\
  \cmidrule(lr){3-6}\cmidrule(l){7-10}
  Radius & Measurements & Point & Upper & Clear & Mean
                       & Point & Upper & Clear & Mean \\
  \midrule
  $4$ & $540$ & $536$ & $536$ & $4$ & $0.6621$ & $536$ & $535$ & $4$ & $0.6505$ \\
  $6$ & $540$ & $540$ & $539$ & $0$ & $0.7740$ & $540$ & $540$ & $0$ & $0.7538$ \\
  $8$ & $540$ & $540$ & $537$ & $0$ & $0.8164$ & $538$ & $538$ & $2$ & $0.7989$ \\
  $15$ & $180$ & $180$ & $180$ & $0$ & $0.8838$ & $180$ & $180$ & $0$ & $0.8484$ \\
  \bottomrule
 \end{tabular}
\end{table}

Table~\ref{tab:heldout_envelope_coverage} gives the counts by radius.
For DFM, both probabilities have $898/900$ point means covered and two
clear exceedances. Four additional intervals are inconclusive because they
straddle the envelope. The largest point excess is $0.1150$:
at $p=0.25$, seed $16$, the first center's radius-four ball after $90$
acquisitions has mean gap $0.8578$ against envelope $0.7427$, with interval
$[0.8465,0.8691]$. This failure is hidden by the seed/center averages
in Figure~\ref{fig:proposal_quality_powerlaw}.
For DDiff, both probabilities have $897/900$ point means covered and
three clear exceedances. Upper-interval coverage is $1793/1800$ overall,
with one additional inconclusive interval at $p=0.25$. The largest point
excess is $0.1014$: at $p=0.25$, seed $16$, the first center's radius-four
ball after $90$ acquisitions has mean gap $0.8015$ against envelope
$0.7001$, with interval $[0.7847,0.8183]$.
These individual failures can also be hidden by averaging.
Those averages plot the mean individual envelope against mean $n^+$,
not the envelope evaluated at mean $n^+$. Coverage fractions describe the
tested measurements on this fixed controlled study; they are not
probabilities of validity over adaptive histories.

\subsubsection{Additional Proposal-Quality Summary}
\label{sec:controlled_quality_results}

Across both acquisition mixture weights, held-out point
coverage is $1796/1800$ ($99.78\%$) for DFM and $1794/1800$ ($99.67\%$)
for DDiff. There are four and six clear exceedances, respectively,
whose lower uncertainty bounds also exceed the envelope; another four
DFM intervals and one DDiff interval straddle it. Upper-interval coverage
is $1792/1800$ ($99.56\%$) and $1793/1800$ ($99.61\%$), respectively.
The envelopes are nontrivial: their held-out means are $0.7641$ for DFM
and $0.7458$ for DDiff, with $1723/1800$ and $1800/1800$ values at most $0.9$.

The $1{,}800$ measurements per model are repeated region and checkpoint
evaluations of $20$ held-out histories. Averaging across seeds and centers
in Figure~\ref{fig:proposal_quality_powerlaw} conceals individual
exceedances. The mean envelope along ordinary adaptive histories and the
tail condition for the optional grid remain assumptions.

\clearpage
\section{Proposal Reward Gaps and Tail Bounds}\label{app:quality_interpretation}
A useful interpretation separates the reward preference of the target
from error in learning and sampling it. Define
$e_t^+(B)=\TV(P_t(\cdot\mid B),q_{\kappa,B}^+)$, where total variation is
$\TV(P,Q)=\tfrac12\sum_a|P(a)-Q(a)|$.
For comparison with the positive-weighted target in
\cref{eq:region_target}, define the auxiliary Gibbs distribution
$q_{\kappa,B}(a)\propto e^{\kappa\mu(a)}$ on $B$.
For a reward tolerance $a\ge0$, define the fraction of actions in $B$ whose
reward is within $a$ of the best reward in $B$ by
\begin{equation}
 p_B(a):=\frac{|\{x\in B:\mu(x)\ge\mu_B^\star-a\}|}{|B|}.
 \label{eq:nearoptimalfraction}
\end{equation}
For any ball $B$ containing a positive-reward action, define the intrinsic target bias
\begin{equation}
 b_\kappa^+(B):=\mu_B^\star-\E_{A\sim q_{\kappa,B}^+}\mu(A).
 \label{eq:positivebias}
\end{equation}
\begin{proposition}[Positive weighting preserves target-quality bounds]
\label[proposition]{prop:positive}
If $B$ contains a positive-reward action, then $q_{\kappa,B}^+$ has mean reward at least
that of $q_{\kappa,B}$ and no larger probability of any lower-reward tail.
In particular, for $z>a\ge0$,
\begin{align}
 \mu_B^\star-\E_{P_t}\mu
 &\le b_\kappa^+(B)+e_t^+(B),\label{eq:quality_decomposition}\\
 b_\kappa^+(B)
 &\le\min\{1,\log|B|/\kappa,\ a+\log(1/p_B(a))/\kappa\}, \label{eq:bias}\\
 \Prob(Z_t(B)>z\mid\Hist_t)
 &\le\min\{1,e^{-\kappa(z-a)}/p_B(a)+e_t^+(B)\}.
 \label{eq:directtail}
\end{align}
\end{proposition}
\begin{proof}
The positive target reweights $q_{\kappa,B}$ by the increasing function
$v(r)=1-e^{-\kappa r}$. For any increasing $f$,
$\operatorname{Cov}(f(R),v(R))\ge0$, as follows by averaging
$(f(R)-f(R'))(v(R)-v(R'))\ge0$ for independent copies. Thus reweighting
increases mean reward and decreases lower-tail probabilities.
For $Z=\E_{\Unif(B)}e^{\kappa\mu}$,
$\log Z\ge\kappa(\mu_B^\star-a)+\log p_B(a)$ and
$\kappa\E_{q_{\kappa,B}}\mu\ge\log Z$ by nonnegativity of KL divergence.
This proves the bias bound; take $a=0$ and $p_B(0)\ge1/|B|$ for the volume
version. Dividing an upper bound $e^{\kappa(\mu_B^\star-z)}$ on the
unnormalized mass of low-reward actions by the same lower bound on $Z$ gives the tail.
Total variation changes bounded reward means and event probabilities by
at most $e_t^+(B)$.
\end{proof}

Obtain a target-bias bound $\bar b_\rho$ from \cref{eq:bias} using
$p_B(a_\rho)\ge\underline p_\rho>0$, or the universal choice
$a_\rho=0$ and $\underline p_\rho=1/W_{d,Q}(\rho)$. With
$n^+=N_t^+(B)$, a bound
$e_t^+(B)\le e_{\infty,\rho}+a_{e,\rho}(1+n^+/\tau_\rho)^{-\alpha}$
then gives
\begin{equation}
 g_\rho^{\mathrm{pop}}(n^+)=
 \min\{1,\bar b_\rho+e_{\infty,\rho}
                       +a_{e,\rho}(1+n^+/\tau_\rho)^{-\alpha}\},
 \label{eq:popcurve}
\end{equation}
The same TV bound applies in \cref{eq:directtail}. The optional grid
uses the separate condition in Appendix~\ref{app:quality_tails}.

\subsection{From Learning Error to Proposal Quality}
\label{app:quality_learning}

\paragraph{Discrete diffusion.}
Fix $B$ and the pre-query history, including $\phi$, and write
$q_B=q_{\kappa,B}^+$. Let $\mathsf Q_B$ be the forward path law from
$q_B$ and $\mathsf R_{\phi,B}$ the learned reverse path law on the same
coordinates. The exact terminal prior and \cref{eq:regional_ddvb} give
\begin{equation}
 \mathrm{KL}(\mathsf Q_B\|\mathsf R_{\phi,B})
 =\E_{q_B}\ell_\phi^{\mathrm{VB}}(A,B)-H(q_B),
 \label{eq:proposal_ddiff_path_kl}
\end{equation}
The $\log q_B(A)$ term gives $-H(q_B)$ and the remaining terms give
the variational loss \citep{austin2021}. A common decoder that
preserves feasible endpoints maps these paths to $q_B$ and
$P_t(\cdot\mid B)$. Data processing and Pinsker's inequality yield
$e_t^+(B)\le\sqrt{\mathrm{KL}(\mathsf Q_B\|\mathsf R_{\phi,B})/2}$.

\paragraph{Discrete flow matching.}
For the categorical Hamming sampler, let $\nu_i$ be the state law
when \cref{eq:dfmstep} uses the exact bridge posteriors, extended
arbitrarily at states of zero bridge probability. Write
$e_{\mathrm{grid}}(B)$ for its decoded TV error to $q_B$ and let
$q^*_{i,j}$ and $q_{\phi,i,j}$ be the exact and learned coordinate
posteriors at $X\sim\nu_i$. With
$s_i=i/L_{\mathrm{FM}}$ and $h=1/L_{\mathrm{FM}}$, we have
\begin{equation}
 e_t^+(B)\le e_{\mathrm{grid}}(B)+
 \left[\frac12\sum_{i=0}^{L_{\mathrm{FM}}-1}\frac{h}{1-s_i}
      \E_{X\sim\nu_i}\sum_{j=1}^d
       \mathrm{KL}(q^*_{i,j}\|q_{\phi,i,j})\right]^{1/2}.
 \label{eq:proposal_dfm_grid_kl}
\end{equation}
By convexity, each coordinate kernel's KL is at most $h/(1-s_i)$
times the posterior KL \citep{gat2024}. Sum over coordinates and steps
by the KL chain rule, apply the common decoder, and use Pinsker and the
triangle inequality. Transferring a continuous-time training bound
requires control of the error at these grid times and under $\nu_i$.

\paragraph{Implications for a learning curve.}
If the relevant KL term has an upper bound of the form
$D_\infty+c(1+n/\tau_\rho)^{-r}$, the square root gives a constant
term plus a decay proportional to $(1+n/\tau_\rho)^{-r/2}$. The
target bias and any grid error can contribute to the floor.
A rate for ordinary ARC-GO histories would require control of
regional coverage, importance weights, and model fitting error
\citep{bibaut2021adaptive}. To see why coverage matters, suppose
$u\ge 1$ actions in $B$ remain unseen and every observed reward in
$B$ is at most $v<1$. Some unseen action has proposal probability
at most $1/u$. A reward table consistent with the history can give
it reward one and all other actions in $B$ rewards at most $v$.
The mean gap is then at least $(1-v)(1-1/u)$. Thus a large positive
count can coexist with a large gap if good unseen actions remain.

\subsection{When Proposal Quality Implies Unseen-Action Improvement}
\label{app:unseen_improvement}

The mean proposal-quality assumption can express improvement beyond replay
when its envelope is small enough relative to the reward opportunities
remaining in a region.
\begin{proposition}[Improvement beyond observed actions]
\label[proposition]{prop:novel}
Under \cref{ass:cert}, fix a pre-round history and a candidate $B$ with
radius label $\rho$. Let $d_t(B)=\mu_B^\star-V_t(B)$ and
$A\sim P_t(\cdot\mid B)$. Then
\begin{align}
 \E[\mu(A)\mid\Hist_t]-V_t(B)
 &\ge d_t(B)-g_\rho(N_t^+(B)),\label{eq:recordmean}\\
 \E[\pos{\mu(A)-V_t(B)}\mid\Hist_t]
 &\ge\pos{d_t(B)-g_\rho(N_t^+(B))},\\
 \Prob(\mu(A)>V_t(B)\mid\Hist_t)
 &\ge\pos{1-g_\rho(N_t^+(B))/d_t(B)},\qquad d_t(B)>0.
 \label{eq:recordprob}
\end{align}
Every action in the event on the last line is unobserved. In particular,
a sampler supported on $\Oset_t\cap B$ cannot satisfy
$g_\rho(N_t^+(B))<d_t(B)$.
\end{proposition}
\begin{proof}
The first inequality follows by rearranging the mean proposal-quality bound.
Convexity of the positive-part function gives the second inequality.
On the event $\mu(A)\le V_t(B)$, the proposal gap
$\mu_B^\star-\mu(A)$ is at least $d_t(B)$, so the mean bound implies that
this event has probability at most $g_\rho(N_t^+(B))/d_t(B)$.
Taking its complement and using nonnegativity gives the third inequality.
No observed action in $B$ exceeds $V_t(B)$, and a sampler restricted to these actions
has expected reward at most $V_t(B)$.
\end{proof}

Thus $g_\rho(N_t^+(B))<d_t(B)$ is a sufficient condition for expected
improvement over the best observed reward and a positive probability of
a better unseen action. The condition can fail even when proposal quality
is useful. The unknown regional maximum, and hence $d_t(B)$, is used for
interpretation and evaluation, rather than by the selector.

\subsection{Tail Condition for Grid Certification}
\label{app:quality_tails}

The mean envelope in \cref{eq:cert} implies, by Markov's inequality,
\[
 \Prob(Z_t(B)>z\mid\Hist_t)\le
 \min\{1,g_\rho(N_t^+(B))/z\},\qquad 0<z\le1.
\]
The grid-based policy in Section~\ref{sec:seed} uses the stronger,
direct tail envelope
\begin{align}
 \Prob(Z_t(B)>z\mid\Hist_t)
 &\le\min\{1,[s_\rho(N_t^+(B))/z]^2\},\label{eq:tail}\\
 s_\rho(n^+)&=1-\sqrt{1-g_\rho(n^+)}.
\end{align}
It implies the mean bound because, for $s\in[0,1]$,
\begin{equation}
 \int_0^1\min\{1,(s/z)^2\}\,dz=2s-s^2=g,
 \qquad s=1-\sqrt{1-g}.
 \label{eq:tailmean}
\end{equation}
The grid analysis requires the inverse-square tail as a separate
assumption. The mean bound alone supplies the earlier Markov bound.

\clearpage
\section{Regional Readiness and Finite-Horizon Regret Bounds}
\label{app:theory}

Appendix~\ref{app:main_regret_summary} gives the direct regret bound used
in Section~\ref{sec:theory} and the exact-sampler calculation.
Appendix~\ref{app:grid_regret_statements} states the grid-based results
for ARC-GO with every observed positive action admitted as a center.
The supporting arguments establish certificate validity, information
acquisition, local readiness, and the baseline comparisons.

We use deterministic rewards, a fixed initial dataset shared with the
baselines, and $T\le N_0$. All $m_0$ initial actions have positive rewards
under Section~\ref{sec:setup}, so the initial positive-action count is
$m_{+,0}=m_0$.

\subsection{Formal Statements for Grid-Refined ARC-GO}
\label{app:grid_regret_statements}

We analyze Algorithm~\ref{alg:controlled_sampling_detailed} with the grid-refined
certificate, deterministic rewards, a fixed initial dataset, all observed
positive actions admitted as centers, and $T\le N_0$. The analysis
connects the time needed to learn and certify a competitive region to
its contribution over the remaining budget. Guarantees are conditional
on the declared proposal-quality assumptions; proofs are in
Appendix~\ref{app:theory}.

\subsubsection{Regional Readiness Guarantee}

Readiness requires controlling the incumbent gap, the region's reward
shortfall, and its generation error. Let $M_0$ be the initial best reward
and $\B_{\mathrm{seed}}$ a fixed family of radius-$\rho$ balls,
$\rho\in\mathcal R$, centered on positive initial actions and including
a ball centered on the initial incumbent. For $d_0\ge0$, assume
\begin{equation}
 \{a:\mu(a)>M_0+d_0\}
 \subseteq\bigcup_{B\in\B_{\mathrm{seed}}}B.
 \label{eq:seed_region_cover}
\end{equation}
This covers every action more than $d_0$ better than the initial
incumbent, ensuring that some seed region has $D_t(B)\le d_0$ even as
$M_t$ changes. Larger $d_0$ weakens coverage but increases the score bound.

Choose a grid tolerance $z=z_k$ and a target count
$1\le n_0^+\le K_*$. Here $K_*$ is the smallest total number of
positive-reward actions in any seed region, including unobserved
actions. The acquisition condition in Appendix~\ref{sec:theory_readiness}
starts from the smallest count already observed in those regions at
initialization. Let $n$ be the round by which global observations
reach the certification threshold, and $t_0>n$ the round by which
regional learning and certification are ready. Let $\delta_A\in[0,1)$
bound readiness failure and $\delta_C\in(0,1)$ bound certificate
invalidity anywhere in the horizon.
Write $U_t^\star=\min_{B\in\B_t}U_t(B)$.

\begin{proposition}[Finite-time regional readiness]
\label[proposition]{prop:regional_readiness}
For Algorithm~\ref{alg:controlled_sampling_detailed} with the grid certificate and
additional tail condition \cref{eq:seed_failure_factor}, suppose the
coverage condition \cref{eq:seed_region_cover} and the support conditions
in Appendix~\ref{sec:theory_readiness} hold. Choose
$1\le n<t_0\le T$ satisfying \cref{eq:explicit_readiness_conditions},
and define $\delta_A$ by \cref{eq:explicit_readiness_failures}.
With probability at least $1-\delta_A$, simultaneously for every
$t_0\le t\le T$, we have $C_t\le z$ and some
$B\in\B_{\mathrm{seed}}\subseteq\B_t$ satisfies
$D_t(B)\le d_0$ and $N_t^+(B)\ge n_0^+$.
Consequently, setting $u:=\min\{1,z+d_0+g_\rho(n_0^+)\}$, on the same event,
\begin{equation}
 U_t^\star\le u,\qquad t_0\le t\le T.
 \label{eq:regional_readiness_score}
\end{equation}
\end{proposition}

\begin{proof}
See Appendix~\ref{app:regional_readiness_proof}.
\end{proof}

The score level $u$ combines the certificate tolerance $z$, coverage
margin $d_0$, and regional proposal error $g_\rho(n_0^+)$. From $t_0$
onward the proposition supplies a local candidate with score at most
$u$ on the readiness event. Regional credit requires the score
comparison below.

\subsubsection{Regret with Explicit Regional Improvement}

Set $m_{+,0}=m_0$ and let $P_0=|\{a\in\A_0:\mu(a)>0\}|$ count
initially unobserved positive actions. Define an analytical reference
count, starting at zero, whose probability of increasing from $j$ to
$j+1$ on round $s$ is $\epsilon_s\gamma(P_0-j)/N_0$. Let $w_{s,j}$
be its distribution after $s$ rounds. This conservative process uses
only guaranteed global exploration; local exploration and generation
can provide additional observations. Define
\begin{equation}
 \begin{aligned}
 \bar G_t&=\sum_{j=0}^{\min\{t-1,P_0\}}
 w_{t-1,j}g_d(m_{+,0}+j),\\
 \overline R_T^{\mathrm{ref}}&=\sum_{t=1}^T
 [\epsilon_t+(1-\epsilon_t)\bar G_t].
 \end{aligned}
 \label{eq:explicit_global_reference}
\end{equation}
The count comparison in Appendix~\ref{app:global_count} shows that
$\bar G_t$ bounds the expected global score. Conversely, at most one
new action is observed per round, giving the count ceiling
$\bar n_t^+=m_{+,0}+\min\{t-1,P_0\}$. Since $g_d$ decreases with the
count, $g_d(\bar n_t^+)$ is a lower bound on the actual global score.
With $[x]_+=\max\{x,0\}$, define the regional credit
\begin{equation}
 \underline G_T^{\mathrm{reg}}=
 \sum_{t=t_0}^T(1-\epsilon_t)(1-\xi_t)
 \pos{g_d(\bar n_t^+)-u}.
 \label{eq:deterministic_regional_credit}
\end{equation}
The reference and credit depend on fixed schedules and landscape counts
used for analysis, rather than expectations over adaptive histories.

\begin{theorem}[Finite-budget regret with explicit regional improvement]
\label{thm:explicit_regret}
Assume \cref{ass:cert} and the hypotheses of
\cref{prop:regional_readiness}. With $u,t_0,\delta_A$ supplied by that
proposition and grid confidence allowance $\delta_C$,
\begin{equation}
 \begin{aligned}
 R_T&\le\overline R_T^{\mathrm{ref}}
       -(1-\delta_A)\underline G_T^{\mathrm{reg}}+T\delta_C.
 \end{aligned}
 \label{eq:explicit_regret_credit}
\end{equation}
\end{theorem}

\begin{proof}
See Appendix~\ref{app:regret_proof}.
\end{proof}

A term in \cref{eq:deterministic_regional_credit} is positive when
$u<g_d(\bar n_t^+)$ and greedy generation has positive probability.
The factor $1-\delta_A$ lower bounds the probability of readiness, and
$T\delta_C$ charges for certificate failures. The upper bound in
\cref{eq:explicit_regret_credit} is strictly below the analytical
reference $\overline R_T^{\mathrm{ref}}$ exactly when
$(1-\delta_A)\underline G_T^{\mathrm{reg}}>T\delta_C$.
Earlier readiness leaves more rounds to earn credit. A smaller
regional proposal error increases the margin.

\subsubsection{Advantage over the Specified Baselines}

A complementary bound exposes the acquisition cost directly: each round
before $t_0$ costs at most one; afterwards,
$b_t=\epsilon_t+(1-\epsilon_t)[(1-\xi_t)u+\xi_t]$ charges for
exploration, greedy generation, and forced global generation. Including
readiness and certificate failures gives
\begin{equation}
 \overline R_T^{\mathrm{loc}}=(t_0-1)+\sum_{t=t_0}^T b_t
 +T(\delta_A+\delta_C).
 \label{eq:main_local_envelope}
\end{equation}
Appendix~\ref{app:main_regret_summary} proves this bound. Let
$\overline R_T$ be the minimum of it, the theorem's bound, and $T$.
Set $\bar\Delta_0=\mu^\star-N_0^{-1}\sum_{a\in\A_0}\mu(a)$ and
$H_t=\sum_{s=1}^t\epsilon_s$, with $H_0=0$. Uniform-order UCB1
initialization has regret $T\bar\Delta_0$.

For $\epsilon$-greedy (EG), use the same initial dataset and exploration
schedule, globally fresh uniform exploration, and otherwise replay its
incumbent. For $m\in[M_0,\mu^\star)$, set $\Delta=\mu^\star-m$ and
$p=|\{a\in\A_0:\mu(a)>m\}|/N_0$. Its regret satisfies
$R_T^{\mathrm{EG}}\ge\underline R_T^{\mathrm{EG}}$, where
\begin{equation}
 \underline R_T^{\mathrm{EG}}=\bar\Delta_0H_T+
 \Delta\sum_{t=1}^T(1-\epsilon_t)\pos{1-pH_{t-1}}.
 \label{eq:explicit_eg_lower}
\end{equation}
The first term charges for uniform exploration. Before round $t$,
discovery of a reward above $m$ has probability at most $pH_{t-1}$;
without it, replay incurs gap at least $\Delta$. Comparing the baseline
bounds with $\overline R_T$ gives the following sufficient condition.

\begin{corollary}[Finite-budget baseline advantage]
\label[corollary]{cor:explicit_advantage}
Under \cref{thm:explicit_regret}, regret is strictly lower than both
specified baselines whenever
\begin{equation}
 \overline R_T<\min\{T\bar\Delta_0,\underline R_T^{\mathrm{EG}}\}.
 \label{eq:main_baseline_advantage}
\end{equation}
\end{corollary}

\begin{proof}
See Appendix~\ref{app:baseline_proofs}.
\end{proof}

The condition requires improved proposals to repay learning, exploration,
and certification costs within $T$. Rare improvements can leave EG
replaying a suboptimal incumbent. Smaller regions may improve generation
but weaken reward coverage or observation supply. The comparison applies
to the specified baselines and assumptions.

\subsection{A Direct Local Bound and Its Interpretation}
\label{app:main_regret_summary}

The following alternative formulation makes the cost of initial learning
explicit. For fixed $t_0,u$, readiness means that
$U_t^\star=\min_{B\in\B_t}U_t(B)\le u$ for every $t_0\le t\le T$.

\begin{theorem}[Regret after regional readiness]
\label{thm:main_finite_budget}
Assume \cref{ass:cert}. Fix $1\le t_0\le T$ and $u\in[0,1]$ such that
readiness holds with probability at least $1-\delta_A$, and suppose
$\mu^\star-M_t\le C_t$ simultaneously over the horizon with probability
at least $1-\delta_C$. Put
$b_t=\epsilon_t+(1-\epsilon_t)[(1-\xi_t)u+\xi_t]$. Then
\begin{equation}
 R_T\le\overline R_T^{\mathrm{loc}}
 :=(t_0-1)+\sum_{t=t_0}^T b_t+T(\delta_A+\delta_C).
 \label{eq:explicit_local_regret}
\end{equation}
\end{theorem}

The first term charges for learning before readiness. Afterwards, $b_t$
combines fresh exploration, generation with score at most $u$, and reserved
global generation; the last term accounts for failures. Earlier readiness
leaves more rounds for useful proposals, while smaller $u$ lowers their
cost. The fallback certificate has $\delta_C=0$; grid refinement and the
explicit readiness construction require the additional tail condition in
Appendix~\ref{app:quality_tails}.

\begin{proof}[Proof of \cref{thm:main_finite_budget}]
For each $t\ge t_0$, let $\mathcal E_t$ be the pre-round event that
$U_t^\star\le u$ and $\mu^\star-M_t\le C_t$. The two simultaneous
hypotheses imply $\Prob(\mathcal E_t^c)\le\delta_A+\delta_C$; no
independence is required. On $\mathcal E_t$, the one-step policy bound in
\cref{eq:one_step_policy_bound} is at most $b_t$, since the selected greedy
score is at most $u$ and the global score is at most one. On its complement,
regret is at most one. Hence expected regret on round $t$ is at most
$b_t+\delta_A+\delta_C$. Charge each round before $t_0$ by one and sum.
The failure contribution is at most
$(T-t_0+1)(\delta_A+\delta_C)\le T(\delta_A+\delta_C)$, proving
\cref{eq:explicit_local_regret}. This argument bounds conditional means using
pre-round events and does not condition proposals on future readiness.
\end{proof}

The readiness construction below supplies the theorem's score hypothesis
under explicit coverage, support, acquisition, and tail conditions.
Lemma~\ref{lem:seed_validity} supplies certificate validity, with
$\delta_C=0$ for the deterministic fallback. The EG lower bound in \cref{eq:explicit_eg_lower} is proved in
Appendix~\ref{app:baseline_proofs}.
Combining the UCB1 identity and EG lower bound with either proved regret
upper bound yields a sufficient baseline-advantage condition. Taking the
minimum of the local bound, the regional-credit bound, and $T$ gives the
$\overline R_T$ used in \cref{cor:explicit_advantage}.

\paragraph{Binary LatentCode with an exact sampler.}
Use the saved binary LatentCode landscape and $64$-action warm archive
(Appendix~\ref{app:setup_q2d15}), center threshold one, and the deterministic
fallback $C_t=1-M_t$. The sampler has access to the full reward table and
draws exactly from $q_{10,B}^+$ in \cref{eq:region_target}. We use the exact
mean proposal gap in each region as its score allowance. Initially, the
best local score is $0.76646$, and the full-space score is $0.35032$.
A radius-two ball around a retained warm center contains the unique
optimal action. The sampler in that ball has mean reward $0.96434$.
Once the optimum is observed, the local score of this ball stays at
$u\approx 0.03566$.

The exact full-space sampler draws the optimum with probability
$p_\star\approx 0.27426$. Use $\epsilon_s=s^{-1/4}$,
$\xi_s=\epsilon_s/2$, and $\gamma=0.1$. Before discovery, the conditional
probability of querying the optimum on round $s$ is at least
$(1-\epsilon_s)\xi_s p_\star+\epsilon_s\gamma/N_0$, where
$N_0=32{,}704$. Multiplying the corresponding miss bounds over the
first $125$ rounds gives a failure probability below $0.02$.
Thus readiness holds by round $126$ with probability at least $0.98$,
leaving $875$ rounds in a $1{,}000$-query budget. Using the exact
allowances in the proof of \cref{thm:main_finite_budget} gives
$R_T\le427.29$ from \cref{eq:explicit_local_regret} with
$\delta_A=0.02$ and $\delta_C=0$.

\begin{samepage}
The comparator generates from the exact
full-space sampler with probability $1-\epsilon_t$ and otherwise queries
uniformly from the unseen actions. Let $g_{\mathrm{full}}$ be its exact
mean generation gap and $S_0=\sum_{a\in\A_0}\mu(a)\approx598.99415$.
Before round $t$, at least $N_0-t+1$ actions remain unseen, with total
reward at most $S_0$. The comparator therefore satisfies
\[
 R_T^{\mathrm{full}}\ge
 \sum_{t=1}^T\left[(1-\epsilon_t)g_{\mathrm{full}}
 +\epsilon_t\left(1-\frac{S_0}{N_0-t+1}\right)\right].
\]
This gives a lower bound of $499.50$ at $T=1{,}000$.
\par
\end{samepage}

\subsection{Detailed Finite-Horizon Development}

We analyze Algorithm~\ref{alg:controlled_sampling} with deterministic
rewards, a fixed initial dataset, and $T\le N_0$. The results characterize
when learning and region control improve reward within the available
budget. The bounds separate information acquisition, certificate precision,
and proposal quality under the declared envelopes.
The supporting lemmas and complete proofs follow below; the regret
decomposition is in Appendix~\ref{app:regret_proof}.

\subsection{Coverage and Acquisition Conditions for Readiness}
\label{sec:theory_readiness}
We connect readiness to reward support, initial dataset coverage, and global
proposal opportunities. Suppose $M_0>0$, and choose a fixed family
$\B_{\mathrm{seed}}$ of $L_*$ radius-$\rho$ balls, $\rho\in\mathcal R$,
centered on positive
actions in the initial dataset, including a ball centered on its incumbent.
For some $d_0\ge0$, assume the coverage condition
\cref{eq:seed_region_cover} in Appendix~\ref{app:grid_regret_statements}.
Here $M_0$ is the best reward in the initial dataset and $d_0$ is a fixed
allowed reward margin. Every action whose true mean exceeds the initial
best by more than $d_0$ must lie in at least one fixed seed ball.
Equivalently, actions outside their union have $\mu(a)\le M_0+d_0$.
This does not require all positive actions to be covered or Hamming reward
smoothness. It is a substantive condition on the landscape and supplied
dataset, not a consequence of merely having positive seeds. Larger $d_0$
weakens coverage but permits a larger deficit; $d_0=0$ requires coverage
of every action better than the initial incumbent. If the superlevel set
is empty, the condition is vacuous.

Its proof role is to keep at least one seed region competitive. If
$M_t\le M_0+d_0$, the initial incumbent's region has observed best
$V_t(B)\ge M_0$, hence $D_t(B)=M_t-V_t(B)\le d_0$. Otherwise,
the current incumbent lies in a seed region, giving $V_t(B)=M_t$ and
$D_t(B)=0$. Thus some candidate always has deficit at most $d_0$.
This alone does not guarantee sufficient information or accurate generation;
those require the additional readiness conditions below.

Let $m_{+,0}$ be the initial positive-action count, $P_0$ the number of
initially unobserved positive actions, and set
$n_{\mathrm{init}}^+=\min_{B\in\B_{\mathrm{seed}}}N_1^+(B)$ and
$K_*=\min_{B\in\B_{\mathrm{seed}}}|\{a\in B:\mu(a)>0\}|$.
Fix a target count $1\le n_0^+\le K_*$, a grid tolerance $z=z_k$, and
$\theta\in(0,1)$. For global certification, set
$v_k=2\sqrt{\theta}\,z_k-\theta z_k^2$ and define
\begin{align}
 n_k^+&=\min\{n^+\in\mathbb Z_{\ge0}:g_d(n^+)\le v_k\},\\
 m_k&=\left\lceil\frac{\log(1/\delta_k)}{\log(1/\theta)}\right\rceil.
 \label{eq:theory_seed_thresholds}
\end{align}
Require $n_k^+$ to be finite and at most $m_{+,0}+P_0$.
The count $n_k^+$ makes each subsequent global failure factor at most
$\theta$; $m_k$ such draws suffice to cross its confidence threshold.
Appendix~\ref{app:readiness} gives the explicit power-law inverse.

Before the respective count thresholds are reached, the global component
of fresh exploration supplies the probability lower bounds
\begin{equation}
 \begin{aligned}
 p_G&=\gamma\min\left\{1,\frac{m_{+,0}+P_0-n_k^++1}{N_0}\right\},\\
 p_L&=\gamma\min\left\{1,\frac{K_*-n_0^++1}{N_0}\right\}.
 \label{eq:theory_exposure_constants}
 \end{aligned}
\end{equation}
These bounds account for depletion of unobserved positive actions. They
need hold only until readiness; already sufficient initial counts require
no additional acquisition.
Write $H_n=\sum_{s=1}^n\epsilon_s$ and
$\Gamma_{n,t}=\sum_{s=n}^{t-1}\xi_s(1-\epsilon_s)$.
Choose $1\le n<t_0\le T$ satisfying
\begin{equation}
 \begin{aligned}
 m_{+,0}+\tfrac12 p_G H_{n-1}&\ge n_k^+,\\
 n_{\mathrm{init}}^++\tfrac12 p_L H_{t_0-1}&\ge n_0^+,\\
 \Gamma_{n,t_0}&\ge2m_k.
 \label{eq:explicit_readiness_conditions}
 \end{aligned}
\end{equation}
Omit either count requirement if its initial count already meets the
threshold. The first and third requirements provide global learning and
certification opportunities; the second provides local information.
Define
\begin{equation}
 \begin{aligned}
 \delta_G&=e^{-p_GH_{n-1}/8},\qquad
 \delta_L=L_*e^{-p_LH_{t_0-1}/8},\\
 \delta_S&=\delta_G+e^{-\Gamma_{n,t_0}/8},\qquad
 \delta_A=\min\{1,\delta_S+\delta_L\},
 \label{eq:explicit_readiness_failures}
 \end{aligned}
\end{equation}
setting $\delta_G$ or $\delta_L$ to zero when the corresponding initial
counts suffice. We use bounds with $\delta_A<1$.
Write $U_t^\star=\min_{B\in\B_t}U_t(B)$ for the smallest candidate score.

Proposition~\ref{prop:regional_readiness} states the
readiness guarantee under these conditions.

\begin{proof}[Proof (outline)]
Stopped acquisition bounds ensure that all fixed seed regions reach the
target positive-action count. Global count readiness and sufficiently
many forced global proposals give $C_{t_0}\le z$. A union bound combines
these events, and monotonicity preserves both conditions thereafter.
Coverage supplies a seed region with deficit at most $d_0$ at each
round; substituting its count and deficit into the score gives
$U_t^\star\le u$. The full proof is in
Appendix~\ref{app:regional_readiness_proof}.
\end{proof}

\noindent\textbf{Note (Interpretation of the readiness result).}
The purpose of this result is to identify a finite time after which a
local region with a controlled score is available with high probability.
For a local region, the score in \cref{eq:region_score} has three
components, capped at one.
They correspond to uncertainty about the current incumbent, the shortfall
of the region's observed best relative to that incumbent, and the
proposal-error envelope of the learned generator inside the region.
The readiness conditions control all three simultaneously after $t_0$:
global certification gives $C_t\le z$, seed-region coverage supplies
some candidate with $D_t(B)\le d_0$, and sufficient local observations
give $N_t^+(B)\ge n_0^+$. Consequently, with probability at least
$1-\delta_A$, $U_t^\star\le u$ for every $t_0\le t\le T$.

This is a finite-budget readiness guarantee under sufficient coverage from the initial dataset,
exploration, and the declared learning envelopes. Under the
mean proposal-quality assumption and on histories with a valid incumbent
certificate, the available region's score also bounds its one-step
expected generation regret by $u$. Combining readiness with anytime
certificate validity gives failure allowance at most $\delta_A+\delta_C$
for that interpretation. The subsequent regret theorem uses this
uniform score control to quantify the benefit of adaptive regional
generation; strict improvement requires a favorable comparison with
the global score. The proposition asserts neither asymptotic optimality
nor strict advantage on its own.

Shared, region-focused exploration
can supply much stronger exposure than this conservative global component;
Appendix~\ref{app:local_exposure} gives the corresponding general bound.

\subsection{An Explicit Regret Bound Retaining Region Control}
\label{sec:explicit_regret}

First define a deterministic global reference. Let $w_{n,j}$ be the
probability table of a finite counting process that starts at zero and,
at round $s$, increases from $j$ to $j+1$ with probability
$a_{s,j}=\epsilon_s\gamma(P_0-j)/N_0$ for $0\le j\le P_0$.
Its explicit recursion is in Appendix~\ref{app:global_count}. This process
uses only global fresh exploration; all other positive discoveries can
only increase the policy's information count relative to this reference.
Set
\begin{equation}
 \bar G_t=\sum_{j=0}^{\min\{t-1,P_0\}}
 w_{t-1,j}g_d(m_{+,0}+j).
 \label{eq:reference_mean_envelope}
\end{equation}
The reference total is defined in \cref{eq:explicit_global_reference}.
This finite sum is computable from fixed parameters and reward-support
counts, without averaging over the adaptive policy's evolution.

Theorem~\ref{thm:explicit_regret} gives the
regional-credit bound in \cref{eq:explicit_regret_credit}, with
$\bar n_t^+=m_{+,0}+\min\{t-1,P_0\}$ and the credit defined in
\cref{eq:deterministic_regional_credit}. The local bound in
\cref{eq:explicit_local_regret} also applies under these hypotheses.
Let $\overline R_T$ be the minimum of both upper bounds and $T$.
Without the local coverage/readiness conditions, the global bound
$R_T\le\overline R_T^{\mathrm{ref}}+T\delta_C$ still holds.

\begin{proof}[Proof (outline)]
Couple the global positive-action count to the finite reference process
to bound the global generation contribution by $\overline R_T^{\mathrm{ref}}$.
The anytime certificate controls validity, while
\cref{prop:regional_readiness} supplies a local score at most $u$
on readiness. The bound $N_t^+(B^{\all})\le\bar n_t^+$ converts
the adaptive score improvement into the deterministic credit
$\underline G_T^{\mathrm{reg}}$. Weight this credit by the readiness probability and charge
invalid certificates by $T\delta_C$. Alternatively, sum the one-step
local bound after $t_0$, charging the initial period and failure events,
to obtain the second bound. The full proof is in
Appendix~\ref{app:regret_proof}, using the supporting results in
Appendices~\ref{app:seed_validity}--\ref{app:local_exposure}.
\end{proof}

The first bound retains a quantified contribution of region selection:
the selected score improves the global score whenever
$z+d_0+g_\rho(n_0^+)<g_d(\bar n_t^+)$, with the cap at one understood.
The deterministic upper count $\bar n_t^+$ makes this a conservative
comparison. The resulting credit enters the net improvement condition
following \cref{thm:explicit_regret}. The second bound directly
charges for the initial period and subsequent
local proposal quality, exploration, and forced global generation.
Neither right-hand side contains an unevaluated expectation over histories.

\subsection{Positive Advantage and Its Interpretation}
\label{sec:theory_advantage}

Let $\bar\Delta_0=\mu^\star-N_0^{-1}\sum_{a\in\A_0}\mu(a)$.
For UCB1, which initializes unseen actions in a uniform random order,
$R_T^{\mathrm{UCB1}}=T\bar\Delta_0$ throughout $T\le N_0$.
For EG, use the same initial dataset and $\epsilon_t$ schedule, globally fresh
uniform exploration, and otherwise replay its own incumbent. Fix
$m\in[M_0,\mu^\star)$ and define $\Delta=\mu^\star-m$ and
$p=|\{a\in\A_0:\mu(a)>m\}|/N_0$.
These are landscape quantities for analysis, rather than policy inputs.
Its regret is bounded below by
\cref{eq:explicit_eg_lower}.
The exact finite-budget EG expression is in Appendix~\ref{app:baseline_proofs}.

The quantitative advantages underlying
\cref{cor:explicit_advantage} are
\begin{align}
 R_T^{\mathrm{UCB1}}-R_T&\ge T\bar\Delta_0-\overline R_T,\\
 R_T^{\mathrm{EG}}-R_T&\ge\underline R_T^{\mathrm{EG}}-\overline R_T.
 \label{eq:explicit_baseline_advantages}
\end{align}
Both advantages are strictly positive under
\cref{eq:main_baseline_advantage}.

\begin{proof}[Proof (outline)]
Uniform initialization gives UCB1 its exact regret $T\bar\Delta_0$.
For EG, a union bound limits the probability of discovering a reward
above $m$ before round $t$ to $pH_{t-1}$; until that discovery, replay
incurs gap at least $\Delta$. Adding its exploration cost yields
$\underline R_T^{\mathrm{EG}}$. Subtract the algorithm's upper bound
$\overline R_T$ from these baseline guarantees; positivity follows when
both resulting margins are positive. The full derivation and proof are
in Appendix~\ref{app:baseline_proofs}.
\end{proof}

The condition compares earned reward quality with all acquisition and
certification costs. A convenient sufficient UCB1 condition follows from
\cref{eq:explicit_local_regret}. Put $b=b_{t_0}$ and
$\delta_*=\delta_C+\delta_A$. Since the schedules decrease,
\begin{equation}
 \bar\Delta_0>b+\delta_*,\qquad
 T>\frac{(t_0-1)(1-b)}{\bar\Delta_0-b-\delta_*}
 \label{eq:positive_ucb_condition}
\end{equation}
suffices within $T\le N_0$. Generated rewards need only improve enough
on the average initialization reward to repay the initial cost.
For EG, if $pH_{T-1}\le\chi<1$, a sufficient condition is
\begin{equation}
 \frac{\overline R_T}{T}<
 \bar\Delta_0\frac{H_T}{T}
 +\Delta(1-\chi)\left(1-\frac{H_T}{T}\right).
 \label{eq:positive_eg_condition}
\end{equation}
Rare improvements leave replay with a persistent gap; the generative
policy gains an advantage when learned proposals and region control
overcome that gap within the budget.

\paragraph{How learnable structure affects the guaranteed advantage.}
At a fixed count, a smaller $\tau_\rho$, larger $\alpha$, or smaller
$f_\rho$ lowers $g_\rho(n_0^+)$ and hence $u$. These are ways compatible
reward structure can manifest in the calibrated envelope. If the score
cap is inactive, reducing $g_\rho(n_0^+)$ by $\eta$ lowers the local upper
bound by
\begin{equation}
 \eta\sum_{t=t_0}^T(1-\epsilon_t)(1-\xi_t),
 \label{eq:advantage_sensitivity}
\end{equation}
holding the other quantities fixed, and increases its certified baseline
advantage by the same amount. Richer positive support and a more informative
dataset reduce the acquisition needed for the count thresholds; faster
global learning reduces $n_k^+$ and can bring certification forward.
For fixed $u$ and failure bounds, earlier readiness replaces more initial
unit-cost rounds by $b_t\le1$.
When $\beta>0$, smaller regions reduce the volume-dependent learning scale,
but may weaken positive support or reward coverage. The bound exposes this
tradeoff rather than declaring smaller regions universally better.
Cross-setup comparisons must also account for changes in baseline reward
averages and improvement rarity: a setup may help uniform exploration as
well as the generator.

\subsection{Anytime Validity of the Incumbent Certificate}
\label{app:seed_validity}

\begin{lemma}[Anytime incumbent certificate]
\label[lemma]{lem:seed_validity}
Under the conditional tail bound in \cref{eq:seed_tail_requirement}, the
grid construction satisfies
\[
 \Prob\bigl(\mu^\star-M_t\le C_t\text{ for every }t\le T+1\bigr)
 \ge1-\delta_C.
\]
Without the grid, $C_t=1-M_t$ is deterministically valid and
$\delta_C=0$.
\end{lemma}
\begin{proof}
Fix a grid index $k$. At each counted global-generator draw, multiply an
auxiliary process by
$\ind\{\mu^\star-\mu(A_s)>z_k\}/F_s(B^{\all},z_k)$.
Start it at one and leave it unchanged on other rounds. With positive
denominators, its conditional expected multiplier is at most one because
the denominator is the saved pre-draw conditional failure bound. The
region and branch coins are revealed before the proposal; taking their
conditional expectation preserves the supermartingale property.

If $\mu^\star-M_t>z_k$, all counted proposals before $t$ have failed that
tolerance, so the process equals $1/Q_t(k)$. Crossing
$Q_t(k)\le\delta_k$ while this incumbent gap remains larger than $z_k$
therefore forces the process to reach at least $1/\delta_k$. The maximal
inequality for a nonnegative supermartingale bounds this event by
$\delta_k$. If a saved failure bound is zero, the corresponding failure
event has probability zero; handle that case separately rather than divide
by zero. Union over the finite grid and use
$\sum_k\delta_k\le\delta_C$. Finally combine each available tolerance
with the deterministic reward-range bound $\mu^\star-M_t\le1-M_t$.
\end{proof}

This proof concerns factors fixed before the actual draws. A retrospective
product evaluated with a later model has no such conditional validity.
It uses a standard time-uniform supermartingale argument
\citep{howard2020timeuniform}, rather than independence of generated rewards.

\paragraph{Why the additional tail condition matters.}
With only the mean envelope, Markov's inequality gives
$F_s^{\mathrm M}(B,z)=\min\{1,g_\rho(N_s^+(B))/z\}$.
Since the global count increases, any $z<g_d(N_t^+(B^{\all}))$ has all its
past Markov factors equal to one and cannot be certified at $t$.
Consequently $\widehat z_t\ge g_d(N_t^+(B^{\all}))$.
If refinement reduces the fallback $1-M_t$, the refined $C_t$ is still
at least the global score. Every local score is then at least that score,
before and after refinement, so global tie-breaking gives the same greedy
choice. The inverse-square tail can certify tolerances below the global
mean envelope. It is an additional distributional premise, not a conclusion
of mean calibration.

\subsection{A Global Count Comparison That Accounts for Depletion}
\label{app:global_count}

Let $X_t=N_t^+(B^{\all})-m_{+,0}$ be the number of distinct positive actions
discovered online before round $t$. At a history with $X_t=j$, precisely
$P_0-j$ initially unseen positive actions remain unobserved. The globally
uniform component of exploration therefore gives
\begin{equation}
 \Prob(X_{t+1}=X_t+1\mid\Hist_t)
 \ge\epsilon_t\gamma\frac{P_0-X_t}{|\mathcal F_t|}
 \ge\epsilon_t\gamma\frac{P_0-X_t}{N_0}.
 \label{eq:global_count_drift}
\end{equation}
Additional positive discoveries through local exploration or generation
are included in $X_t$ and need not be assumed independent.

Define a reference process $Z_0=0$ with transition
$Z_s=Z_{s-1}+\operatorname{Bernoulli}(a_{s,Z_{s-1}})$, using independent
uniform random variables to realize the state-dependent transitions.
Its distribution is fixed by these transitions. Its probability table is
given by $w_{0,0}=1$ and
\begin{equation}
 w_{s,j}=(1-a_{s,j})w_{s-1,j}
             +a_{s,j-1}w_{s-1,j-1},
 \label{eq:depletion_count_recursion}
\end{equation}
with out-of-range terms zero and $a_{s,P_0}=0$.

\begin{lemma}[Global information domination]
\label[lemma]{lem:global_count}
There is a coupling under which $X_t\ge Z_{t-1}$ for every $t$.
Consequently,
\begin{equation}
 \E g_d(N_t^+(B^{\all}))
 \le\sum_{j=0}^{\min\{t-1,P_0\}}w_{t-1,j}g_d(m_{+,0}+j).
 \label{eq:global_count_quality}
\end{equation}
\end{lemma}
\begin{proof}
Both counts increase by at most one per round. When they are equal, the
conditional probability that the actual count increases is at least the
reference transition probability by \cref{eq:global_count_drift}. Couple
the increment indicators so that a reference increment also increments the
actual count. When the actual count is strictly larger, even an increment
of the reference alone cannot reverse their order. Induction gives the
pathwise domination; the stated expectation inequality follows because
$g_d$ is nonincreasing. The coupling preserves the specified reference
transition law at each step.
\end{proof}

This comparison requires no positive-probability lower bound after the
positive support has been exhausted. Its input $P_0$ describes the fixed
landscape for analysis and is not an input to the policy. The reference
uses only the guaranteed global fraction $\gamma$; problem-specific lower
bounds on positive acquisition can yield a tighter global comparison.

\subsection{Explicit Global Certification Time}
\label{app:readiness}

We first record a stopped acquisition argument. Suppose a distinct-positive
count starts at $n_{\mathrm{start}}^+$ and, whenever it is below a target
$q>n_{\mathrm{start}}^+$, has conditional probability at least
$\epsilon_s p$ of increasing on round $s$. Couple it until readiness to a
count with independent Bernoulli increments of means $\epsilon_s p$,
stopped at $q$. If it has not reached $q$ before round $n$, the independent
sum must be below $q-n_{\mathrm{start}}^+$. Hence
\begin{equation}
 n_{\mathrm{start}}^++pH_{n-1}/2\ge q
 \quad\Longrightarrow\quad
 \Prob(N_n^+<q)\le e^{-pH_{n-1}/8}.
 \label{eq:stopped_acquisition}
\end{equation}
When the initial count already suffices, the failure probability is zero.
Only pre-threshold conditional probabilities are used. The exponential
bound is the Bernoulli lower-tail Chernoff inequality applied to the
comparison sum, not to the adaptive observations as if they were independent.

For an active global power-law curve with $f_d<v_k$, inversion gives
\begin{equation}
 n_k^+=\left\lceil\tau_d
 \left[\left(\frac{1-f_d}{v_k-f_d}\right)^{1/\alpha}-1\right]_+
 \right\rceil.
 \label{eq:explicit_seed_count_inverse}
\end{equation}
When no finite count attains the threshold, this route is unavailable.
Before $N_s^+(B^{\all})$ reaches $n_k^+$, the positive count remaining is
at least $m_{+,0}+P_0-n_k^++1$. Thus its conditional probability of
increasing is at least $\epsilon_s p_G$, with $p_G$ as in
\cref{eq:theory_exposure_constants}. Apply \cref{eq:stopped_acquisition}
to obtain $\Prob(N_n^+(B^{\all})<n_k^+)\le\delta_G$.

\begin{lemma}[Readiness and global proposal opportunities]
\label[lemma]{lem:explicit_seed_time}
Under the first and third requirements of
\cref{eq:explicit_readiness_conditions} and the additional tail condition,
\begin{equation}
 \Prob(C_{t_0}>z_k)\le
 \delta_G+e^{-\Gamma_{n,t_0}/8}=\delta_S.
 \label{eq:explicit_seed_time}
\end{equation}
\end{lemma}
\begin{proof}
On global count readiness at $n$, monotonicity gives
$g_d(N_s^+(B^{\all}))\le v_k$ for $s\ge n$. The definition of $v_k$
then gives $s_d(N_s^+(B^{\all}))\le\sqrt\theta\,z_k$, so every subsequent
qualifying failure factor is at most $\theta$.
The forced-global-generator indicators $L_s(1-E_s)$ are independent
Bernoulli variables, with expected sum $\Gamma_{n,t_0}$.
Except with probability $e^{-\Gamma_{n,t_0}/8}$, at least
$\Gamma_{n,t_0}/2\ge m_k$ occur before $t_0$. These are a subset of
all qualifying draws. Earlier factors are at most one, so
$Q_{t_0}(k)\le\theta^{m_k}\le\delta_k$ and $C_{t_0}\le z_k$.
Union the count-readiness and proposal-opportunity failures. No independence
between these two events is required.
\end{proof}

This probability bounds whether the computable certificate reaches the
tolerance. Combining it with the anytime validity in
\cref{lem:seed_validity} gives the incumbent-quality guarantee
\begin{equation}
 \Prob(\mu^\star-M_{t_0}\le z_k)\ge1-\delta_C-\delta_S.
 \label{eq:global_incumbent_quality}
\end{equation}
Since $M_t$ is nondecreasing, this gap guarantee persists for all
$t\ge t_0$ on the same event. Thus sufficiently informative global
generation supports both a high-reward incumbent and the certificate
used to assess local regions; it does not require every proposal to
improve the incumbent.

\subsection{Local Readiness from Dataset Coverage and Shared Exposure}
\label{app:local_exposure}

\begin{lemma}[A fixed cover based on the initial dataset supplies competitive local candidates]
\label[lemma]{lem:archive_cover}
Under \cref{eq:seed_region_cover} (all actions more than $d_0$ above the
initial incumbent lie in the fixed seed-ball union), at every round some
$B\in\B_{\mathrm{seed}}$ has $D_t(B)\le d_0$.
Under the second requirement of \cref{eq:explicit_readiness_conditions},
with probability at least $1-\delta_L$, all these fixed seed regions
have $N_t^+(B)\ge n_0^+$ simultaneously for every $t\ge t_0$.
\end{lemma}
\begin{proof}
If $M_t\le M_0+d_0$, the region centered at the initial incumbent has
$V_t(B)\ge M_0$, giving $D_t(B)\le d_0$. Otherwise the current incumbent
lies in a seed region by the cover condition. Its reward is observed there,
so that region has $V_t(B)=M_t$ and $D_t(B)=0$.

For a fixed seed region not yet at the target count, the number of its
unobserved positive actions is at least $K_*-n_0^++1$. Global fresh
exploration has probability at least $\epsilon_s p_L$ of acquiring one.
Apply \cref{eq:stopped_acquisition}, starting from at least
$n_{\mathrm{init}}^+$, then union over the $L_*$ fixed regions.
Once their count thresholds hold, they persist because the shared dataset
only grows. If all initial counts already suffice, the failure is zero.
\end{proof}

\subsubsection{Proof of finite-time regional readiness}
\label{app:regional_readiness_proof}

\begin{proof}[Proof of \cref{prop:regional_readiness}]
By \cref{lem:explicit_seed_time}, $C_{t_0}\le z$ except on an event of
probability at most $\delta_S$. The certificate is nonincreasing:
$M_t$ only increases, and each grid product only decreases, so both
$1-M_t$ and $\widehat z_t$ are nonincreasing. Thus $C_t\le z$ persists
for $t_0\le t\le T$ on the success event.

By \cref{lem:archive_cover}, except on an event of probability at most
$\delta_L$, all seed regions have $N_t^+(B)\ge n_0^+$ simultaneously for
$t_0\le t\le T$. Coverage also ensures that at every round some seed
region has $D_t(B)\le d_0$. Every seed center is a positive action in
the initial dataset and remains observed, hence
$\B_{\mathrm{seed}}\subseteq\B_t$ throughout the full-center policy.
Exhausting a ball's fresh actions changes the exploration law, not its
membership in the candidate family.

The union bound gives the simultaneous event probability at least
$1-\min\{1,\delta_S+\delta_L\}=1-\delta_A$, without requiring
independence. For the competitive seed region at each round, monotonicity
of $g_\rho$ gives
\[
 U_t^\star\le U_t(B)
 \le\min\{1,z+d_0+g_\rho(n_0^+)\}=u.
\]
This proves the score guarantee on the same event.
\end{proof}

The cover condition is a sufficient structural description, not a
consequence of Hamming proximity. It is plausible when the dataset
represents the locations of rewarding clusters, but must be assessed on
the landscape being studied. Requiring every seed region to reach $n_0^+$
is conservative; it ensures a competitive one is ready regardless of
which covered location produces the incumbent.

\paragraph{A more general bound using actual overlapping exploration.}
For a fixed family $\mathfrak B$ of $K_{\mathfrak B}$ center--radius
conditions, including possible future candidates, define
\begin{align}
 p_s(B)&=\epsilon_s\sum_{a\in B:\mu(a)>0}h_s(a),\\
 \Lambda_t(B)&=\sum_{s<t}p_s(B).
 \label{eq:general_shared_exposure}
\end{align}
These probabilities are predictable after the region coin and before
the exploration coin. For any $\delta_N\in(0,1)$, simultaneously over
this family and all times, with probability at least $1-\delta_N$,
\begin{equation}
 N_t^+(B)\ge N_1^+(B)+
 \pos{(1-e^{-1})\Lambda_t(B)-\log(K_{\mathfrak B}/\delta_N)}.
 \label{eq:general_shared_count}
\end{equation}
To prove this, put
$X_s(B)=\ind\{E_s=1,A_s\in B,\mu(A_s)>0\}$.
Conditional on the selected region,
$\E[e^{-X_s(B)}]=1-(1-e^{-1})p_s(B)$.
Thus $\exp\{(1-e^{-1})\Lambda_t(B)-\sum_{s<t}X_s(B)\}$ is a
nonnegative supermartingale: at each step its expected multiplier is at
most $e^x(1-x)\le1$ with $x=(1-e^{-1})p_s(B)$.
The intervening region coin does not change its current value. Apply the
maximal inequality and union over the fixed family. All counted exploration
actions are distinct and positive, giving the bound on the observed-action count.

For the fixed seed family, a deterministic exposure lower bound
$\underline\Lambda_B$ at $t_0$ supplies readiness whenever
\begin{equation}
 N_1^+(B)+(1-e^{-1})\underline\Lambda_B
       -\log(L_*/\delta_N)\ge n_0^+
 \label{eq:exposure_readiness_alternative}
\end{equation}
for every region needed by the cover. If these exposure lower bounds hold
jointly with probability $1-\delta_{\mathrm{exp}}$, replace the
global-component local failure allowance by
$\delta_L\le\delta_{\mathrm{exp}}+\delta_N$.
This route includes positive observations acquired through selected regions
that overlap $B$, even when $B$ itself is never selected. An arbitrary
adaptive exposure path is not a deterministic input to the final theorem:
a justified lower bound must be supplied to use this alternative.

\subsection{Regret Decomposition and Proof of the Main Bound}
\label{app:regret_proof}

Let $U_t^\star=\min_{B\in\B_t}U_t(B)$ and write
\begin{equation}
 G_T^{\mathrm{adapt}}=
 \sum_{t=1}^T(1-\epsilon_t)(1-\xi_t)
             [g_d(N_t^+(B^{\all}))-U_t^\star]\ge0.
 \label{eq:appendix_adaptive_credit}
\end{equation}
Nonnegativity follows because the global condition is always a candidate.
On a history where $\mu^\star-M_t\le C_t$, a local generator has mean
regret at most its score, since
\begin{align}
 \mu^\star-\E[\mu(A_t^G(B))\mid\Hist_t]
 &\le\mu^\star-\mu_B^\star+G_t(B)\\
 &\le C_t+M_t-V_t(B)+G_t(B).
\end{align}
Cap this at one. The global generator's mean regret is at most
$g_d(N_t^+(B^{\all}))$, and exploration regret is at most one.
Averaging the independent branch coins at this history, then charging at
most one for histories with an invalid certificate, gives
\begin{align}
 R_T
 &\le\sum_{t=1}^T\left[\epsilon_t+
 (1-\epsilon_t)\E g_d(N_t^+(B^{\all}))\right]
 -\E G_T^{\mathrm{adapt}}+T\delta_C\\
 &\le\overline R_T^{\mathrm{ref}}-\E G_T^{\mathrm{adapt}}+T\delta_C,
 \label{eq:appendix_master_bound}
\end{align}
using \cref{lem:global_count}. This is the explanatory intermediate
decomposition; the remaining expectation is eliminated below.

\begin{proof}[Proof of \cref{thm:explicit_regret}]
On the event in \cref{prop:regional_readiness}, $U_t^\star\le u$ for
$t_0\le t\le T$. Every round reveals at most one new positive action, and
there are only $P_0$ initially unseen positive actions, so
$N_t^+(B^{\all})\le\bar n_t^+$ deterministically. Monotonicity therefore gives
\[
 g_d(N_t^+(B^{\all}))-U_t^\star
 \ge\pos{g_d(\bar n_t^+)-u}.
\]
The left side is nonnegative on every other history as well. Consequently
$G_T^{\mathrm{adapt}}\ge\underline G_T^{\mathrm{reg}}$ on the readiness event and
\[
 \E G_T^{\mathrm{adapt}}\ge(1-\delta_A)\underline G_T^{\mathrm{reg}}.
\]
Substitution into \cref{eq:appendix_master_bound} proves
\cref{eq:explicit_regret_credit}.

For the direct local bound, before $t_0$ use regret at most one per round.
For each later round, the history-measurable failures of certificate validity
or of $C_t\le z$ and local readiness have total probability at most
$\delta_C+\delta_A$. At all remaining histories the conditional mean regret
is at most $b_t$: the greedy score is at most $u$, and the forced-global
score is at most one. Charge the history failures by one and sum. This
gives the slightly sharper failure debit
$(T-t_0+1)(\delta_C+\delta_A)$, which is at most the stated
$T(\delta_C+\delta_A)$. This argument bounds conditional means at each
history; it does not condition proposal rewards on a future readiness event.
The trivial $R_T\le T$ and both proved bounds justify their minimum.
Without local readiness, discard the nonnegative credit in
\cref{eq:appendix_master_bound}.
\end{proof}

\subsection{Baseline Regret and Positive-Advantage Conditions}
\label{app:baseline_proofs}

For UCB1, the first $T\le N_0$ actions form a prefix of a uniform random
permutation of $\A_0$. Each position has average gap $\bar\Delta_0$, hence
$R_T^{\mathrm{UCB1}}=T\bar\Delta_0$. This identity concerns the specified
initialization order, not every upper-confidence-bound variant.

For EG, let $q_{n,j}$ be the probability that $n$ independent exploration
coins produce $j$ exploration rounds. Set $q_{0,0}=1$ and
\begin{equation}
 q_{n,j}=(1-\epsilon_n)q_{n-1,j}+\epsilon_nq_{n-1,j-1},
 \label{eq:appendix_eg_recursion}
\end{equation}
with out-of-range terms zero. For $x\ge M_0$, put
$N_{\le x}=|\{a\in\A_0:\mu(a)\le x\}|$ and
\begin{equation}
 d_j=\int_{M_0}^{\mu^\star}
       \frac{\binom{N_{\le x}}{j}}{\binom{N_0}{j}}\,dx.
 \label{eq:appendix_eg_order_statistic}
\end{equation}
The ratio is zero if $N_{\le x}<j$ and one when $j=0$.
After $j$ exploratory queries their actions form a uniform $j$-subset;
the ratio is the probability that their best reward, including the initial
incumbent, is at most $x$. Integrating this distribution function gives the
expected incumbent gap. Each next exploratory action has unconditional
mean gap $\bar\Delta_0$, because it is the next position of a uniform
permutation independent of the exploration coins. Therefore
\begin{equation}
 R_T^{\mathrm{EG}}=
 \sum_{t=1}^T\left[\epsilon_t\bar\Delta_0+
 (1-\epsilon_t)\sum_{j=0}^{t-1}q_{t-1,j}d_j\right].
 \label{eq:appendix_exact_eg_regret}
\end{equation}
This formula accounts for lucky improvements and all subsequent replay.
The reward histogram and regional/global maxima are analysis quantities,
not freely available observations.

For the simpler threshold comparison, before a hit on an action with
reward greater than $m$, the incumbent is at most $m$. Conditional on
$j$ exploratory draws, a union bound over their uniform permutation
positions gives hit probability at most $jp$. Before round $t$, its
unconditional probability is at most $pH_{t-1}$. Every exploitation round
on the complementary event has gap at least $\Delta$, while exploration
costs exactly $\bar\Delta_0H_T$ in expectation. This proves
$R_T^{\mathrm{EG}}\ge\underline R_T^{\mathrm{EG}}$.
If $pH_{T-1}\le\chi<1$, it also gives
\[
 R_T^{\mathrm{EG}}\ge
 \bar\Delta_0H_T+\Delta(1-\chi)(T-H_T).
\]
Subtracting the proved upper bound $\overline R_T$ establishes
\cref{cor:explicit_advantage,eq:positive_eg_condition}.

Finally $b_t$ decreases with the common decreasing schedules because
$u\le1$. Thus \cref{eq:explicit_local_regret} implies
\[
 R_T\le Tb_{t_0}+(t_0-1)(1-b_{t_0})+T(\delta_C+\delta_A).
\]
Subtract this expression from $T\bar\Delta_0$ and rearrange to obtain
\cref{eq:positive_ucb_condition}.

\paragraph{Interpretation and limits of parameter comparisons.}
For fixed $n_0^+>0$, the active envelope decreases when $\tau_\rho$ or
$f_\rho$ decreases or $\alpha$ increases. When the cap is inactive and
other inputs are held fixed, its reduction by $\eta$ lowers each $b_t$
by $(1-\epsilon_t)(1-\xi_t)\eta$, yielding
\cref{eq:advantage_sensitivity}. The same decrease increases each positive
regional-credit margin, although the positive part can make the response
piecewise linear. Earlier readiness improves the local sum when $u$ and
the failure allowances are fixed, but obtaining a tighter tolerance can
increase the required count and certification opportunities.
Likewise changing a radius affects both its learning scale and its
reward support/coverage. These are comparisons of guaranteed bounds;
they do not assert monotonicity of the actual neural policy under every
change in training or geometry.

\clearpage
\section{Regret Curves, Diagnostics, and Ablations}
\label{app:additional_experiments}

\subsection{Early-Horizon Regret for ARC-GO with DDiff}
\label{app:ddiff_regret}
Figure~\ref{fig:regret_ddiff} provides the DDiff counterpart of the main
DFM comparison. It uses the same three setups, initial datasets, horizons,
paired seeds, and setup-specific full local menus as
Figure~\ref{fig:regret_dfm}. It also shows both replay schedules from
Appendix~\ref{app:matched_replay}.

\begin{figure}[!htbp]
 \centering
 \captionsetup[subfloat]{farskip=0pt,nearskip=2pt,captionskip=2pt}
  \subfloat[LatentCode: DDiff\label{fig:regret_latentcode_ddiff}]{%
   \includegraphics[width=0.48\linewidth]{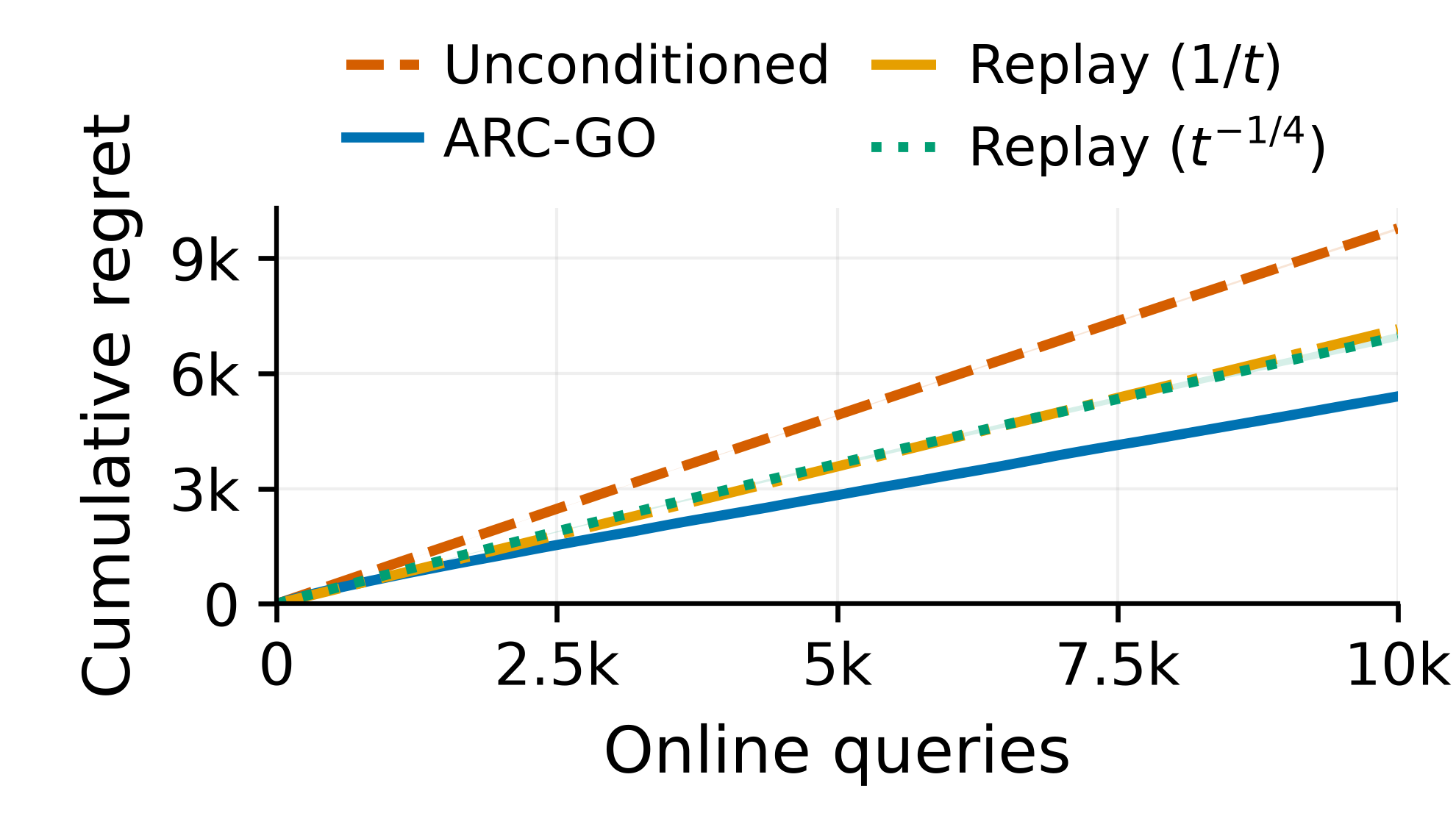}}\hfill
  \subfloat[MovieLens: DDiff\label{fig:regret_movielens_ddiff}]{%
   \includegraphics[width=0.48\linewidth]{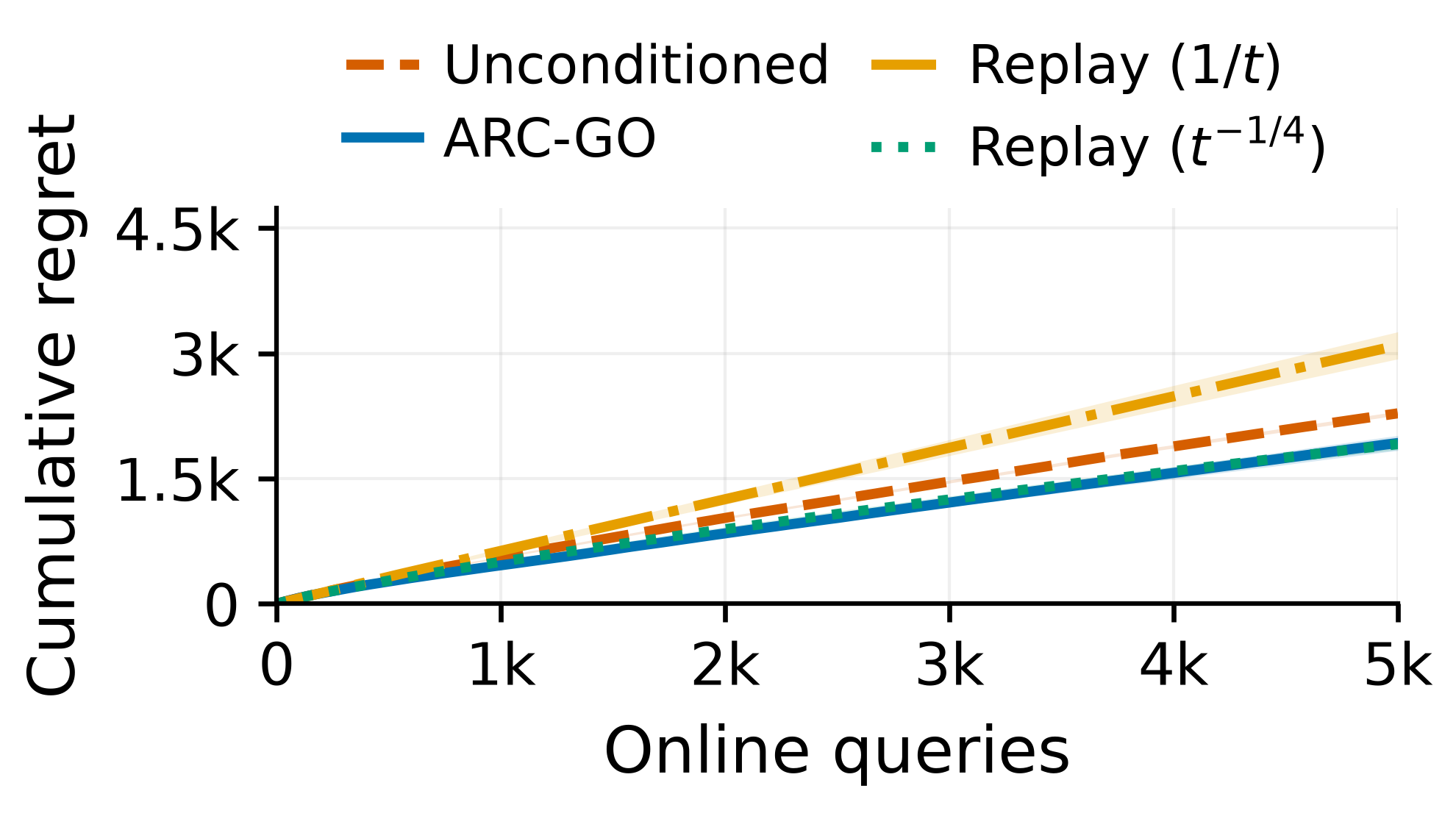}}\par
  \subfloat[TFBind8: DDiff\label{fig:regret_tfbind8_ddiff}]{%
   \includegraphics[width=0.48\linewidth]{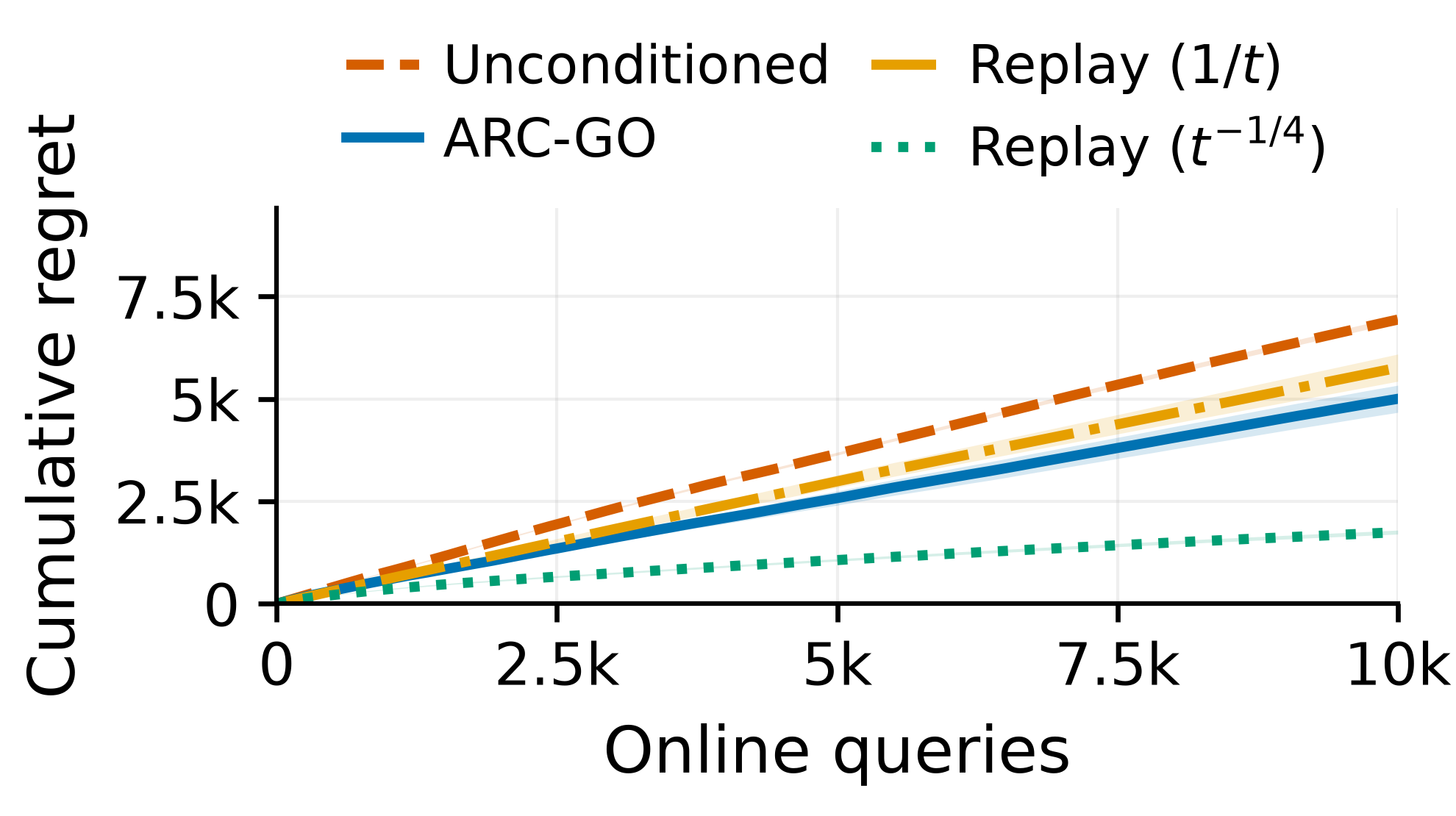}}
 \caption{Cumulative regret for ARC-GO, unconditioned DDiff, and
 $\epsilon$-greedy replay at $1/t$ and $t^{-1/4}$. Both DDiff policies
 use fresh exploration at rate $t^{-1/4}$. Curves show means and
 one-standard-error bands over $20$ paired seeds.}
 \label{fig:regret_ddiff}
\end{figure}

\subsection{ARC-GO Radius Selection with DDiff}
\label{app:ddiff_radius_selection}
Figure~\ref{fig:radius_selection_ddiff} shows the shares of region
choices for ARC-GO with DDiff. Each panel uses the configuration in
Figure~\ref{fig:regret_ddiff}, with the same local menus and aggregation
as in Figure~\ref{fig:radius_selection_dfm}. Local regions account for
a larger share of choices in later windows, with a different mix of
radii across the three benchmarks.

\subsection{Greedy Region Choices and Fresh Exploration}
\label{app:greedy_radius_selection}
Figure~\ref{fig:greedy_radius_selection_dfm} shows the shares of greedy
region choices before the reserved-global override, using the original
histories from Figure~\ref{fig:radius_selection_dfm}. In all three
setups, local choices account for a larger share in later windows.
Global can become preferable again. On TFBind8, for example, the
greedy full-space share rises from zero to $3.25\%$ in adjacent
windows around round $9{,}100$. The histories used for this diagnostic
include feedback from rounds with forced-global choices.

Figure~\ref{fig:greedy_radius_selection_ddiff} gives the same diagnostic
for the exact DDiff runs in Figure~\ref{fig:radius_selection_ddiff}.
The local share of greedy choices is also higher in later windows
for each of the three DDiff setups.

In the final $500$ rounds, the greedy score favors a local region on at
least $99.4\%$ of rounds in each of the six model--benchmark
comparisons. Reserved Global
generation still accounts for $4.6$--$5.1\%$ of all queries in those
windows. On the fresh branch, $51.5$--$95.5\%$ of queries fall back to
the full space because the selected local region has no unseen actions
(Figures~\ref{fig:fresh_scope_dfm} and~\ref{fig:fresh_scope_ddiff}).
A region can still support generation after exhaustion for fresh exploration,
since generation allows repeats.
These shares describe the observed trajectories.

\clearpage
\begingroup
\makeatletter
\setlength{\@fpsep}{2pt}
\makeatother
\begin{figure}[!p]
 \centering
 \captionsetup[subfloat]{farskip=0pt,nearskip=2pt,captionskip=2pt}
 \subfloat[LatentCode\label{fig:radius_selection_latentcode_ddiff}]{%
  \includegraphics[width=0.48\linewidth]{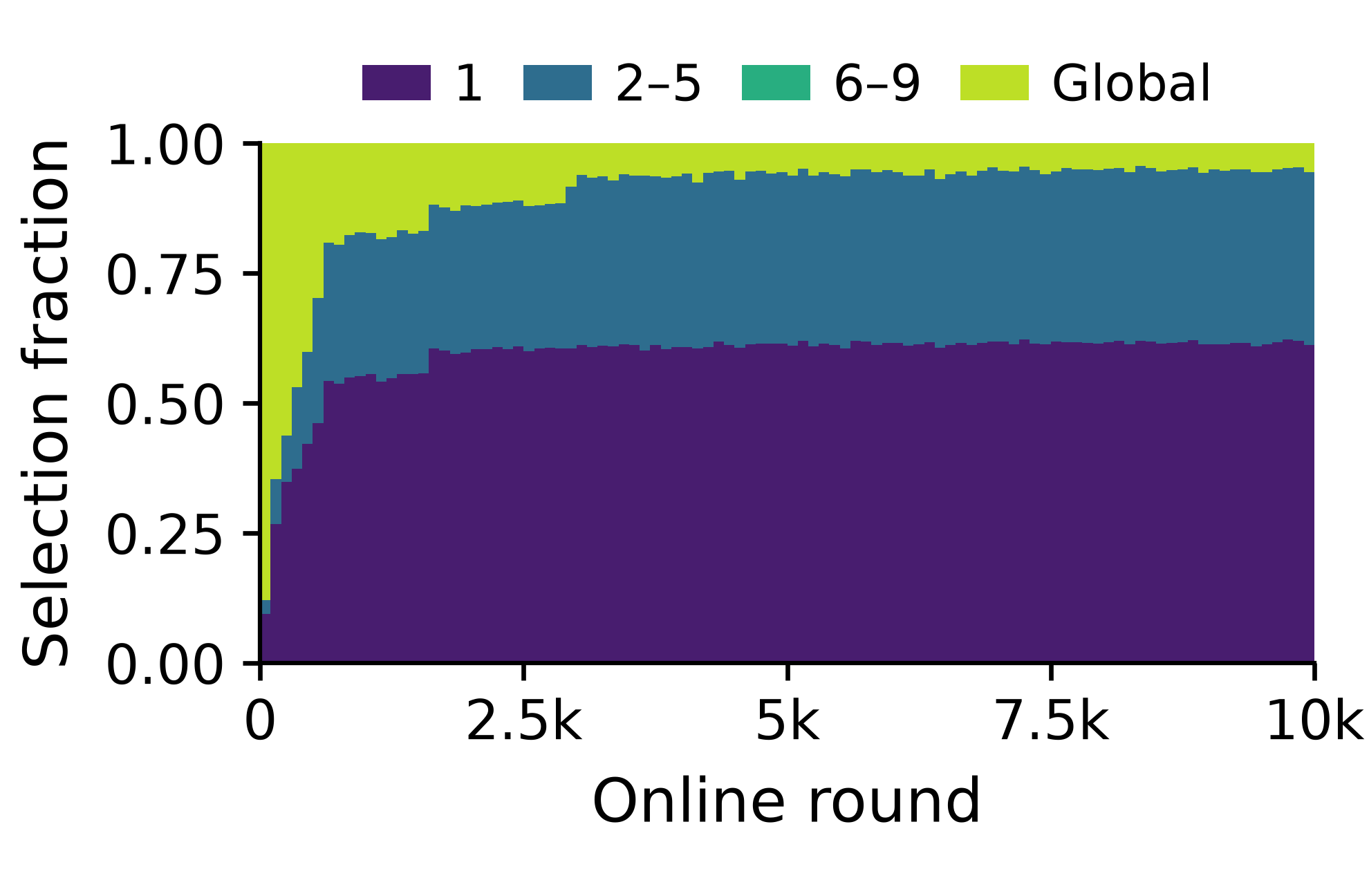}}\hfill
 \subfloat[MovieLens\label{fig:radius_selection_movielens_ddiff}]{%
  \includegraphics[width=0.48\linewidth]{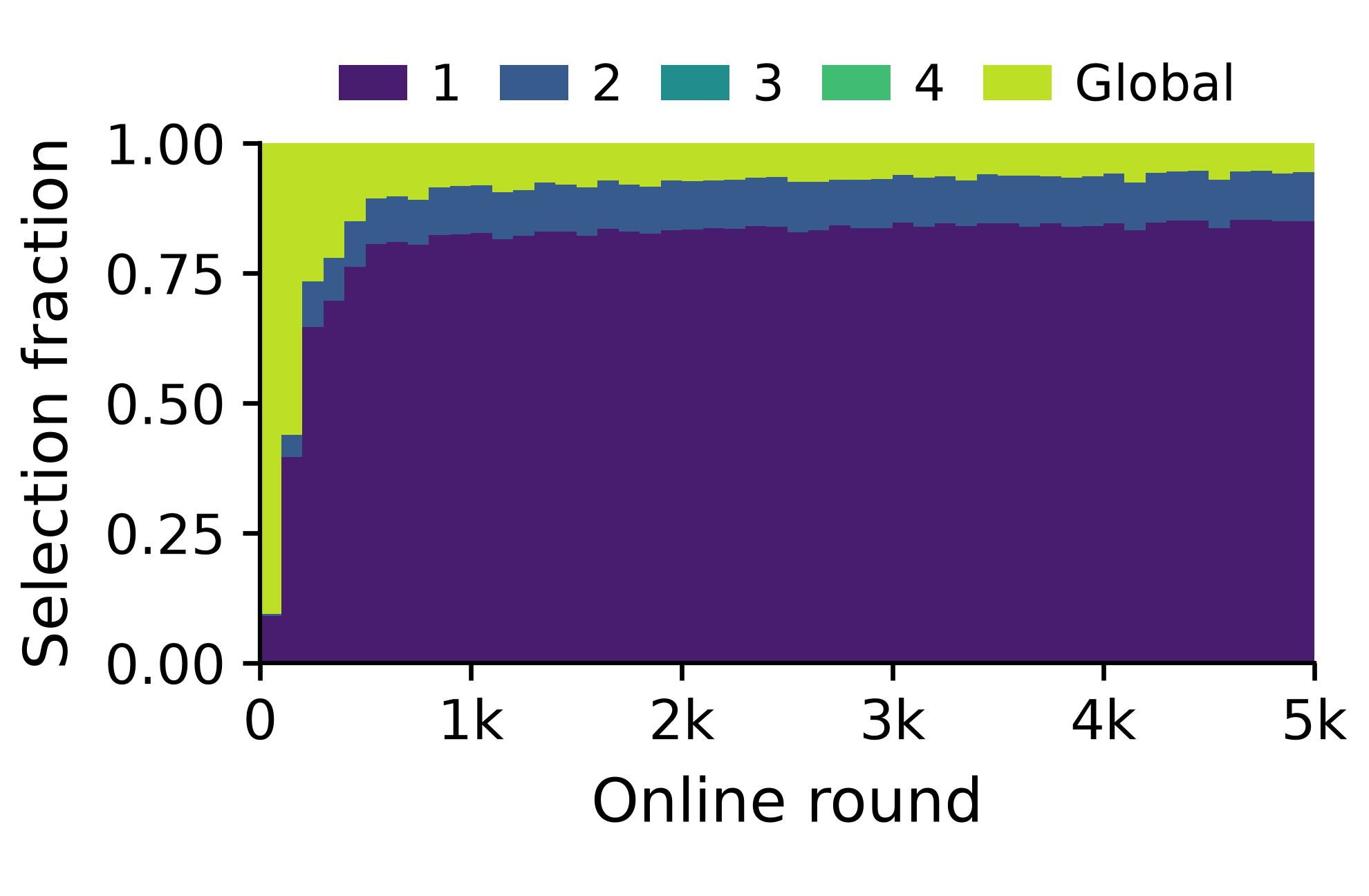}}\par
 \subfloat[TFBind8\label{fig:radius_selection_tfbind8_ddiff}]{%
  \includegraphics[width=0.48\linewidth]{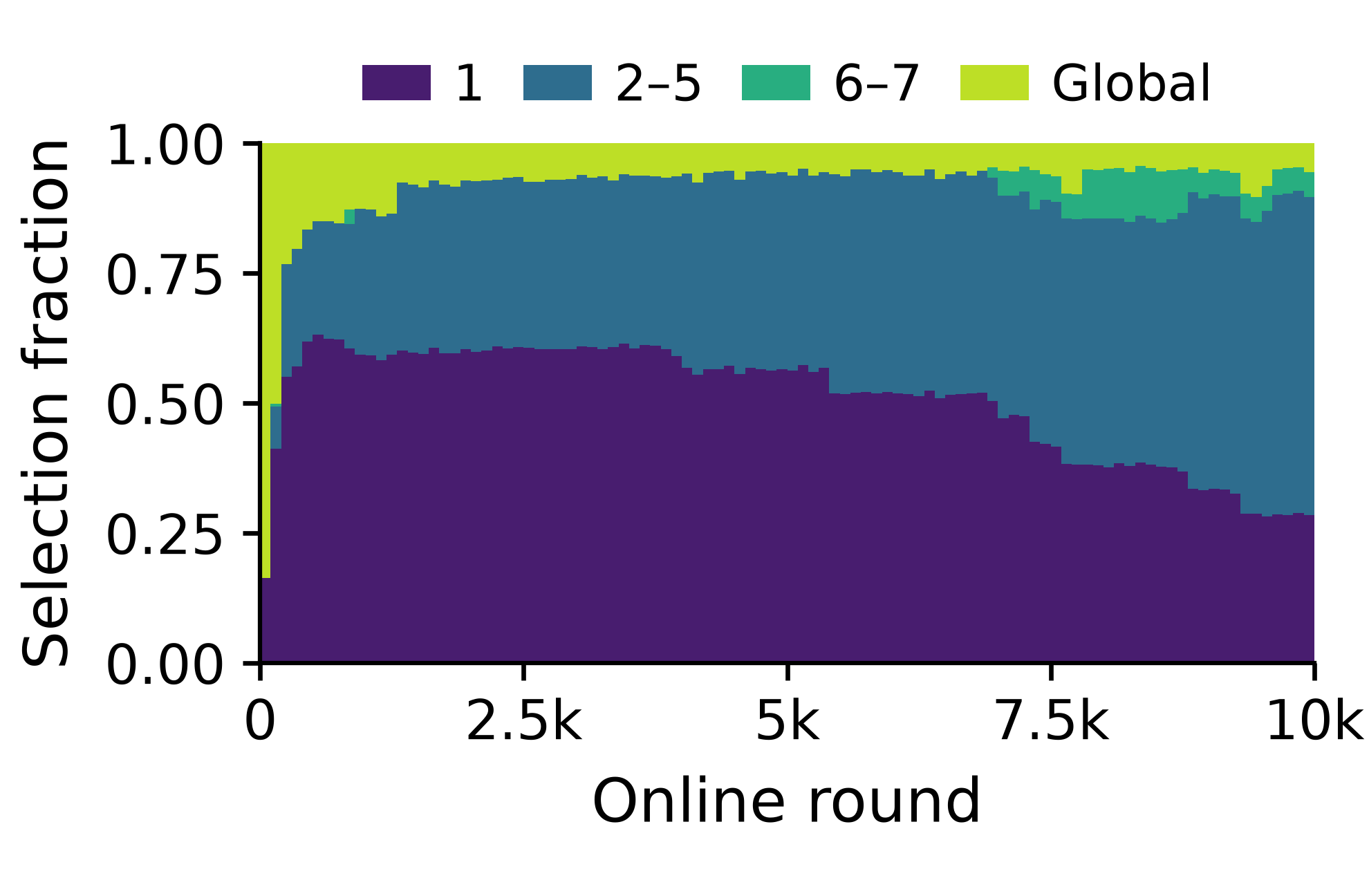}}
 \caption{Shares of ARC-GO region choices with DDiff, pooled over $20$
 seeds in $100$-round windows. Choices are recorded after the
 reserved-global override and before any fresh-action fallback.
 Local menus are $1$--$9$, $1$--$4$, and $1$--$7$ for LatentCode,
 MovieLens, and TFBind8, respectively, plus Global (lime green).
 Radius groups and colors match Figure~\ref{fig:radius_selection_dfm}.}
 \label{fig:radius_selection_ddiff}
\end{figure}

\begin{figure}[!p]
 \centering
 \captionsetup[subfloat]{farskip=0pt,nearskip=2pt,captionskip=2pt}
 \subfloat[LatentCode]{%
  \includegraphics[width=0.48\linewidth]{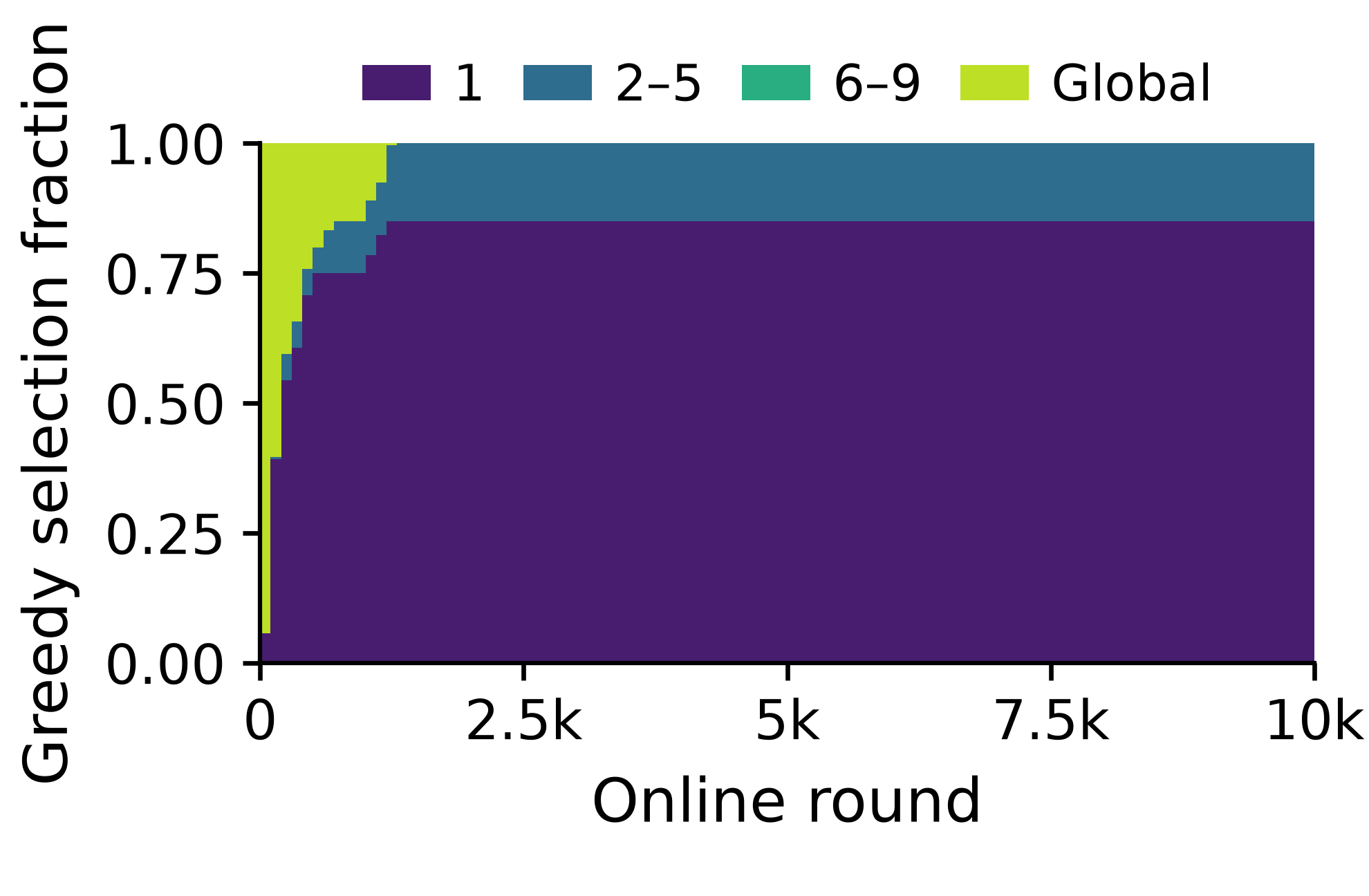}}\hfill
 \subfloat[MovieLens]{%
  \includegraphics[width=0.48\linewidth]{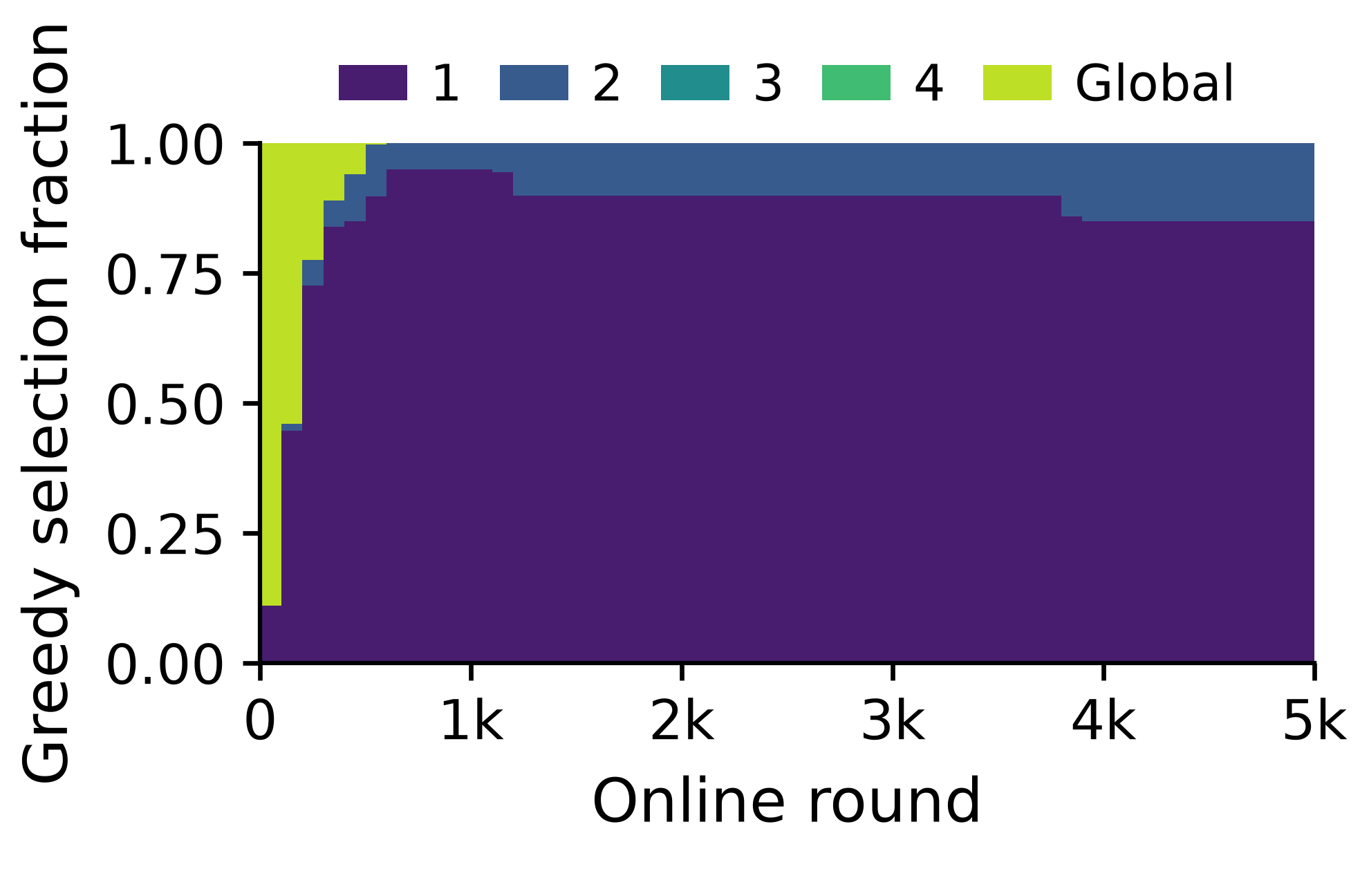}}\par
 \subfloat[TFBind8]{%
  \includegraphics[width=0.48\linewidth]{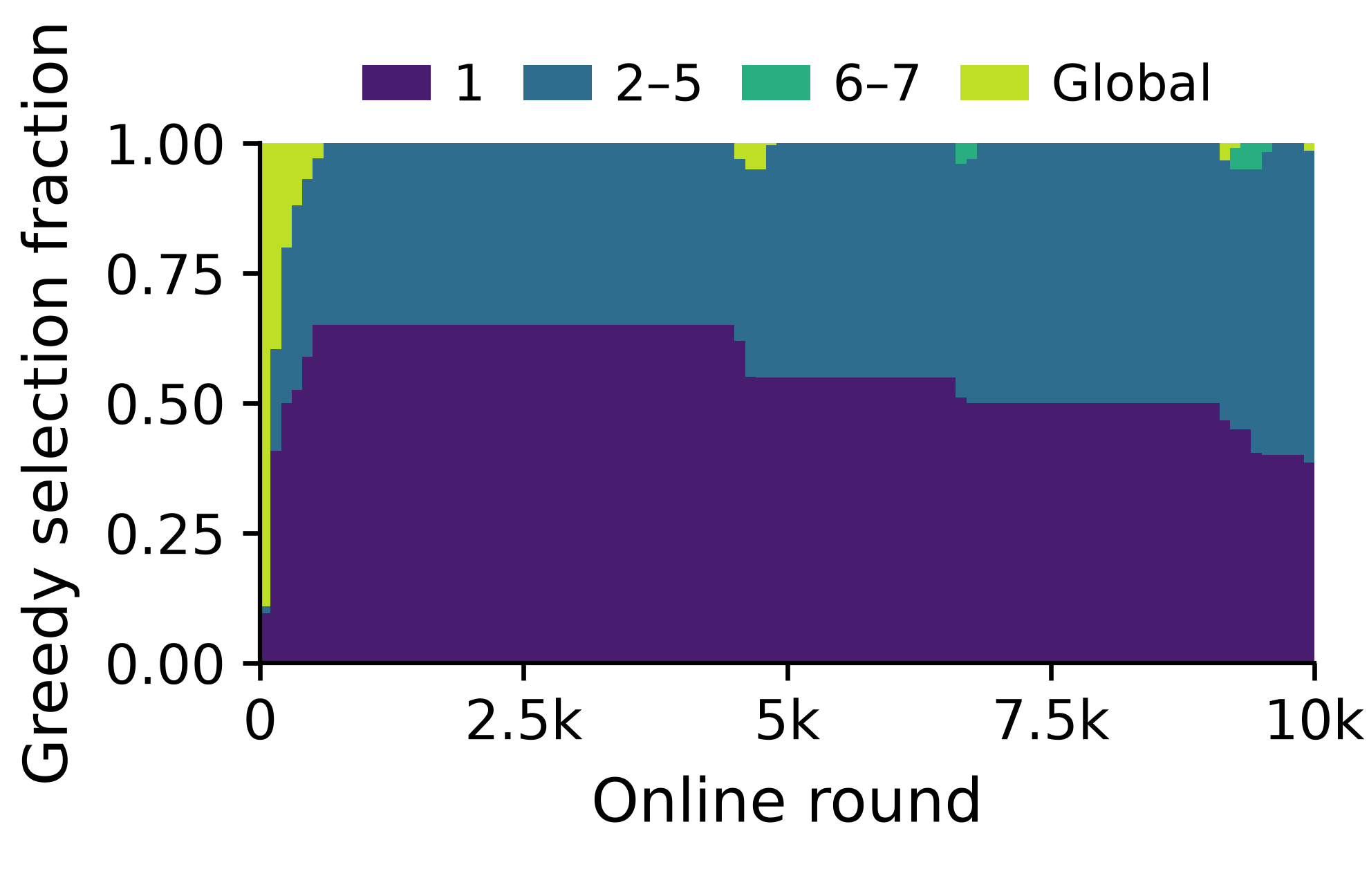}}
 \caption{Greedy ARC-GO radius choices with DFM before the forced-global override,
 pooled over $20$ seeds in $100$-round windows. Configurations, radius
 groups, and colors match Figure~\ref{fig:radius_selection_dfm}; Global
 is lime green. Settings are in Appendix~\ref{app:main_dfm_settings}.}
 \label{fig:greedy_radius_selection_dfm}
\end{figure}

\begin{figure}[!p]
 \centering
 \captionsetup[subfloat]{farskip=0pt,nearskip=2pt,captionskip=2pt}
 \subfloat[LatentCode]{%
  \includegraphics[width=0.48\linewidth]{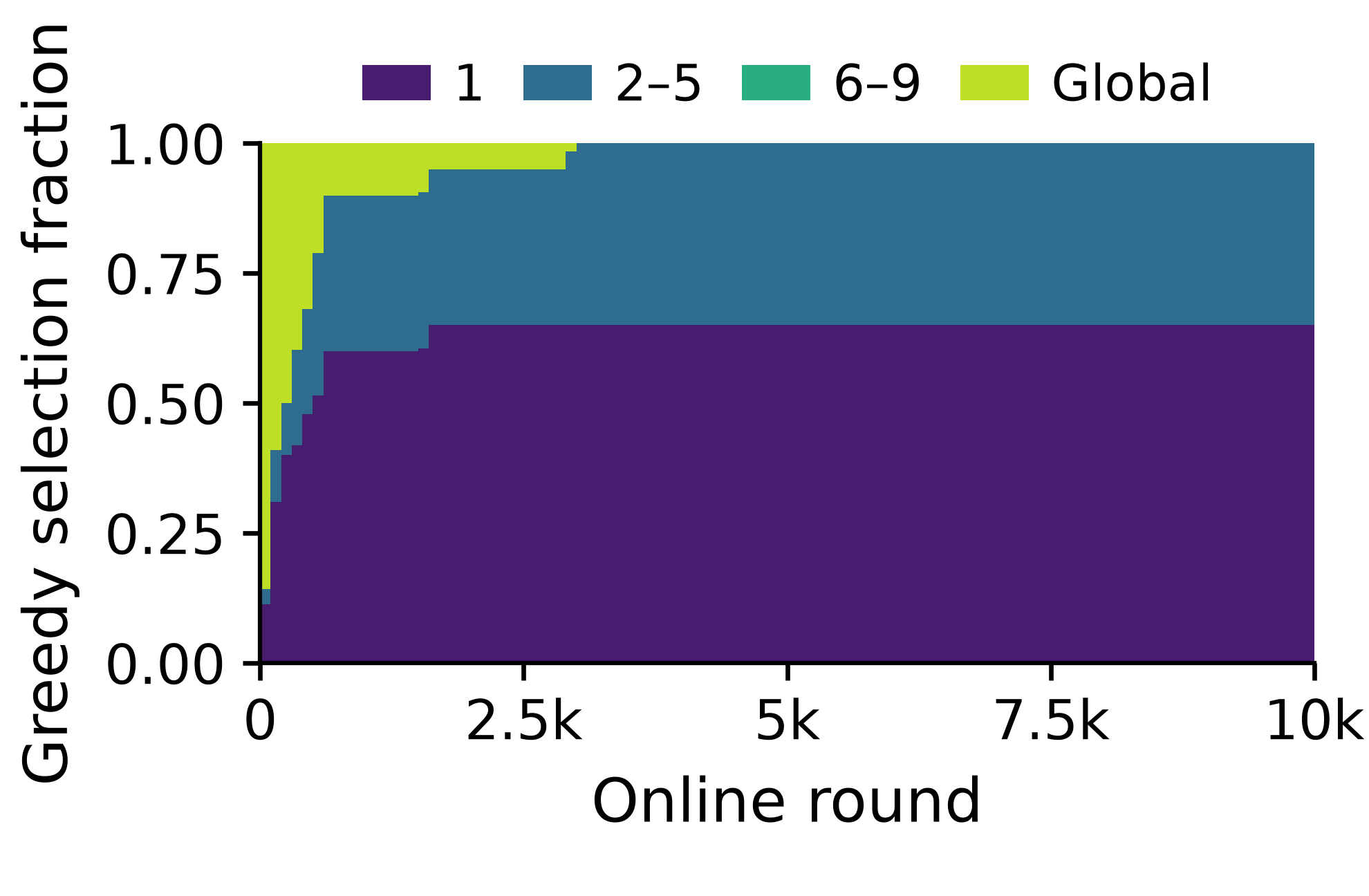}}\hfill
 \subfloat[MovieLens]{%
  \includegraphics[width=0.48\linewidth]{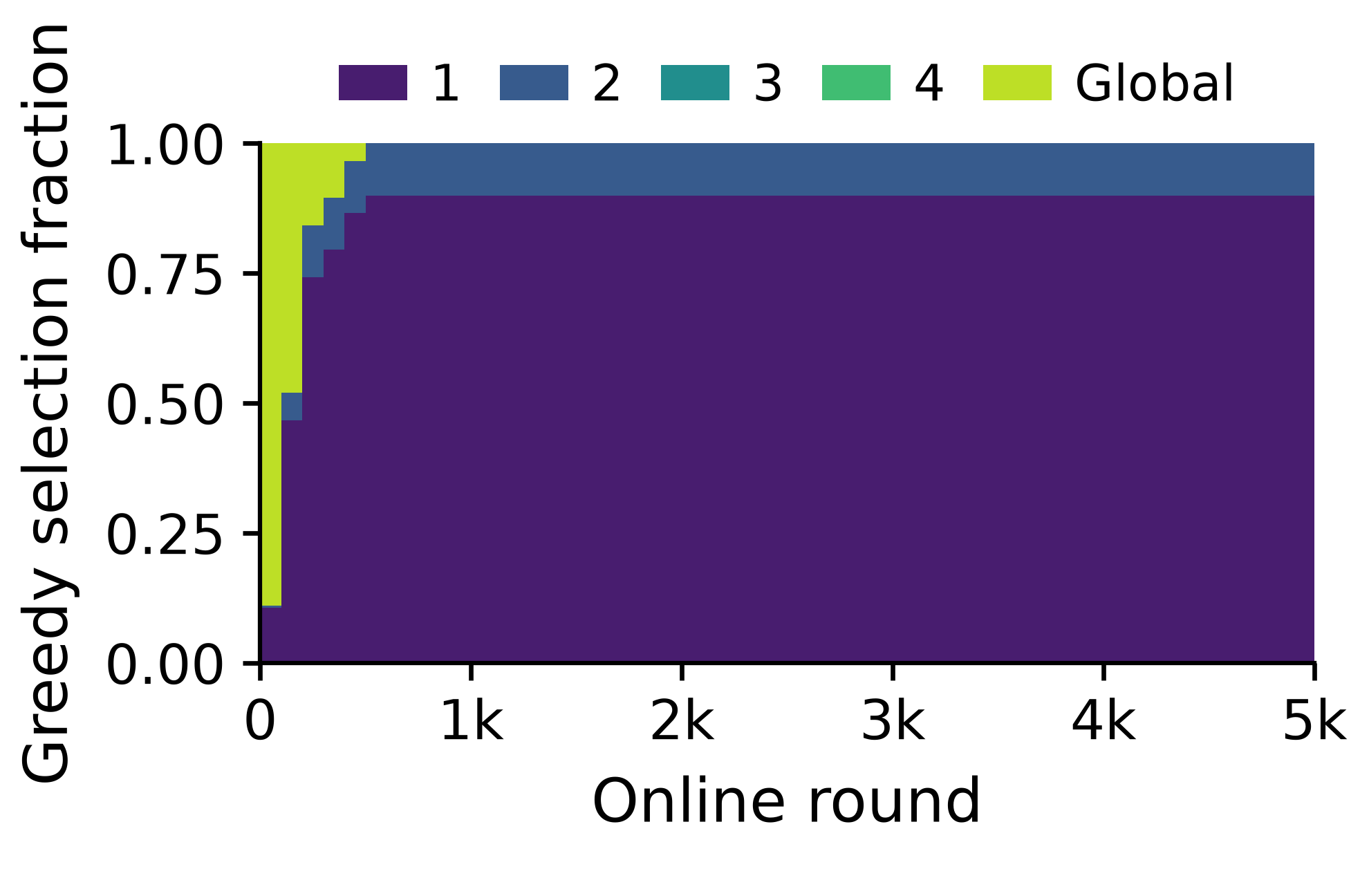}}\par
 \subfloat[TFBind8]{%
  \includegraphics[width=0.48\linewidth]{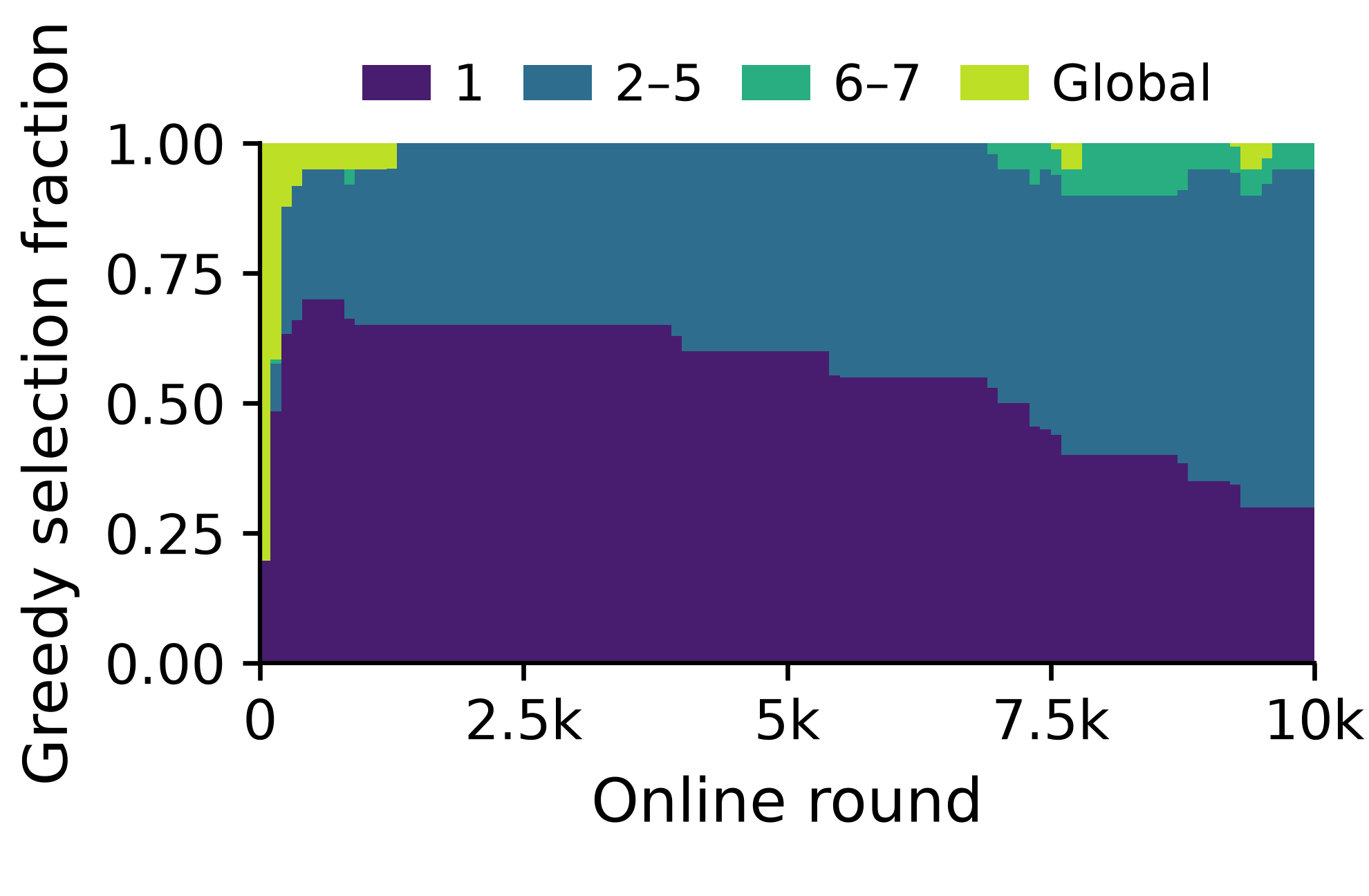}}
 \caption{Greedy ARC-GO radius choices with DDiff before the forced-global override,
 pooled over $20$ seeds in $100$-round windows. Configurations, radius
 groups, and colors match Figure~\ref{fig:radius_selection_ddiff}; Global
 is lime green. Choices follow the original run histories.}
 \label{fig:greedy_radius_selection_ddiff}
\end{figure}

\begingroup
\newcommand{\freshscopelegend}{%
 {\small
 \begin{tabular}{@{}ll@{}}
 \textcolor[HTML]{4C9A77}{\rule{0.9em}{0.62em}}\enspace Local draw &
 \textcolor[HTML]{8DB8D2}{\rule{0.9em}{0.62em}}\enspace Global region selected \\
 \textcolor[HTML]{DBA04D}{\rule{0.9em}{0.62em}}\enspace Global mixture draw from a local selection &
 \textcolor[HTML]{A45154}{\rule{0.9em}{0.62em}}\enspace Fallback from an exhausted local region
 \end{tabular}\par}%
}

\begin{figure}[!htbp]
 \centering
 \captionsetup[subfloat]{farskip=0pt,nearskip=1pt,captionskip=1pt}
 \subfloat[LatentCode\label{fig:fresh_scope_dfm_latentcode}]{%
  \includegraphics[width=0.48\linewidth]{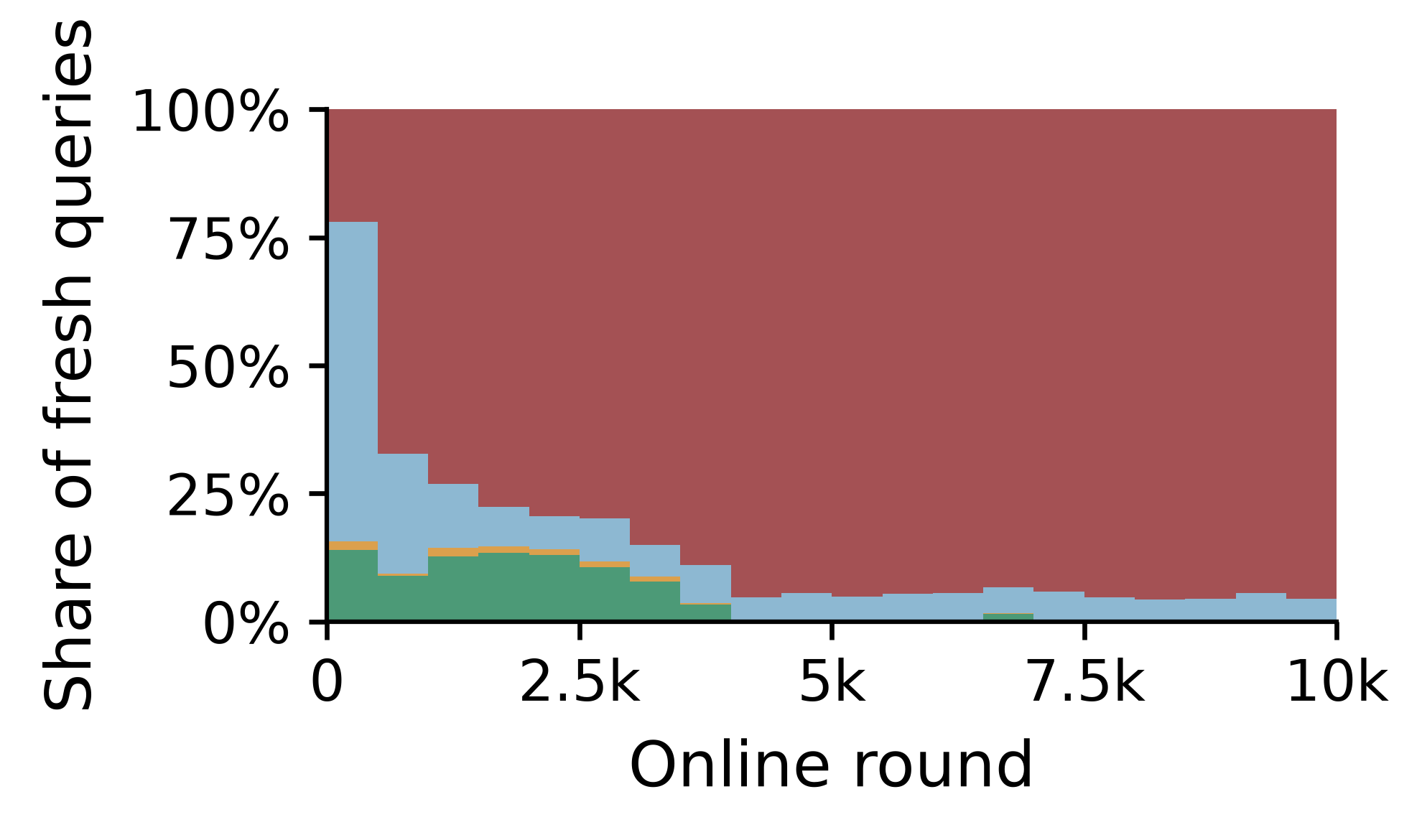}}\hfill
 \subfloat[MovieLens\label{fig:fresh_scope_dfm_movielens}]{%
  \includegraphics[width=0.48\linewidth]{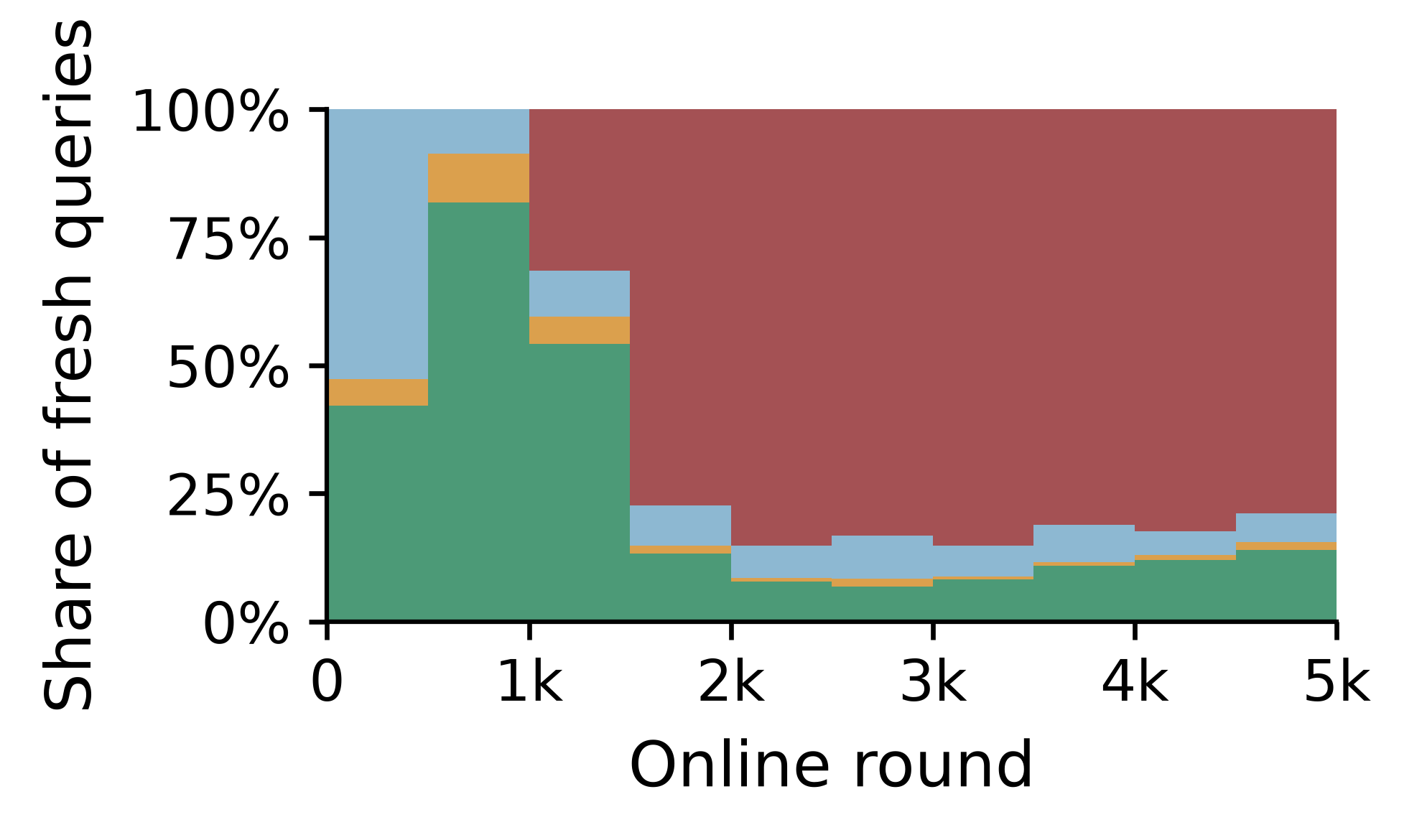}}\par
 \subfloat[TFBind8\label{fig:fresh_scope_dfm_tfbind8}]{%
  \includegraphics[width=0.48\linewidth]{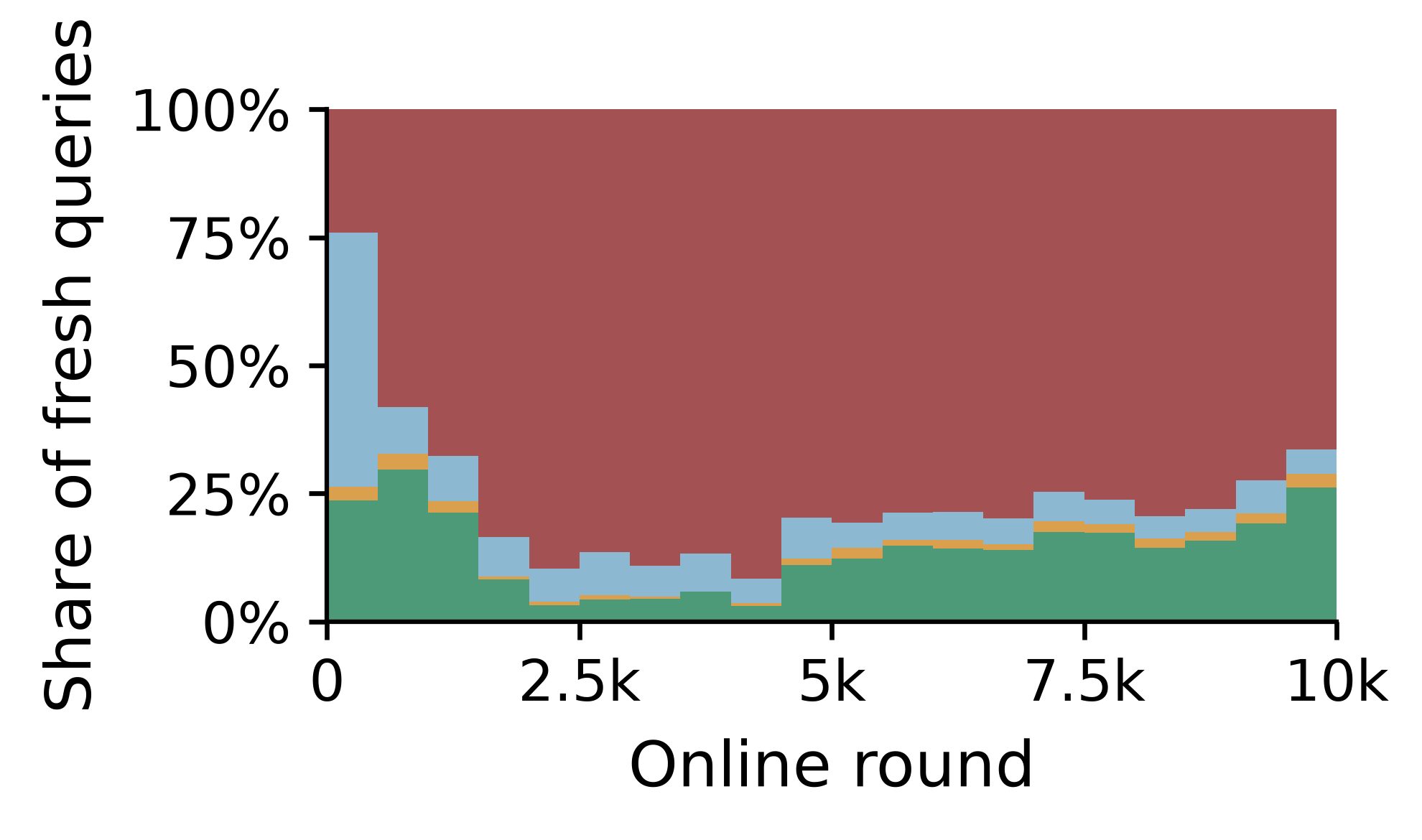}}\par
 \freshscopelegend
 \caption{Sampling scope of ARC-GO fresh queries with DFM. Each bar shows
 the shares of fresh queries by sampling category in a $500$-round window,
 pooled over $20$ seeds from the runs in Figure~\ref{fig:greedy_radius_selection_dfm}.
 When the policy selects Global, both components of the fresh mixture draw
 from the full space.}
 \label{fig:fresh_scope_dfm}
\end{figure}
\clearpage

\begin{figure}[H]
 \centering
 \captionsetup[subfloat]{farskip=0pt,nearskip=1pt,captionskip=1pt}
 \subfloat[LatentCode\label{fig:fresh_scope_ddiff_latentcode}]{%
  \includegraphics[width=0.48\linewidth]{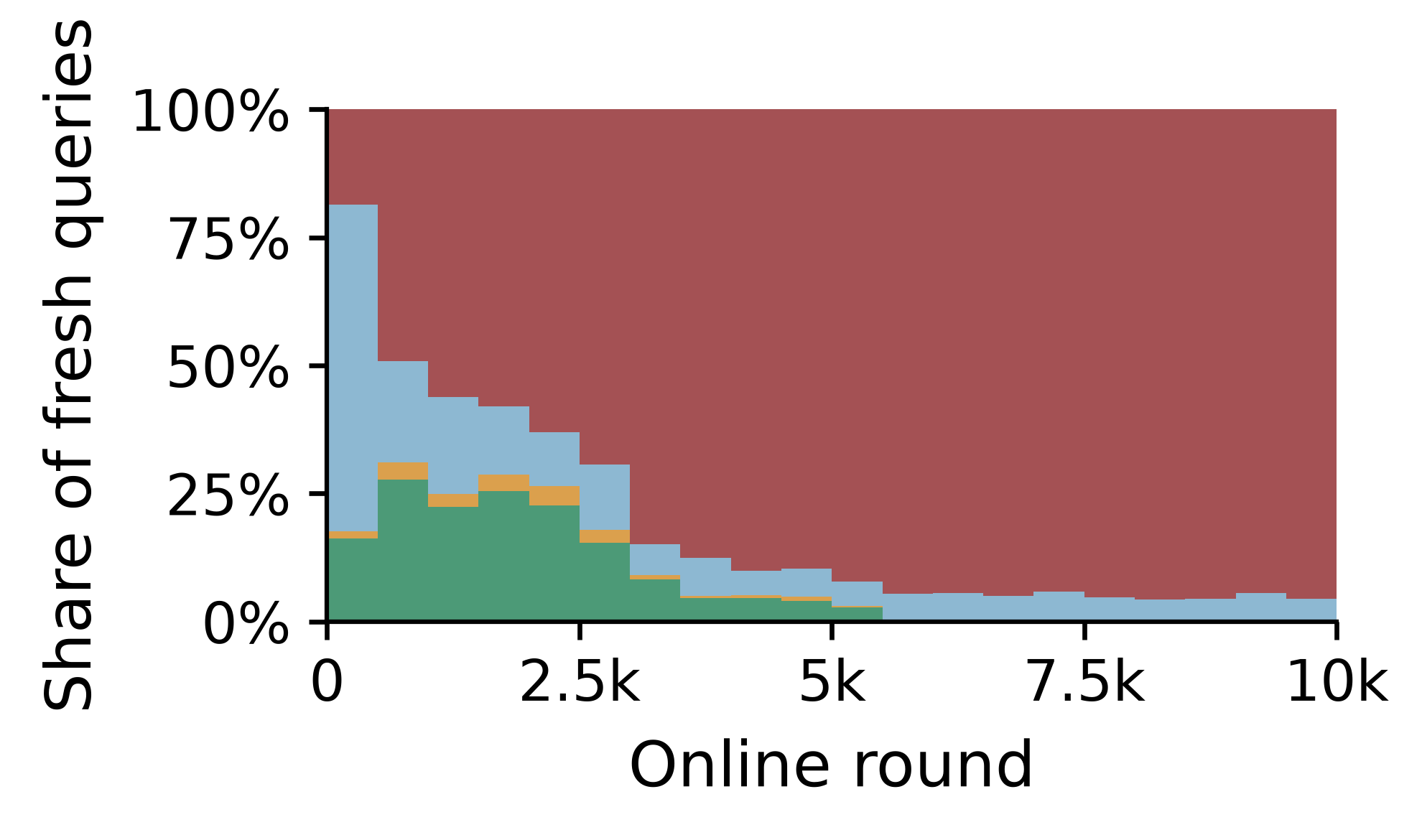}}\hfill
 \subfloat[MovieLens\label{fig:fresh_scope_ddiff_movielens}]{%
  \includegraphics[width=0.48\linewidth]{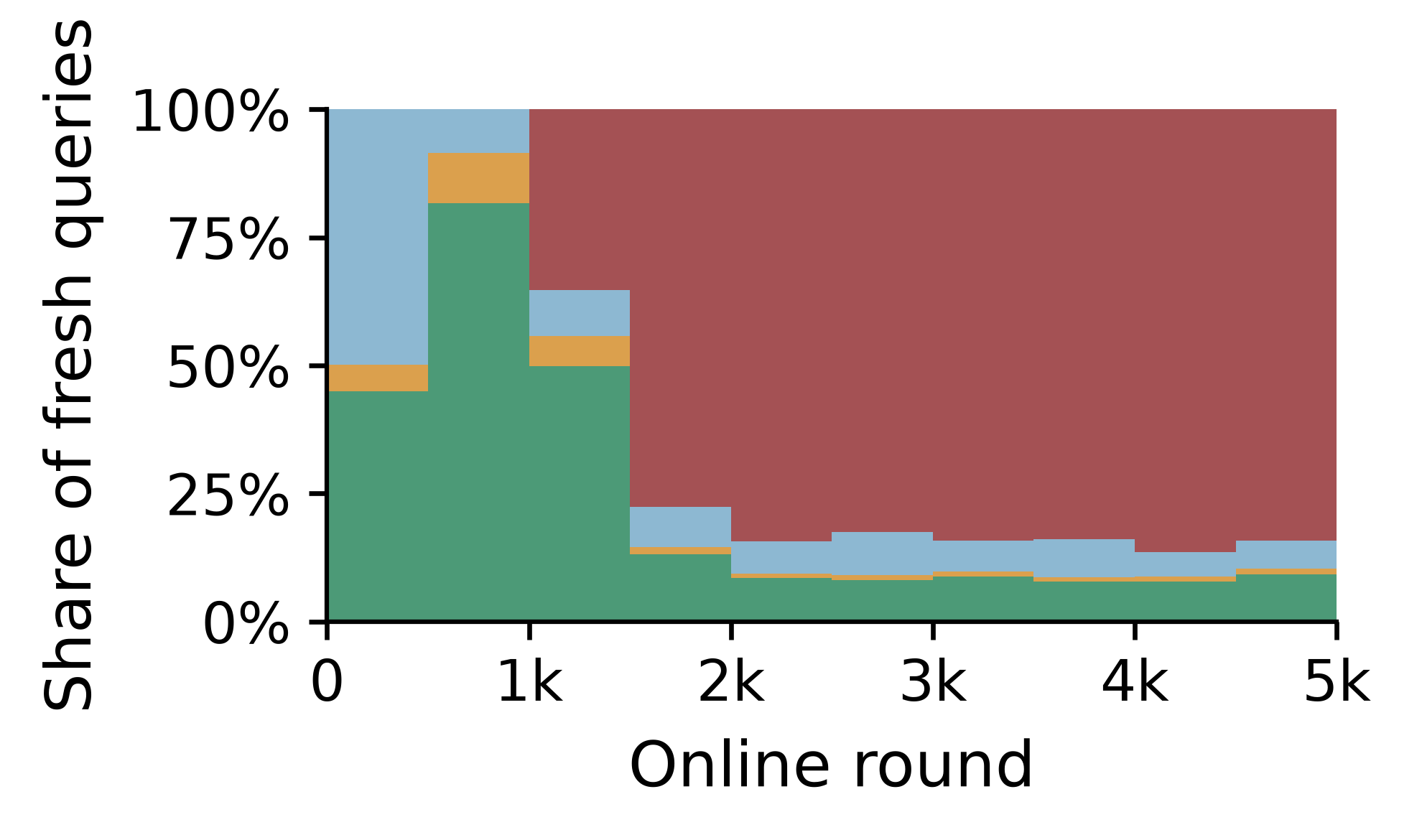}}\par
 \subfloat[TFBind8\label{fig:fresh_scope_ddiff_tfbind8}]{%
  \includegraphics[width=0.48\linewidth]{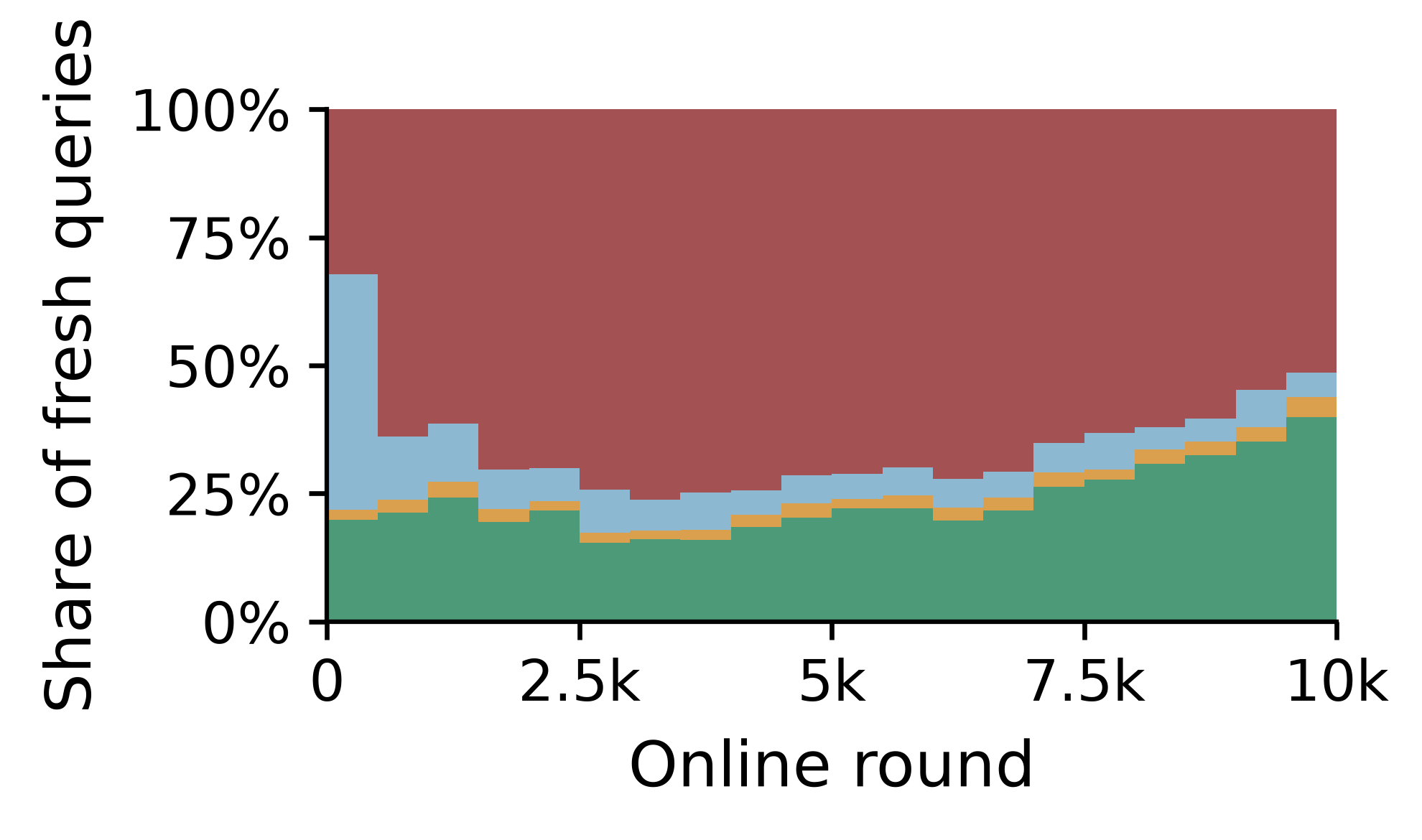}}\par
 \freshscopelegend
 \caption{Sampling scope of ARC-GO fresh queries with DDiff. Each bar shows
 the shares of fresh queries by sampling category in a $500$-round window,
 pooled over $20$ seeds from the runs in Figure~\ref{fig:greedy_radius_selection_ddiff}.
 When the policy selects Global, both components of the fresh mixture draw
 from the full space.}
 \label{fig:fresh_scope_ddiff}
\end{figure}
\endgroup
\endgroup

\subsection{Additional Unseen-Action Generation Results}
\label{app:unseen_generation_results}
Figures~\ref{fig:q4d10_unseen_appendix}--\ref{fig:q2d15_unseen_appendix}
compare unseen model proposals with uniform unseen actions in the same
greedily selected region. At each checkpoint, we average both curves
over the seeds for which both means are defined. Four-category LatentCode
uses radii $\{1,2,4,8\}$ and center threshold $2$. Binary LatentCode uses
radii $1$--$14$ and threshold zero. Both use $m=1$.
TFBind8 uses the local menu, threshold, and $m$ in
Table~\ref{tab:main_dfm_settings}.

\begin{figure}[H]
 \centering
 \captionsetup[subfloat]{farskip=0pt,nearskip=2pt,captionskip=2pt}
 \subfloat[DFM]{\includegraphics[width=0.48\linewidth]{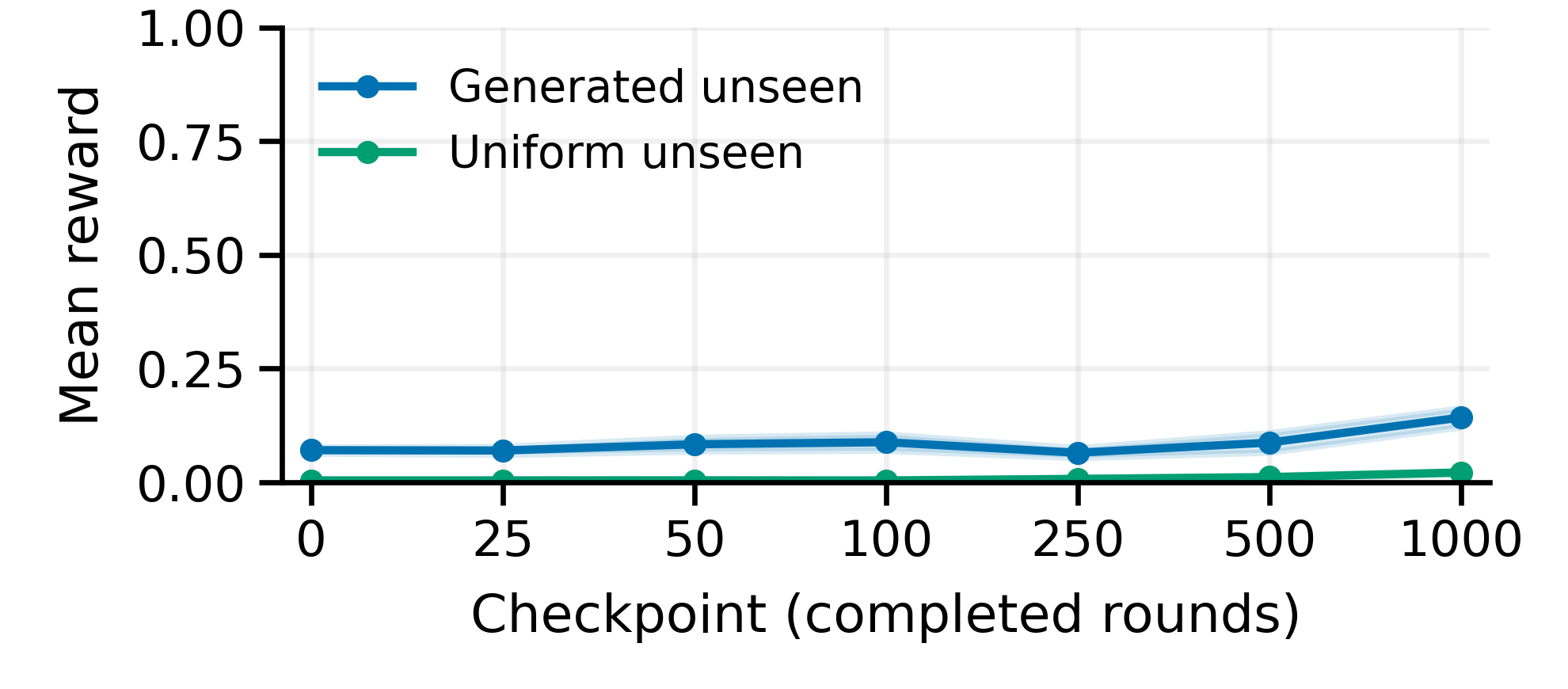}}\hfill
 \subfloat[DDiff]{\includegraphics[width=0.48\linewidth]{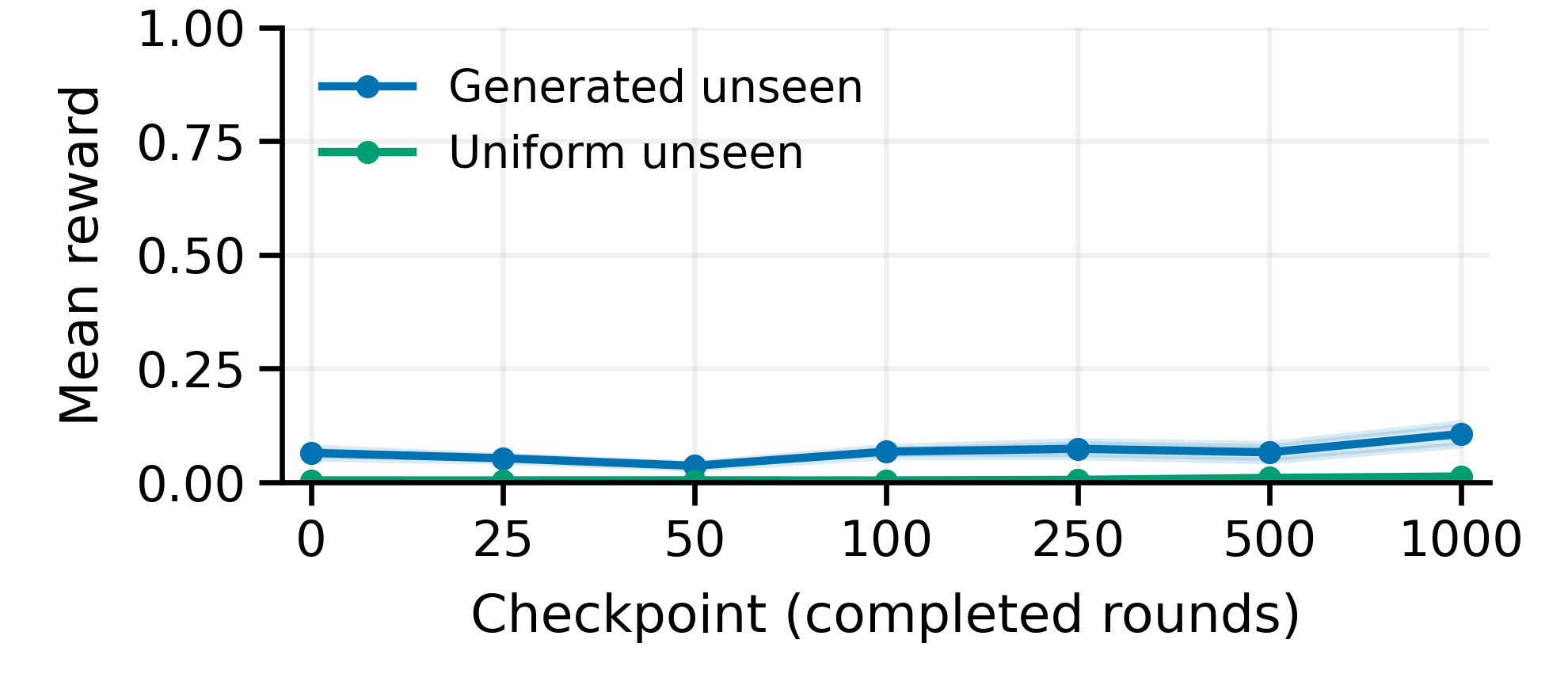}}
 \caption{Generated and uniform unseen-action mean rewards on four-category
 LatentCode, with one-standard-error bands. DFM has $20$ contributing seeds per checkpoint
 and DDiff has $19$--$20$. Checkpoints are equally spaced for display.
 Round zero follows pretraining.}
 \label{fig:q4d10_unseen_appendix}
\end{figure}
\clearpage

\begin{figure}[!htbp]
 \centering
 \captionsetup[subfloat]{farskip=0pt,nearskip=2pt,captionskip=2pt}
 \subfloat[DFM]{\includegraphics[width=0.48\linewidth]{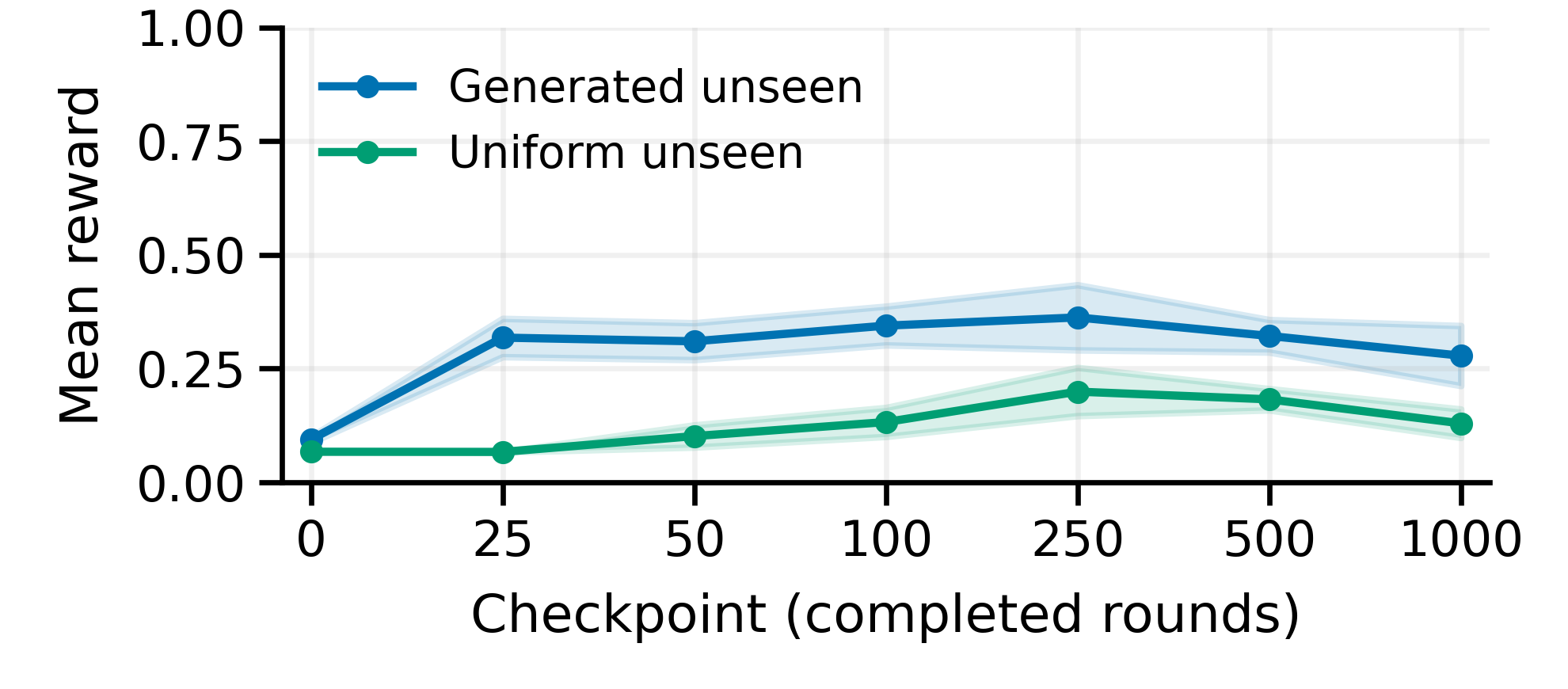}}\hfill
 \subfloat[DDiff]{\includegraphics[width=0.48\linewidth]{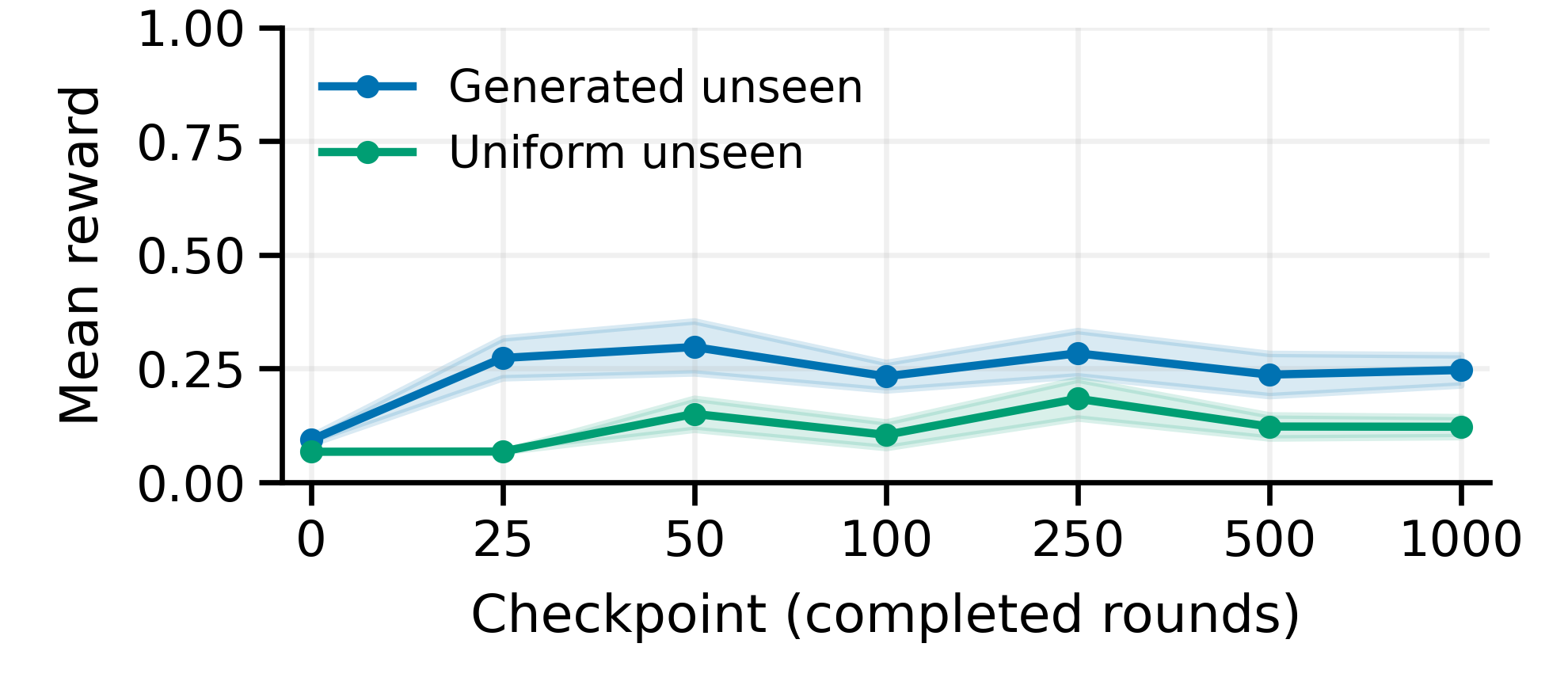}}
 \caption{Generated and uniform unseen-action mean rewards on TFBind8,
 with one-standard-error bands. Contributing seed counts range from $7$ to $20$ for DFM and $6$
 to $20$ for DDiff. Both have $7$ contributing seeds at round $1{,}000$.
 Checkpoints are equally spaced for display. Round zero follows pretraining.}
 \label{fig:tfbind8_unseen_appendix}
\end{figure}

\begin{figure}[!htbp]
 \centering
 \captionsetup[subfloat]{farskip=0pt,nearskip=2pt,captionskip=2pt}
 \subfloat[DFM]{\includegraphics[width=0.48\linewidth]{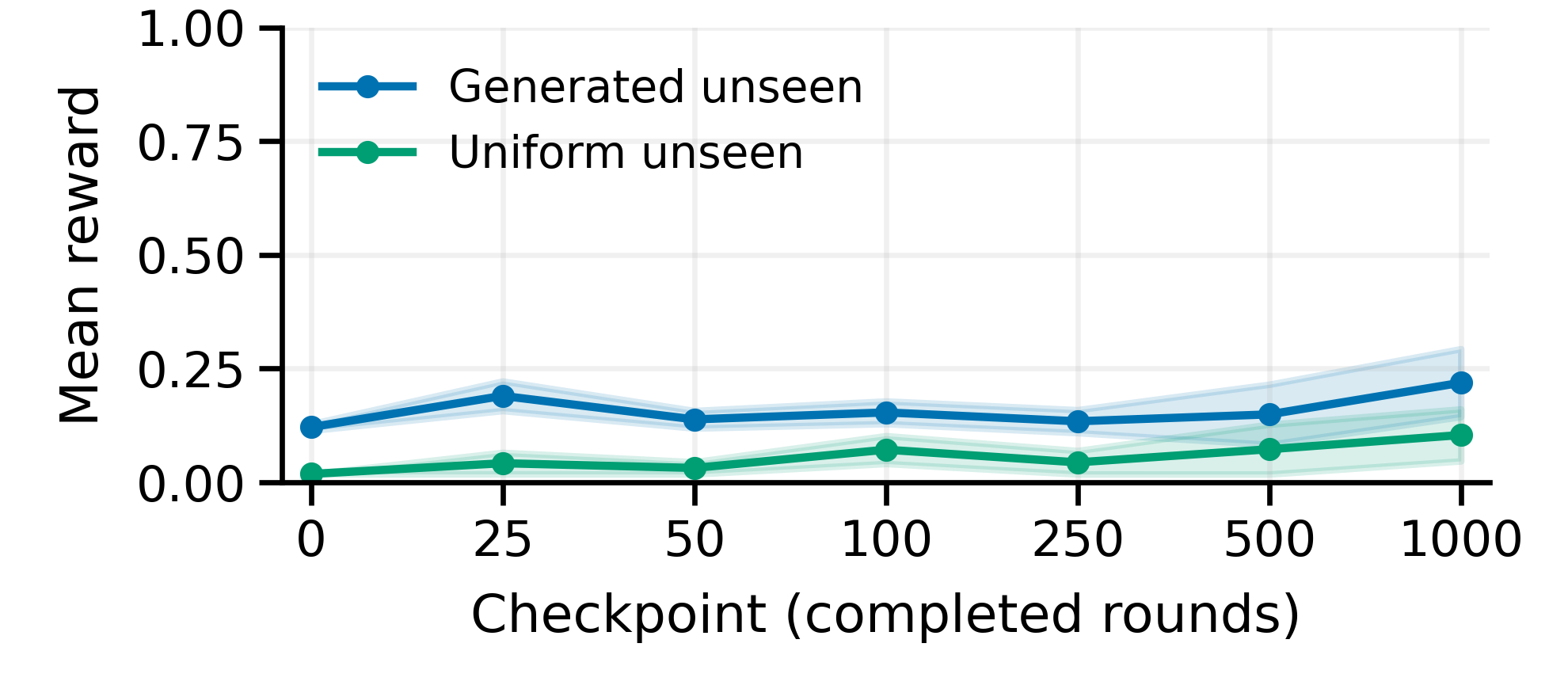}}\hfill
 \subfloat[DDiff]{\includegraphics[width=0.48\linewidth]{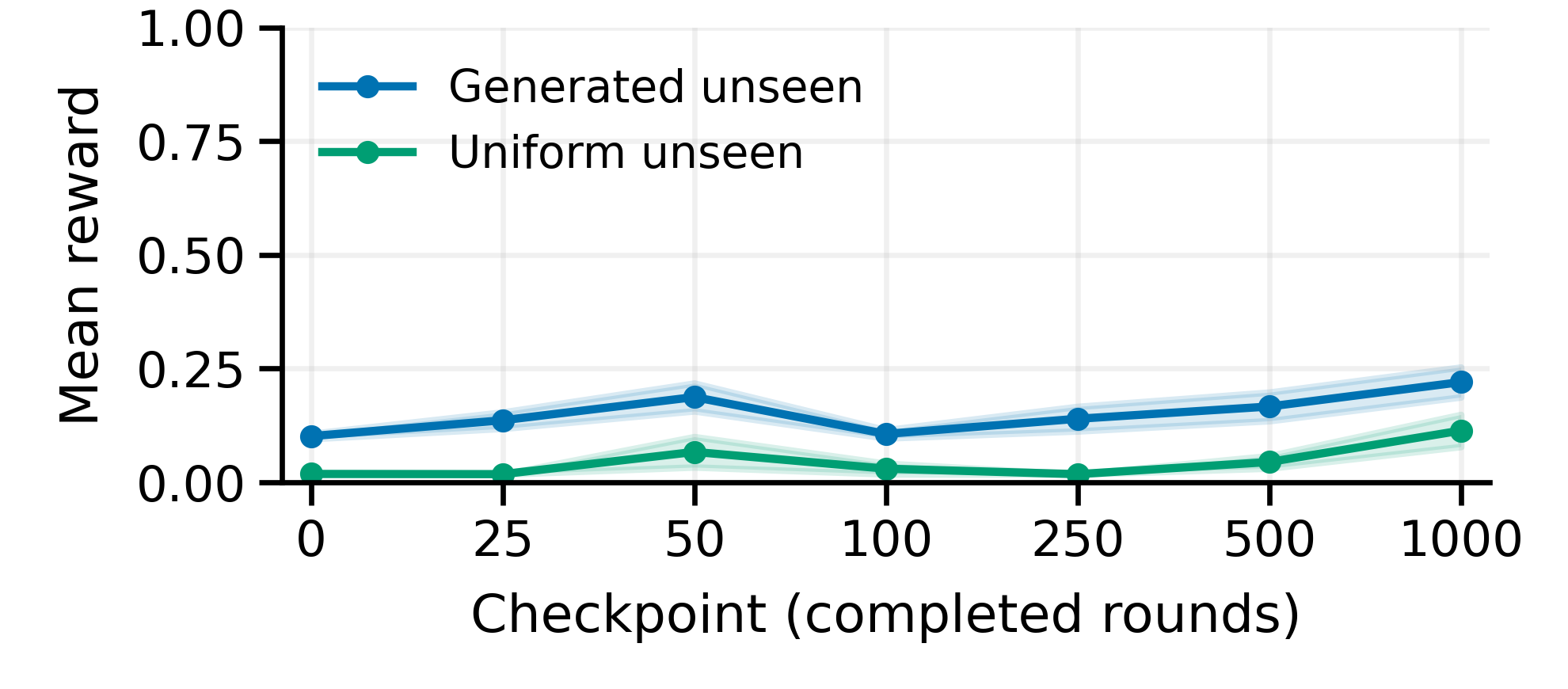}}
 \caption{Generated and uniform unseen-action mean rewards on binary
 LatentCode, with one-standard-error bands. Contributing seed counts range from $5$ to
 $20$ for DFM and $9$ to $20$ for DDiff. Checkpoints are equally spaced
 for display. Round zero follows pretraining.}
 \label{fig:q2d15_unseen_appendix}
\end{figure}

\paragraph{MovieLens novelty rates.}
Across all $20$ evaluated seeds, the mean fraction of generated proposals
absent from the current dataset is $99.81\%$ for DFM and $99.53\%$ for DDiff
immediately after pretraining. At round $1000$, these fractions are
$3.50\%$ and $4.22\%$, respectively. Thus high conditional unseen reward
can coexist with frequent repeat proposals. The main reward curves use only seeds
with defined unseen-proposal means and pair the uniform reference to
those same seeds: $16$--$20$ for DFM and $18$--$20$ for DDiff.
Novelty fractions here include all evaluated seeds, including those with
no unseen proposal in the evaluation batch. These diagnostics concern
proposals in the greedily selected region, before the reserved-global coin.

\FloatBarrier

\subsection{Sensitivity to Region-Control Settings}
\label{app:region_ablation}

We vary the radius menu, center threshold, and volume exponent using
the exploration-triggered training protocol in
Appendix~\ref{app:main_dfm_settings}. Within each comparison we hold the
reward function, initial archive, and query budget fixed and pair the
same $20$ policy/model seeds. Regret differences are variant minus
reference. We report the half-width of a paired $95\%$ Student $t$
interval after $\pm$.

\paragraph{Radius menu.}
Table~\ref{tab:radius_menu_ablation} gives the paired regret comparisons.
The radius-one menu retains a lower final mean regret than the
unconditioned generator in all five cases. On TFBind8 with DFM, reducing
the menu to radius one plus Global also reduces the mean number of
scored candidates per query from $953$ to $141$.

\clearpage
\paragraph{Center spacing.}
On TFBind8 we keep the full menu and vary the minimum center spacing.
Threshold $0$ keeps every distinct positive observation as a candidate
center. Threshold $4$ cuts the number of scored candidates by about
$85\%$ relative to threshold $2$ and raises mean final regret for both
generators. Both threshold-$4$ variants still have lower mean final
regret than their unconditioned counterparts
(Table~\ref{tab:main_regret_summary}).

\begin{figure}[H]
 \centering
 \captionsetup[subfloat]{farskip=0pt,nearskip=2pt,captionskip=2pt}
 \subfloat[Final regret relative to threshold 2]{%
  \includegraphics[width=0.48\linewidth]{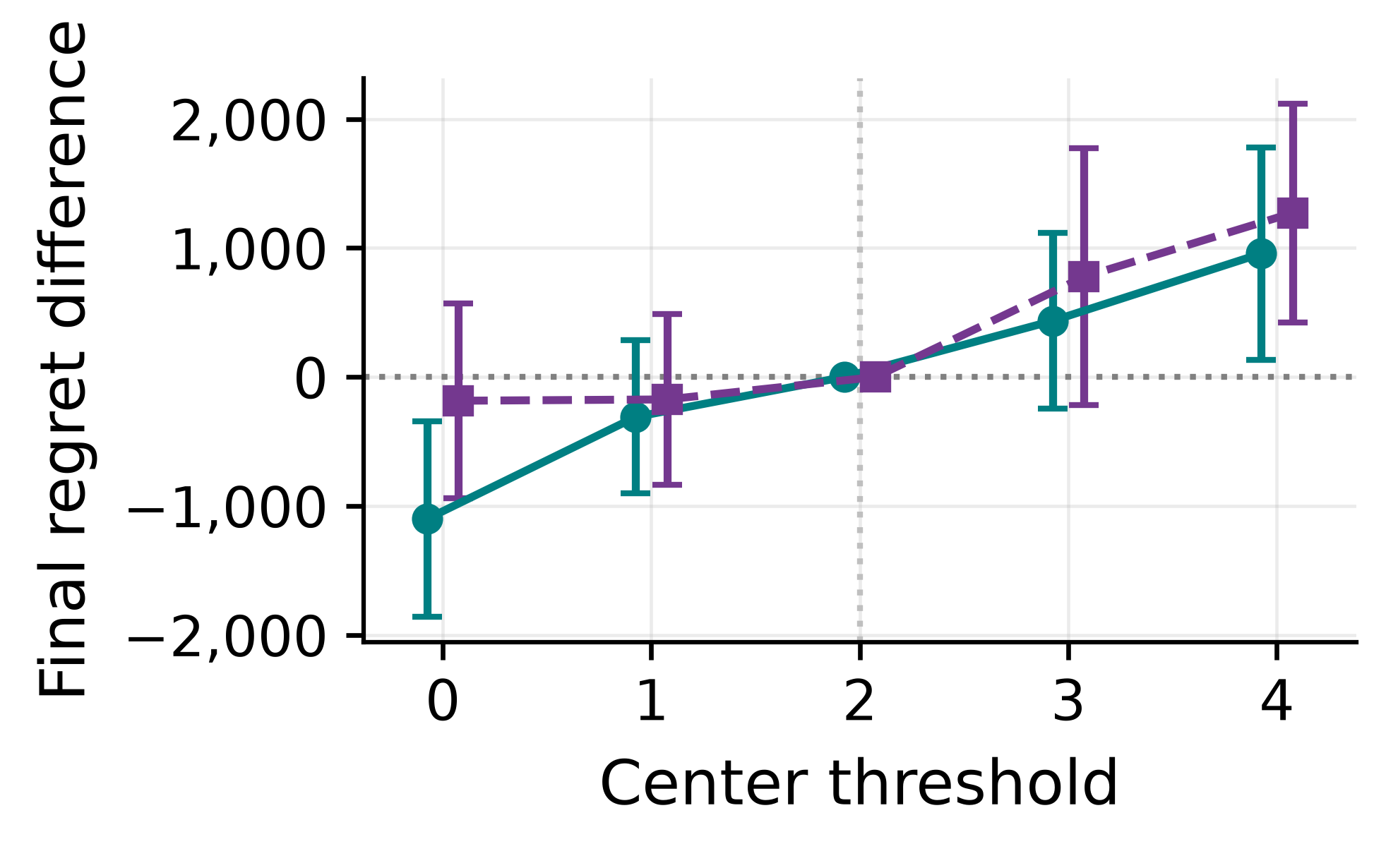}}\hfill
 \subfloat[Mean scoring workload]{%
  \includegraphics[width=0.48\linewidth]{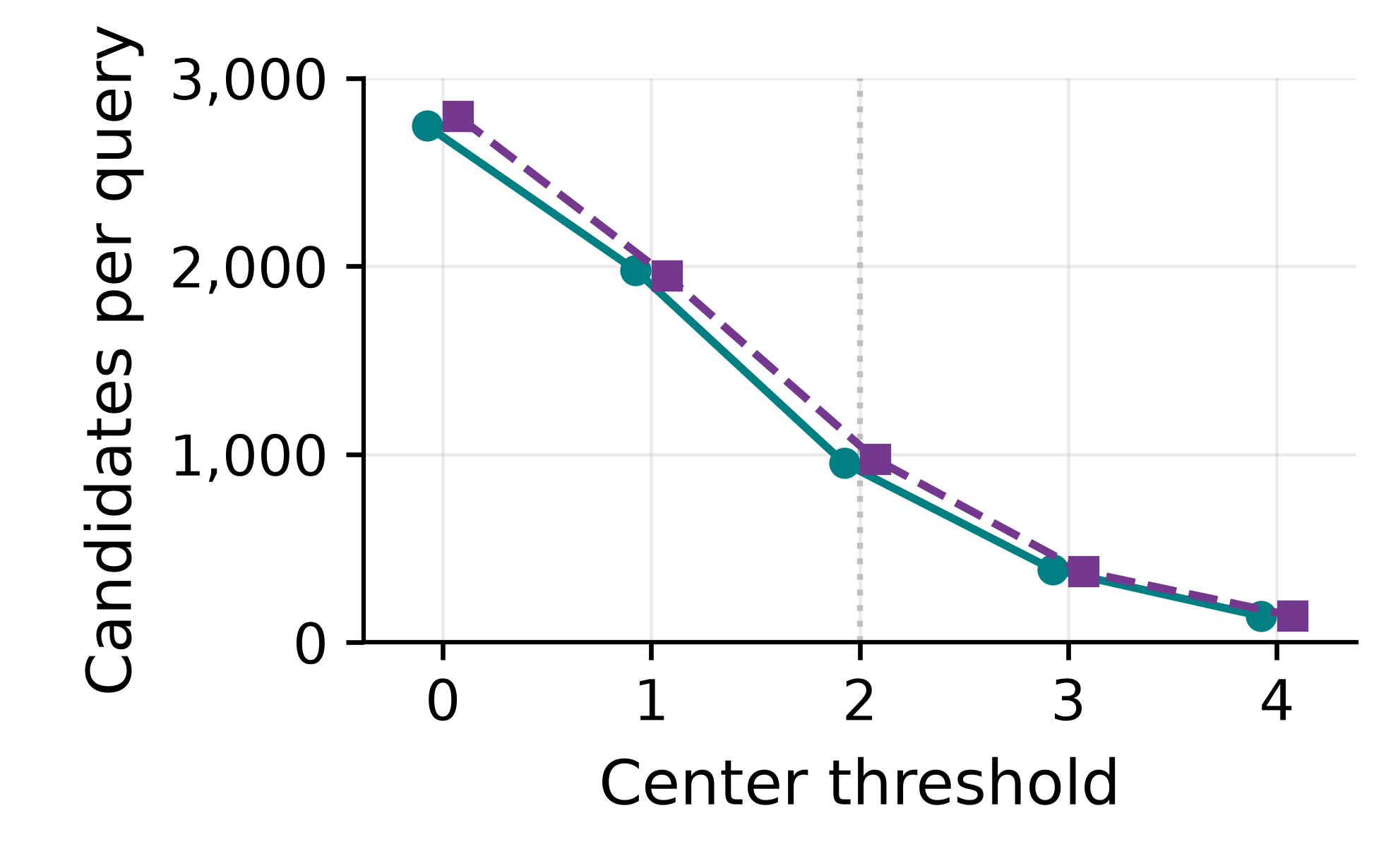}}\par\smallskip
 {\small
 \textcolor[HTML]{007F82}{$\bullet$}\enspace DFM
 \qquad
 \textcolor[HTML]{74388F}{$\blacksquare$}\enspace DDiff\par}
 \caption{Center spacing on TFBind8 for the full radius menu over
 $10{,}000$ queries and $20$ paired seeds per generator. Error bars show
 paired $95\%$ confidence intervals for final regret differences relative
 to threshold $2$. Candidate counts are averaged over queries and seeds.}
 \label{fig:center_spacing_ablation}
\end{figure}

\paragraph{Volume dependence of the score.}
On four-category LatentCode with DFM, we vary $\beta$ in
\eqref{eq:main_score_curve} using radii $\{1,2,4,8\}$, center threshold
$1$, and $m=8$. At $\beta=0$ and $0.25$, the greedy selector chose Global
on every round in all $20$ seeds. Both settings raised final regret by
$3{,}663\pm438$ relative to $\beta=0.5$, for which the greedy Global
share was $7.7\%$ (Figure~\ref{fig:score_beta_ablation}).
On this instance the volume dependence of the allowance helped
determine whether the policy used local regions.

\begin{figure}[H]
 \centering
 \captionsetup[subfloat]{farskip=0pt,nearskip=2pt,captionskip=2pt}
 \subfloat[Final regret relative to $\beta=0.5$]{%
  \includegraphics[width=0.48\linewidth]{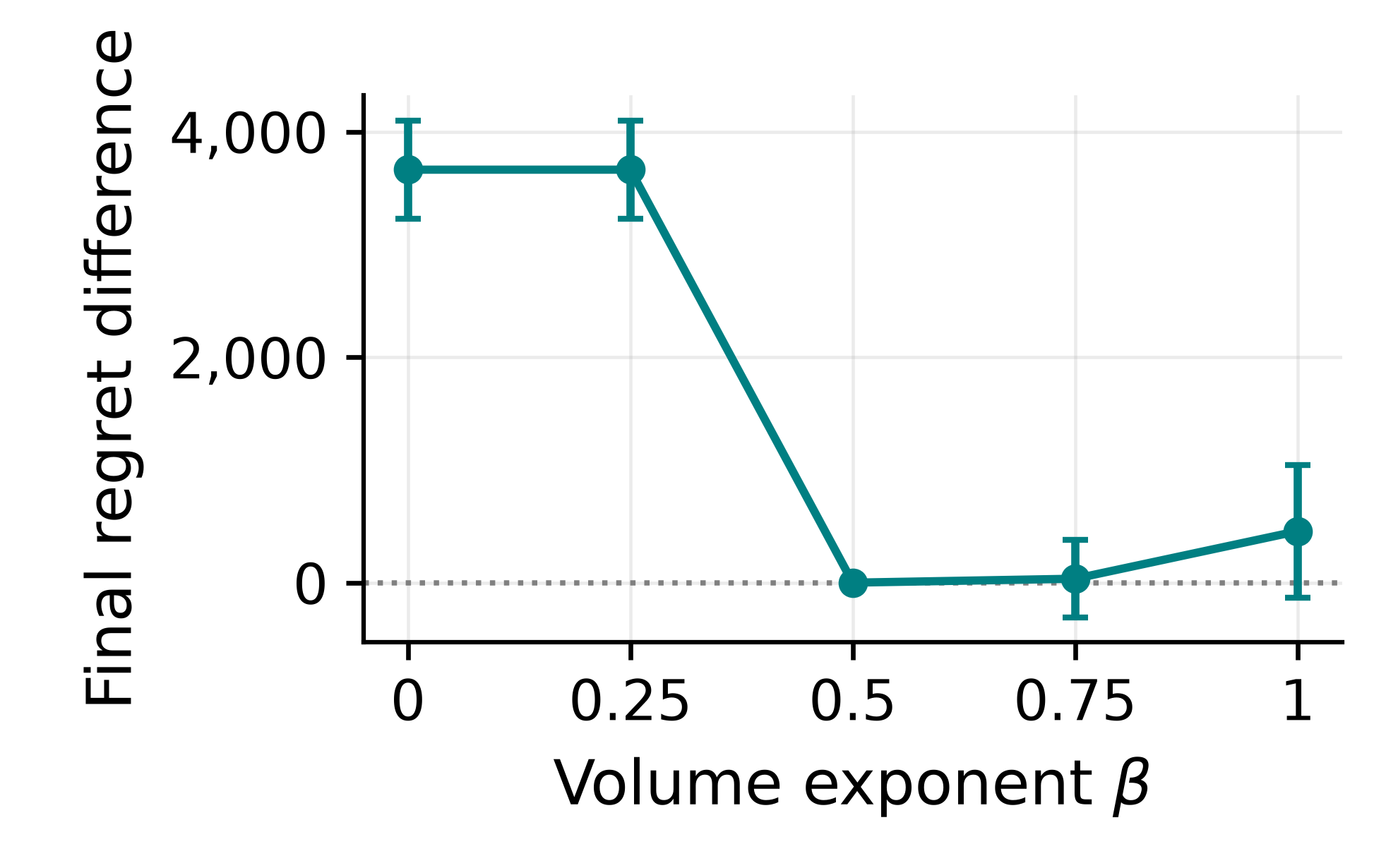}}\hfill
 \subfloat[Greedy Global choices]{%
  \includegraphics[width=0.48\linewidth]{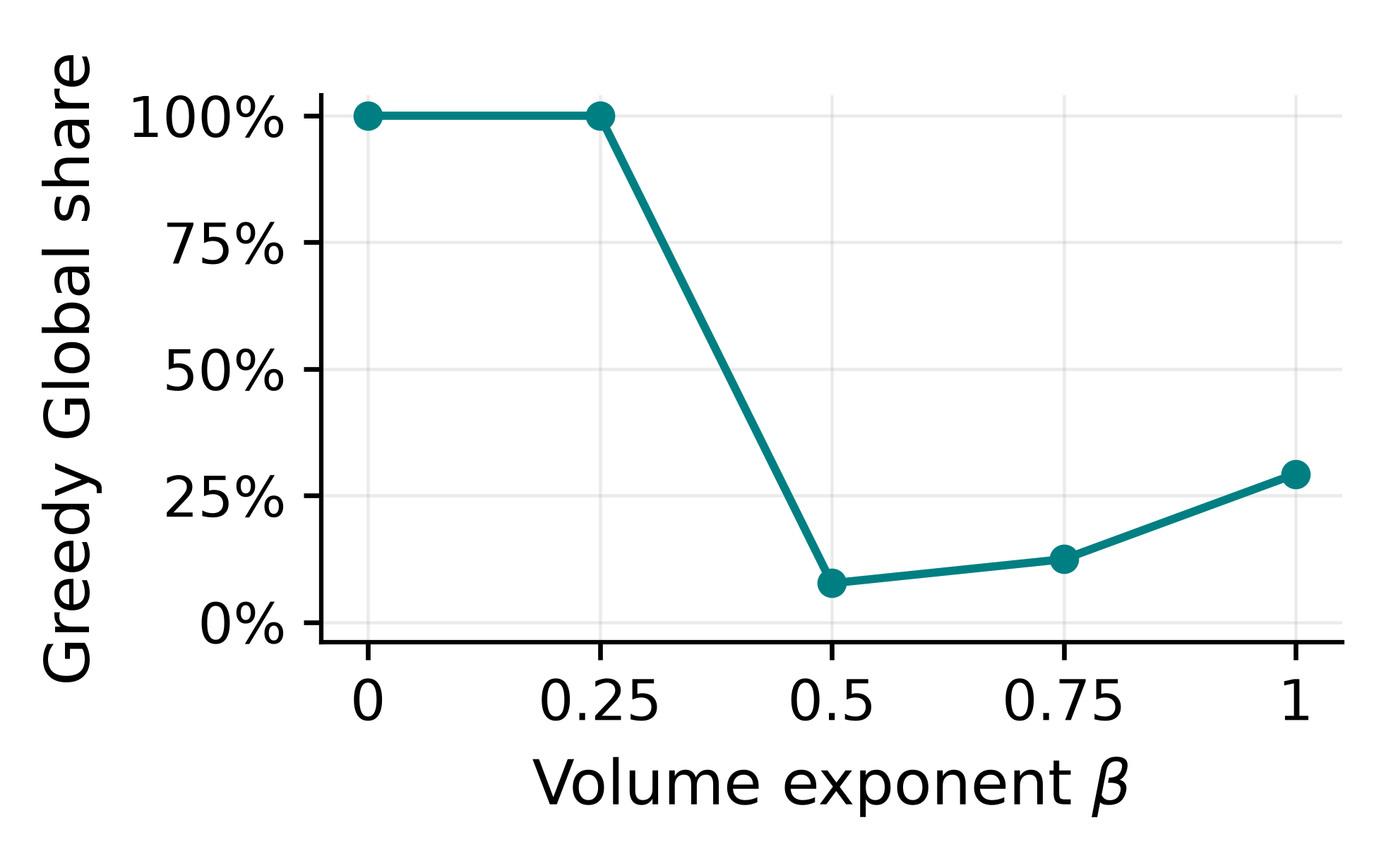}}
 \caption{Volume exponent on four-category LatentCode with DFM over
 $10{,}000$ queries and $20$ paired seeds. Error bars show paired $95\%$
 confidence intervals for final regret differences. The Global share
 counts greedy choices before the reserved-global override.}
 \label{fig:score_beta_ablation}
\end{figure}

\clearpage
\subsection{Runtime and Query Efficiency on the RTX Server}
\label{app:runtime}

Table~\ref{tab:rtx_runtime} compares elapsed time and regret over
$10{,}000$ online queries. UCB1 and replay run on the server's Intel
Xeon Gold 6238R CPU. Both versions of each generator use a Quadro
RTX 6000 for neural training and sampling, with archive and region
bookkeeping on the CPU. The GPU runs use a separate generator-only
protocol that proposes with the model on each query and takes one
optimizer step every ten queries after warm pretraining. The main
experiments update after fresh exploration queries
(Section~\ref{sec:experiments}).

Within each benchmark, the methods share the action space, reward
function, starting archive, query horizon, and policy seed indices.
The generators use two hidden layers of width 256 and 20 sampling
steps per proposal. Each GPU pair uses the same training schedule. UCB1 and replay have available CPU runs at this
budget for LatentCode and TFBind8. The MovieLens CPU references in
Table~\ref{tab:replay_baselines} use $5{,}000$ queries.

\begin{table}[!htbp]
 \centering
 \caption{Elapsed seconds and final cumulative regret over $10{,}000$
 queries on the RTX server. The table reports mean elapsed seconds per
 run $\pm$ one sample standard error and mean regret over 20 seeds per
 method. Lower regret is better. The replay exponent appears in each
 baseline label.}
 \label{tab:rtx_runtime}
 \small
 \setlength{\tabcolsep}{4.5pt}
 \begin{tabular}{@{}lllrr@{}}
  \toprule
  Benchmark & Method & Device & Time (s) & Regret \\
  \midrule
  LatentCode & UCB1 & CPU & $1.77\pm0.11$ & $9{,}959$ \\
             & Replay ($t^{-1/4}$) & CPU & $1.67\pm0.03$ & $6{,}964$ \\
             & Unconditioned DFM & GPU & $147.6\pm0.4$ & $5{,}344$ \\
             & Controlled DFM & GPU & $186.6\pm3.4$ & $3{,}503$ \\
             & Unconditioned DDiff & GPU & $281.0\pm1.8$ & $4{,}597$ \\
             & Controlled DDiff & GPU & $290.6\pm10.1$ & $3{,}042$ \\
  \midrule
  MovieLens & Unconditioned DFM & GPU & $238.5\pm1.8$ & $2{,}415$ \\
            & Controlled DFM & GPU & $252.2\pm8.6$ & $1{,}393$ \\
            & Unconditioned DDiff & GPU & $369.5\pm1.8$ & $1{,}714$ \\
            & Controlled DDiff & GPU & $450.8\pm8.8$ & $1{,}344$ \\
  \midrule
  TFBind8 & UCB1 & CPU & $1.20\pm0.17$ & $9{,}329$ \\
          & Replay ($1/t$) & CPU & $0.37\pm0.06$ & $5{,}763$ \\
          & Unconditioned DFM & GPU & $269.8\pm1.0$ & $1{,}759$ \\
          & Controlled DFM & GPU & $315.5\pm1.2$ & $2{,}292$ \\
  \bottomrule
 \end{tabular}
\end{table}

The timer covers method initialization, any pretraining, online rounds,
and in-run writes. Final result packaging is outside the timed interval.
Checkpoint schedules match within each GPU pair. TFBind8 GPU runs
record ten concurrent seed workers. Worker counts for LatentCode and
MovieLens are incompletely recorded, and the server CPU attribution
for the LatentCode tabular runs comes from the historical run inventory.
We report observed per-run elapsed times, which can reflect shared-device
and host load.

\paragraph{What the additional computation buys.}
At this budget UCB1 is still sampling unobserved actions during
initialization, and replay mainly returns an observed incumbent.
A generator additionally updates its network and uses iterative
sampling to propose each action. The controlled version also
maintains and scores candidate regions and conditions both sampling
and training on regions. The elapsed-time difference includes these
operations and the effect of the resulting query histories.

On LatentCode, controlled DFM takes about $39$ additional seconds per
run and has $34\%$ lower mean final regret than its unconditioned
counterpart at the same query budget. Both controlled generators also
lower mean final regret on MovieLens in this periodic study.
On TFBind8, controlled DFM takes about $46$ additional seconds and
has higher mean regret than unconditioned DFM under this training
protocol. The relative value of this computation depends on both
the quality of the proposals and the cost of evaluating a reward.
The benchmark rewards here are inexpensive to evaluate, so the table
makes the algorithm's computation visible.

\clearpage
\section{ARC-GO with Stochastic Feedback}
\label{app:stochastic_feedback}
\label{sec:stochastic_feedback}

\subsection{Retaining the First Observation of Each Action}

Consider bounded observations $Y_t\in[0,1]$ with conditional mean
$\E[Y_t\mid\Hist_t,A_t]=\mu(A_t)$. On the first query of a previously
unobserved action $a$, store its observation as $\widehat\mu(a)$ and retain
this value permanently. Initial dataset entries likewise supply one
observation per action. ARC-GO uses these stored values as substitutes
for deterministic rewards; they are estimates, rather than the unknown
true means. In particular, it computes the incumbent and regional best
as $\widehat M_t=\max_{a\in\Oset_t}\widehat\mu(a)$ and
$\widehat V_t(B)=\max_{a\in\Oset_t\cap B}\widehat\mu(a)$, counts distinct
actions with $\widehat\mu(a)>0$, and admits centers using the same positivity
and optional distance-based retention rules as before.

The observed-action set still includes every distinct queried action.
Every repeat query returns a fresh noisy reward and consumes one round,
but does not replace the stored estimate, increase the information count,
or trigger a training update. Thus this version does not average repeated
observations. Newly generated actions enter the dataset, while only fresh
exploration rounds trigger online training, as in the deterministic policy.

\subsection{Training and Region Selection}

Write $\omega_\kappa(y)=e^{\kappa(y-1)}-e^{-\kappa}$ for the same
reward-weight function applied to an observation. On a fresh exploration
round, the regional training surrogate becomes
\begin{equation}
 \widehat L^{\mathrm{obs}}_{t,B}(\phi)
 =\frac1{|B|}\sum_{a\in\Oset_t\cap B}
       \omega_\kappa(\widehat\mu(a))\ell_\phi(a,B)
 +\frac{\ind\{A_t\in B\}\omega_\kappa(Y_t)\ell_\phi(A_t,B)}
              {|B|h_t(A_t)}.
 \label{eq:stochastic_surrogate}
\end{equation}
The fresh action's actual acquisition probability $h_t(A_t)$ is retained.
Training conditions are sampled from the pre-query family, and all
declared optimizer steps use the current dataset before the new pair
is inserted. DFM and DDiff keep their respective endpoint losses,
architectures, and sampling procedures.

Under stochastic feedback, ARC-GO retains the region scores, exploration
schedules, and optional global-proposal grid, substituting stored
observations for rewards. It uses the positive-action counts frozen at
the model's most recent training update in its proposal-envelope scores;
a newly created condition starts with count zero until it is trained.
When updating these counts, the fresh positive observation contributes to
existing conditions before its possible new center is inserted. The
optional grid is maintained from pre-draw factors as before. Under noisy
feedback these scores and grid values serve as selection heuristics;
they are not established confidence bounds on gaps to the true mean maximum.
Algorithm~\ref{alg:stochastic_sampling} gives the resulting ARC-GO
procedure, including optional center reduction.

\begin{algorithm}[!htbp]
\caption{ARC-GO with first-observation reward estimates}
\label{alg:stochastic_sampling}
\small
\renewcommand{\algorithmicrequire}{\textbf{Input:}}
\begin{algorithmic}[1]
\Require One-observation initial dataset $\mathcal D_0$; budget $T$;
generator and training settings; radius menu, schedules, and optional grid
\State Initialize $\Oset_1$ and permanent estimates $\widehat\mu$ from $\mathcal D_0$
\State Initialize model and retained centers; optionally pretrain on stored estimates
\State Set model-linked counts from the initial archive after pretraining,
 or to zero for untrained conditions; initialize $Q_1(k)\gets1$
\For{$t=1,\ldots,T$}
 \State Form candidates and $\widehat M_t,\widehat V_t$ from stored estimates
 \State Score regions using model-linked counts and the optional grid
 \State Select $B_t$ with the same tie-breaking and forced-global schedule
 \State Form $h_t$; draw $E_t\sim\operatorname{Bernoulli}(\epsilon_t)$ independently
 \If{$E_t=1$}
  \State Draw fresh $A_t\sim h_t$; retain its actual probability $h_t(A_t)$
 \Else
  \State Save pre-draw global-grid factors if applicable; draw $A_t\sim P_{\phi_t}(\cdot\mid B_t)$
 \EndIf
 \State Observe one reward $Y_t$ for $A_t$ and charge one round
 \State $\phi_{t+1}\gets\phi_t$
 \If{$E_t=1$}
  \State Sample training conditions from the pre-query family
  \State Update the model with the declared steps using \cref{eq:stochastic_surrogate}
  \State Refresh model-linked positive counts for existing conditions, including $Y_t$ if positive
 \EndIf
 \If{$A_t\notin\Oset_t$}
  \State Permanently store $\widehat\mu(A_t)\gets Y_t$ and append $(A_t,Y_t)$ to the dataset
  \State Admit a center if $Y_t>0$ and the chosen retention rule permits
 \EndIf
 \State $\Oset_{t+1}\gets\Oset_t\cup\{A_t\}$
 \If{the grid is enabled and a global model proposal was drawn}
  \State Update grid products using the saved pre-draw factors
 \EndIf
 \State Record $Y_t$ for realized-reward accounting, including repeat pulls
\EndFor
\end{algorithmic}
\end{algorithm}

\subsection{A Bounded Small-Noise Observation Model}

The stochastic LatentCode study keeps the deterministic
landscape as the true mean function and samples independent observations
conditional on the selected actions. For $0<\mu(a)<1$, it uses
\begin{equation}
 Y\mid a\sim\operatorname{Beta}\bigl(\nu\mu(a),\nu(1-\mu(a))\bigr),
 \qquad \nu>0,
 \label{eq:stochastic_beta}
\end{equation}
with exact observations zero and one at the respective boundary means.
The mean is $\mu(a)$ and the variance is
$\mu(a)(1-\mu(a))/(\nu+1)\le1/[4(\nu+1)]$. Larger concentration $\nu$
therefore reduces observation noise without changing the mean landscape.
In this model a zero-mean action remains zero, while interior positive-mean
actions yield positive observations almost surely; this preserves the
positivity rule in exact arithmetic. General bounded noise laws need not
preserve that classification.

Comparisons with initial data share the same fixed noisy initial dataset. In the
implemented protocol, its actions are selected from the prescribed
true-mean reward band by the evaluator and each receives one noisy
observation; the learner sees only action--observation pairs. Online
noise is sampled afresh even for repeated actions. Evaluation distinguishes
mean-based cumulative regret, $\sum_t(\mu^\star-\mu(A_t))$, from realized
reward and realized regret. The generative policies retain first observations;
the stochastic $\epsilon$-greedy baseline instead updates empirical means
after every observation, and UCB1 retains its usual count-based estimates.

\subsection{Why Small Noise Is a Reasonable Regime, and Its Limits}

For $y,\mu\in[0,1]$, the weight function satisfies
$|\omega_\kappa(y)-\omega_\kappa(\mu)|\le\kappa|y-\mu|$.
If all stored estimates differ from their means by at most $\eta$,
the observed incumbent and each regional best differ from their
true-mean counterparts by at most $\eta$, and their difference by at
most $2\eta$. These comparisons motivate using the same mechanism when
noise is small relative to relevant reward differences and $\kappa\eta$
is small. They do not ensure that adaptive selections remain unchanged:
near ties can change region choice, and a noisy first observation is
retained rather than corrected by repeat pulls.

Because the reward weight is nonlinear, unbiased observations do not
imply $\E[\omega_\kappa(Y)\mid a]=\omega_\kappa(\mu(a))$.
Cached noisy weights also remain part of the conditioned history.
The deterministic population-loss alignment, incumbent certificates,
and regret theorems rely on exact rewards. Guarantees for ARC-GO under
stochastic feedback would require additional estimation and a
noise-aware analysis.

\subsection{ARC-GO Results on Stochastic LatentCode}
\label{app:stochastic_results}

Figure~\ref{fig:q2d15_stoch_regret} evaluates the binary LatentCode variant
($Q=2$, $d=15$) with Beta concentration $\nu=999$, $5000$ online queries,
and the same fixed noisy initial dataset of $64$ actions across methods.
All four generators use $\epsilon_t=t^{-1/4}$, hidden width $128$, $m=8$,
and one gradient update per exploration query. ARC-GO uses
$\xi_t=0.5t^{-1/4}$, $\gamma=0.1$, and the full local radius menu
$\mathcal R=\{1,\ldots,14\}$ plus the full-space condition. Its center
threshold is zero and the optional seed grid is disabled. The
unconditioned models generate over the full action space. The other
baselines are UCB1 and stochastic $\epsilon$-greedy with $\epsilon_t=1/t$.

At the final query, mean cumulative regret is $2251$ for ARC-GO with DFM
and $2497$ for ARC-GO with DDiff, compared with $3104$ and $3105$ for
their respective unconditioned models, $3544$ for $\epsilon$-greedy, and
$4908$ for UCB1. Both ARC-GO implementations have lower mean regret
than their unconditioned counterparts on this landscape at the tested
noise level.

\begin{figure}[!htbp]
 \centering
 \begin{minipage}[t]{0.485\textwidth}
  \centering
  \includegraphics[width=\linewidth]{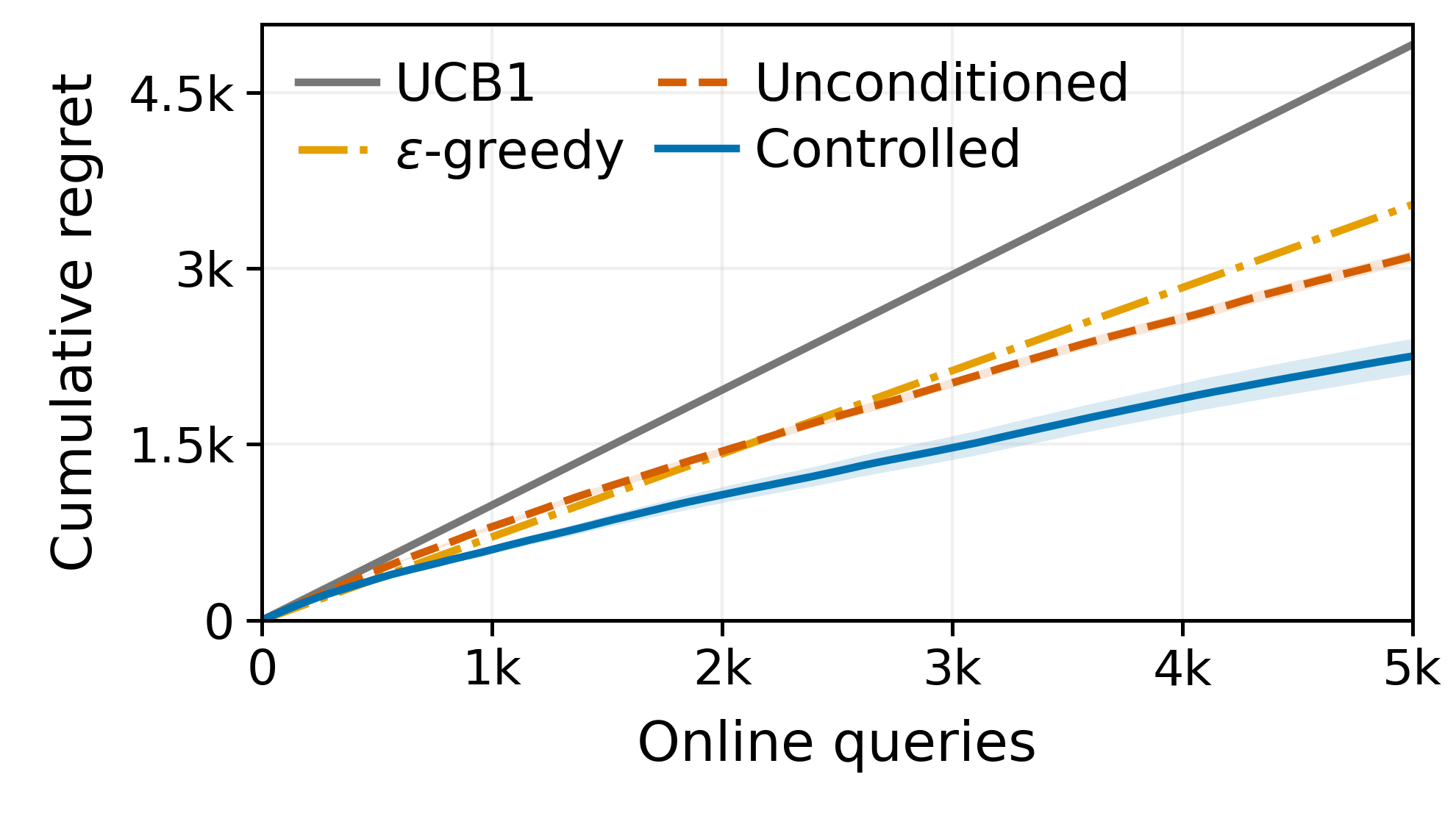}
  \par\smallskip{\small (a) DFM}
 \end{minipage}\hfill
 \begin{minipage}[t]{0.485\textwidth}
  \centering
  \includegraphics[width=\linewidth]{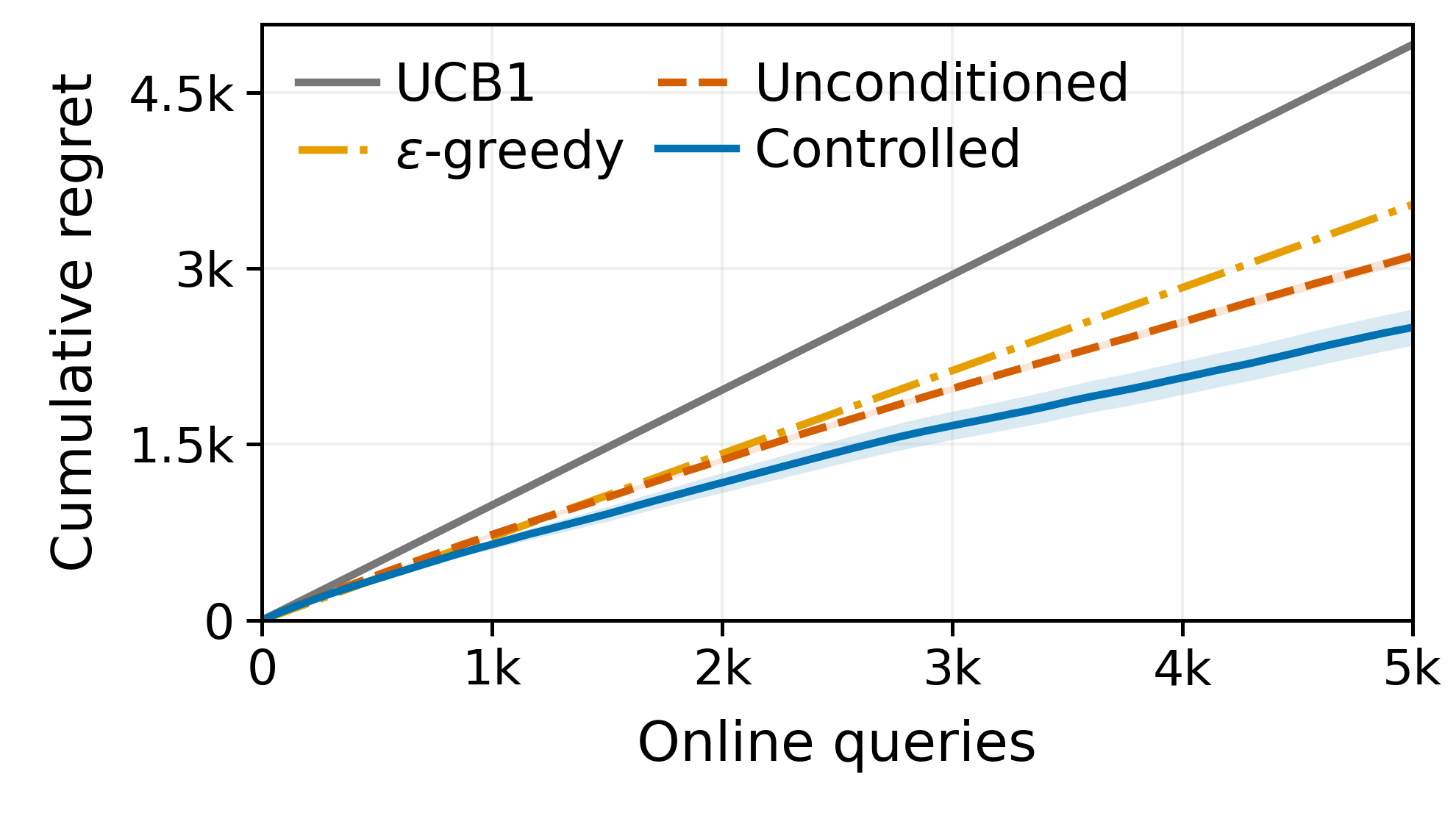}
  \par\smallskip{\small (b) DDiff}
 \end{minipage}
 \caption{ARC-GO on stochastic binary LatentCode ($Q=2$, $d=15$).
 In both panels, the \emph{Controlled} curve denotes ARC-GO. The other
 curves are the unconditioned generator, UCB1, and $\epsilon$-greedy
 with $\epsilon_t=1/t$. Curves show mean cumulative regret against true
 means over $5000$ online queries, with one-standard-error bands
 across $20$ policy/model seeds. Beta concentration is $999$.
 Generators use $m=8$ and one update per exploration query. ARC-GO
 uses local radii $1$--$14$ and center threshold zero.}
 \label{fig:q2d15_stoch_regret}
\end{figure}

\fi

\end{document}